\documentclass[10pt]{article}
\usepackage{microtype}
\usepackage[preprint]{icml2026}
\usepackage{amsmath,amssymb}
\usepackage{amsthm}
\newtheorem{proposition}{Proposition}[section]

\usepackage{booktabs}
\usepackage{array}
\usepackage{graphicx}
\usepackage{xcolor}
\usepackage{colortbl}
\usepackage{enumitem}
\usepackage[pagebackref]{hyperref}\hypersetup{colorlinks=true,linkcolor=blue!50!black,citecolor=blue!50!black,urlcolor=blue!50!black}
\usepackage{etoc}
\renewcommand*{\backrefalt}[4]{\ifcase #1\or{\small(cited on p.~#2)}\else{\small(cited on pp.~#2)}\fi}
\usepackage{tikz}
\usetikzlibrary{arrows.meta,positioning,matrix,shapes.arrows,decorations.pathreplacing,backgrounds}

\setlist{itemsep=1pt,topsep=2pt,leftmargin=12pt}

\newcommand{\N}{\mathcal{N}}
\newcommand{\y}{\mathbf{y}}
\newcommand{\se}{\sigma_e}
\newcommand{\sa}{\sigma_a}


\newcommand{\costnote}{}\renewcommand{\costnote}{The latent models ran on one H100, the other GPU models on one RTX 8000. EpICL-Lat (1) and KumoL-Epi-Lat (1) come from one pass, whose time is given for both. Only the GP sees a PCA, to 100 inputs on the 7 datasets with more than 100 features.}
\definecolor{boxblue}{RGB}{232,239,250}
\definecolor{winblue}{HTML}{3A6AA8}\definecolor{loseorange}{HTML}{D07A2A}
\definecolor{boxorange}{RGB}{252,236,222}
\definecolor{boxgreen}{RGB}{230,245,234}
\definecolor{figblue}{HTML}{DCE8F6}\definecolor{figgreen}{HTML}{D9EAD3}\definecolor{figpurple}{HTML}{E6DCEF}
\definecolor{figyellow}{HTML}{FFF2CC}\definecolor{figblueink}{HTML}{1F78D1}

\DeclareMathOperator{\Var}{Var}

  \icmltitlerunning{EpICL: Epistemic Tabular Foundation Models for Full Bayesian Inference}

\begin{document}

\twocolumn[
  \icmltitle{EpICL: Epistemic Tabular Foundation Models for Full Bayesian Inference}

  %

  \begin{icmlauthorlist}
    \icmlauthor{Sacha Braun}{inria,ens}\unskip\kern-.12em,
    \icmlauthor{Michael I. Jordan}{inria,berkeley}\unskip\kern-.12em,
    \icmlauthor{Francis Bach}{inria,ens}\unskip\kern-.12em,
    \icmlauthor{David Holzm\"uller}{nvidia,inria}
  \end{icmlauthorlist}

  \icmlaffiliation{inria}{INRIA}
  \icmlaffiliation{ens}{Ecole Normale Sup\'erieure, PSL Research University}
  \icmlaffiliation{berkeley}{UC Berkeley}
  \icmlaffiliation{nvidia}{NVIDIA}

  \icmlcorrespondingauthor{Sacha Braun}{sacha.braun@inria.fr}
  \icmlcorrespondingauthor{Michael I. Jordan}{jordan@cs.berkeley.edu}
  \icmlcorrespondingauthor{Francis Bach}{francis.bach@inria.fr}

  \vskip 0.2in
]
\printAffiliationsAndNotice{}

\begin{abstract}
Tabular foundation models (TFMs) are currently redefining what is possible in tabular learning, by predicting test set labels from test inputs and the training set in one forward pass. They learn to approximate Bayesian inference, but output only the posterior mean of the conditional law $P_{Y\mid X}$, not the posterior over it. 
They thus give no credible interval for a functional of $P_{Y|X}$ such as $\mathbb E[Y|x]$, and cannot split their uncertainty into an epistemic part, which more data would remove, and an aleatoric part, which it would not.
We introduce EpICL (Epistemic In-Context Learning), the first example of an epistemic TFM, which combines the advantages of TFMs for tabular regression and neural processes for modeling full posteriors. For more accurate posteriors, EpICL introduces a warped Student-t process head, which is optionally combined with a latent-variable model, and can be transferred to new TFMs without retraining through copula coupling. On BeyondArena, our models hold the five highest Elo scores in joint likelihood, and beat Kumo \mbox{Tabular-L}, the recent state of the art, on up to 36 out of 38 datasets. We also show that this facilitates large progress in many downstream tasks: For example, our models outperform previous methods in batch active learning, give twice as narrow intervals for average treatment effects at the same coverage level compared to baselines, or outperform every baseline in estimating Bayes risks. Pre-training code and weights can be found at \url{https://github.com/ElSacho/EpICL}.

\end{abstract}

\etocdepthtag.toc{mtmain}
\section{Introduction}\label{sec:intro}
\begin{figure}[t]
\centering
\includegraphics[width=\columnwidth]{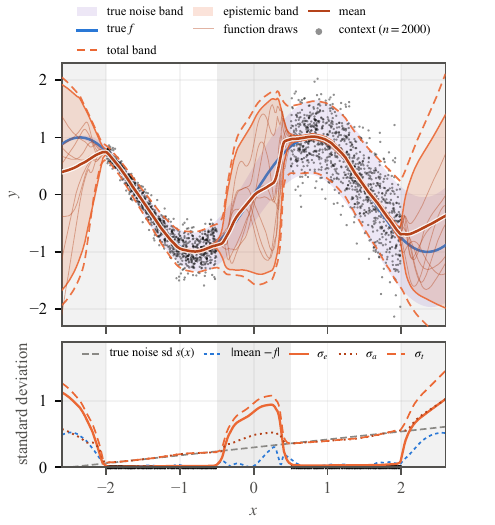}
\caption{KumoL-Epi on a 1-D toy dataset: 2000 context points,
Gaussian noise whose level grows with $x$, and no data in the shaded hole and beyond $|x|>2$. Top: the true function and
its noise band (blue), the 90\% epistemic (filled) and total (dashed)
uncertainty bands of KumoL-Epi (orange). Bottom: the epistemic, aleatoric and total standard deviations $\se$, $\sa$ and $\sigma_t$ predicted by KumoL-Epi, computed numerically
(\S\ref{sec:split}), against the true noise standard deviation $s(x)$ (gray dashed), which $\sa$ should follow, and
the error of the mean. $\se$ is near zero where the data are dense and grows in the hole and outside the support;
where the data are, $\sa$ follows the true noise.}
\label{fig:teaser}
\end{figure}

Tabular foundation models (TFMs)
\citep{hollmann2023tabpfn,hollmann2025accurate,qu2025tabicl,qu2026tabiclv2,qu2026kumo} are revolutionizing
supervised learning on tabular data, which is ubiquitous in
fields such as medicine, retail and banking. Given a labeled dataset $D$, a TFM only needs a single forward
pass through a pretrained deep learning model to provide an estimate $\hat P_{Y\mid X;D}$ of the conditional distribution
$P_{Y\mid X}$, with $P_{Y\mid X}(y\mid x)=P(Y=y\mid X=x)$. However, when we care not only about pointwise predictions
but about understanding and acting upon the entire distribution, it can be very useful to quantify the uncertainty of
this estimate through a posterior distribution $\pi(P_{Y\mid X}\mid D)$. This is full Bayesian inference: instead of
plugging in a single estimate of $P_{Y\mid X}$, it keeps the whole posterior over it \citep{gelman1995bayesian}.
Classical Bayesian methods
such as Gaussian processes can provide such a posterior, but they are typically restricted to computationally
tractable priors, which limits their accuracy. TFMs, on the other hand, achieve state-of-the-art performance
\citep{hollmann2025accurate,qu2026tabiclv2,purucker2026beyond} by
learning to approximate Bayesian inference under highly complex priors \citep{hollmann2023tabpfn}, but they only estimate the posterior mean
\begin{equation}
  \hat P_{Y\mid X;D}(y\mid x)=\mathbb E_{\tilde P_{Y\mid X}\sim\pi(\cdot\mid D)}\big[\tilde P_{Y\mid X}(y\mid x)\big].
\end{equation}
This means, for example, that whenever a functional $F(P_{Y\mid X})$ is to be estimated, such as the conditional
mean $\mathbb E_{Y\sim P_{Y\mid X}(\cdot\mid x)}[Y]$, a TFM can only provide the point estimate $F(\hat P_{Y\mid X;D})$,
with no credible interval around it. Moreover, if $F$ is nonlinear, this point estimate does not, in
general, equal the posterior mean $\mathbb E_{\tilde P_{Y\mid X}\sim\pi(\cdot\mid D)}\big[F(\tilde P_{Y\mid X})\big]$.
The posterior also shows up in the joint law of several queries,
$p(y_1,\dots,y_T\mid x_{1:T},D)$:
the queries are independent given $P_{Y\mid X}$ but not given $D$ alone, and their dependence is the uncertainty
about $P_{Y\mid X}$. A TFM, which predicts each query on its own, only outputs the marginals of this law.
If TFMs could provide the full posterior distribution, this would unlock a wide range of applications, among them:
\begin{itemize}
  \item choosing which rows to label next to reduce the error of a predictor (active learning),
  \item giving intervals for the average treatment effect (ATE) of a group of units in causal inference,
  \item deciding on, and giving intervals for, an aggregate of many outcomes, such as the total electricity production
        of several plants,
  \item estimating the Bayes risk of a dataset, the error that neither a better model nor more data can remove, and so
        whether collecting more data is worth it,
  \item flagging queries unlike the data seen so far (out-of-distribution detection),
  \item credible intervals for functionals of $P_{Y\mid X}$, such as the conditional mean $\mathbb E[Y\mid x]$.
\end{itemize}
The current workarounds do not scale or fall short: sampling a TFM autoregressively costs one forward pass per query
and depends on their order \citep{hassan2026efficient,klotergens2026agree}, martingale posteriors re-run the model
many times \citep{nagler2025uncertainty,ng2026tabmgp,fortini2026uncertainty}, and supervising the split with labels of
the noise taken from the prior keeps the outputs marginal \citep{bergna2026decoupled}. Neural processes, networks
trained on many datasets to map a context of labeled rows to a law over functions, do give a joint law
\citep{garnelo2018neural}. But a latent neural process must compress the whole context into one latent variable of
fixed dimension, and they have not been scaled to general tabular data, whereas a TFM lets every query attend to
every context row.

\paragraph{Contributions.} We introduce EpICL, the first example of what we call epistemic tabular foundation models (ETFMs): models that, like TFMs, can process flexible-width tabular datasets in a forward pass and are pre-trained on broad tabular data distributions, but output (samples from) approximate posterior distributions over $P_{Y\mid X}$ like (non-conditional) neural processes \citep{garnelo2018neural}. 
On BeyondArena, our models hold the five highest Elo scores in joint likelihood, and beat Kumo \mbox{Tabular-L}, the recent state of the art, on up to 36 out of 38 datasets. In batch active learning, it reaches the error of random acquisition with a median of 20 to 30\% fewer labels. Their intervals for the treatment
effect on a group are calibrated, and half as wide as those of heads trained for the task. It keeps the intervals of aggregates near their nominal coverage where marginal models are
badly overconfident. Its epistemic part flags new queries as well as dedicated detectors. Its aleatoric part estimates the Bayes risk of a
dataset, the lowest error any model can reach: on semi-synthetic datasets, its median error is below 8\% from 200 context
rows, where a learning curve needs 1K. No baseline matches its credible intervals for
$\mathbb E[Y\mid x]$. Our approach rests on Bayesian assumptions that real datasets may not satisfy, so we evaluate it in a frequentist way.

Our contributions can be summarized as:
\begin{itemize}
  \item EpICL, the first ETFM for general tabular data. It leverages tabular foundation models and Gaussian neural processes \citep{bruinsma2021gaussian}. It is a warped Student-$t$ process conditioned exactly on the context labels (\S\ref{sec:epicl}).
  \item Its latent version, \mbox{EpICL-Lat}, is the first to mix such processes through a latent variable
        (\S\ref{sec:epicl-lat}). Compared to traditional neural processes, the encoder is not learned, and the decoder sees both the latent and the context. 
  \item Copula coupling, which gives the dependence of EpICL to the marginals of any TFM, without
      retraining either model (\S\ref{sec:plug}). Unlike copulas fitted to each dataset, this dependence is
      predicted in context by EpICL, and it carries over to TFMs it was not trained with. A better TFM thus
      gets a joint law as soon as it is released.
  \item A framework for evaluating the uncertainty split of any tabular foundation model (\S\ref{sec:split}
        and~\ref{sec:bench}). We show various uses of the joint law and of the split (\S\ref{sec:apps}).
\end{itemize}

Our code is open-source and released with the weights of our models.  The code is available at \url{https://github.com/ElSacho/EpICL}.

\section{EpICL: Epistemic In-Context Learning}\label{sec:method}

\begin{figure}[t]
\centering
\resizebox{\columnwidth}{!}{%
\begin{tikzpicture}[font=\scriptsize, >={Stealth[length=1.5mm]},
  tbox/.style={draw, rounded corners=3pt, fill=white, align=center, line width=0.5pt, inner sep=2pt,
               minimum width=37mm, minimum height=8.5mm},
  hollow/.style={draw, fill=white, single arrow, single arrow head extend=1.8pt, minimum height=5mm,
                 minimum width=3.4mm, inner sep=0pt, line width=0.5pt},
  tag/.style={rounded corners=1.5pt, inner sep=1.4pt},
  tok/.style={draw=black!70, rounded corners=0.8pt, line width=0.4pt, minimum width=1.7mm, minimum height=5mm,
              inner sep=0pt},
  cell/.style={minimum width=5.6mm, minimum height=3.5mm, inner sep=0pt, anchor=center},
  snow/.pic={\foreach \a in {90,150,...,450} \draw[figblueink, line width=0.45pt, line cap=round]
              (0,0) -- (\a:1.25mm) (\a:0.75mm) -- ++(\a+50:0.45mm) (\a:0.75mm) -- ++(\a-50:0.45mm);}]
  \matrix (tab) [matrix of math nodes, ampersand replacement=\&, nodes={cell}, column sep=0pt, row sep=0pt,
                 anchor=north west] at (1.15, 9.0) {
    c_1 \& c_2 \& \cdots \& c_m \& y \\
    x_{11} \& x_{12} \& \cdots \& x_{1m} \& y_1 \\
    x_{n1} \& x_{n2} \& \cdots \& x_{nm} \& y_n \\
    x'_{11} \& x'_{12} \& \cdots \& x'_{1m} \& ? \\
    x'_{T1} \& x'_{T2} \& \cdots \& x'_{Tm} \& ? \\
    x_{11} \& x_{12} \& \cdots \& x_{1m} \& \text{--} \\
    x_{n1} \& x_{n2} \& \cdots \& x_{nm} \& \text{--} \\
  };
  \begin{scope}[on background layer]
    \fill[figblue] (tab-2-1.north west) rectangle (tab-3-4.south east);
    \fill[figyellow] (tab-2-5.north west) rectangle (tab-3-5.south east);
    \fill[figgreen] (tab-4-1.north west) rectangle (tab-5-5.south east);
    \fill[figpurple] (tab-6-1.north west) rectangle (tab-7-5.south east);
  \end{scope}
  \foreach \r in {2,...,7} \draw[black!30, line width=0.3pt] (tab-\r-1.north west) -- (tab-\r-5.north east);
  \draw[black!30, line width=0.3pt] (tab-2-5.north west) -- (tab-7-5.south west);
  \draw[line width=0.5pt] (tab-2-1.north west) rectangle (tab-7-5.south east);
  \draw[decorate, decoration={brace, amplitude=2.5pt}] (tab-3-1.south west) -- (tab-2-1.north west)
    node[midway, left=3pt] {context $D_C$};
  \draw[decorate, decoration={brace, amplitude=2.5pt}] (tab-5-1.south west) -- (tab-4-1.north west)
    node[midway, left=3pt] {queries $X_T$};
  \draw[decorate, decoration={brace, amplitude=2.5pt}] (tab-7-1.south west) -- (tab-6-1.north west)
    node[midway, left=3pt] {copies of $X_C$};
  \node[hollow, rotate=-90] at (2.55, 6.22) {};
  \node[tbox, dashed] (tfm) at (2.0, 5.5) {Any tabular foundation model\\[-1pt]
    without its last two in-context layers\\[-1pt]
    {\tiny\color{black!60} TabPFN, TabICL, Kumo Tabular, \dots}};
  \pic at ([shift={(-2.1mm,-2.1mm)}]tfm.north east) {snow};                   
  \node[hollow, rotate=-90] at (2.0, 4.84) {};
  \foreach \x/\c in {0.82/figblue, 1.08/figblue, 1.87/figgreen, 2.13/figgreen, 2.92/figpurple, 3.18/figpurple}
    \node[tok, fill=\c] at (\x, 4.2) {};
  \foreach \x/\l in {0.95/{$h_{\mathrm{context}}$}, 2.0/{$h_{\mathrm{queries}}$}, 3.05/{$h_{\mathrm{copies}}$}}
    \node[font=\tiny] at (\x, 3.84) {\l};
  \node[anchor=east, align=right] at (0.62, 4.2) {tokens,\\[-1pt] one per row};
  \node[hollow, rotate=-90] at (2.0, 3.25) {};
  \node[tag, align=center, anchor=east] (z) at (1.7, 3.25) {$h_i\leftarrow h_i+W\!z_k$\\[-1pt]{\tiny for every row $i$: context, queries, copies}\\[-2pt]{\tiny EpICL-Lat, $z_k\sim\N(0,I)$}};
  \draw[->] (z.east) -- (1.82, 3.25);
  \node[tbox] (trf) at (2.0, 2.3) {Last two in-context layers {\color{figblueink}$\mathrm{TF}_{\mathrm{icl}}$}\\[-1pt]
    {\tiny\color{black!60} keys: the context rows only}};
  \node[hollow] at (4.2, 2.3) {};
  \node[tbox] (head) at (6.33, 2.3) {Process head\\[1pt] $m,\ \sigma,\ v,\ \varphi,\ w$ at every row};
  \node[hollow, rotate=90] at (6.33, 3.01) {};
  \node[tbox, minimum height=15mm] (kern) at (6.33, 4.05) {};
  \begin{scope}[shift={(4.55, 3.39)}, x=6.6mm, y=6.6mm]
    \fill[figblue] (0, 1) rectangle (1, 2); \fill[figpurple!70] (1, 1) rectangle (2, 2);
    \fill[figpurple!70] (0, 0) rectangle (1, 1); \fill[figgreen] (1, 0) rectangle (2, 1);
    \draw[line width=0.4pt] (0, 0) rectangle (2, 2); \draw[black!40, line width=0.3pt] (1, 0) -- (1, 2) (0, 1) -- (2, 1);
    \node[font=\tiny] at (0.5, 1.5) {$K_{CC}$}; \node[font=\tiny] at (1.5, 1.5) {$K_{CT}$};
    \node[font=\tiny] at (0.5, 0.5) {$K_{TC}$}; \node[font=\tiny] at (1.5, 0.5) {$K_{TT}$};
  \end{scope}
  \node[align=left, anchor=west] at (5.98, 4.05) {Kernel\\[1pt] $k=v(x)\,v(x')$\\ $\times\,e^{-\frac12\|u-u'\|^2}$};
  \node[hollow, rotate=90] at (6.33, 5.07) {};
  \node[tbox] (cond) at (6.33, 5.82) {Warped Student-$t$ process\\[1pt] exact conditioning on $\y_C$};
  \node[hollow, rotate=90] at (6.33, 6.53) {};
  \node[tbox, dashed] (mix) at (6.33, 7.27) {Mixture over the $K$ draws (EpICL-Lat)\\[1pt]
    $\omega_k\propto p(\y_C\mid X_C,z_k)$};
  \draw[->, line width=0.5pt] (mix.north) -- ++(0, 0.4) node[above, align=center] {$p(\y_T\mid X_T,D_C)$\\[-1pt]
    {\tiny\color{black!70} joint law, function draws, $\se$, $\sa$}};
\end{tikzpicture}}
\caption{EpICL and EpICL-Lat. Any tabular foundation model reads the context rows with their labels, the queries, and
copies of the context inputs without their labels, and returns one token $h$ per row. We start from Kumo Tabular, frozen except its last two
in-context layers, which are trained with the head. EpICL-Lat adds
$Wz_k$, a learned linear map of a latent $z_k$, to the token of every row: context, query and copy. In-context layers, whose attention keys are the context rows, feed a head that emits, at every
row, the parameters of a Gaussian process with the kvv kernel. This process is conditioned exactly on the context
labels as a warped Student-$t$ process, and EpICL-Lat mixes the $K$ conditioned processes with weights given by their
evidence on the context labels. The copies make the process at a context input and at a query come from the same
pathway.}
\label{fig:model}
\end{figure}
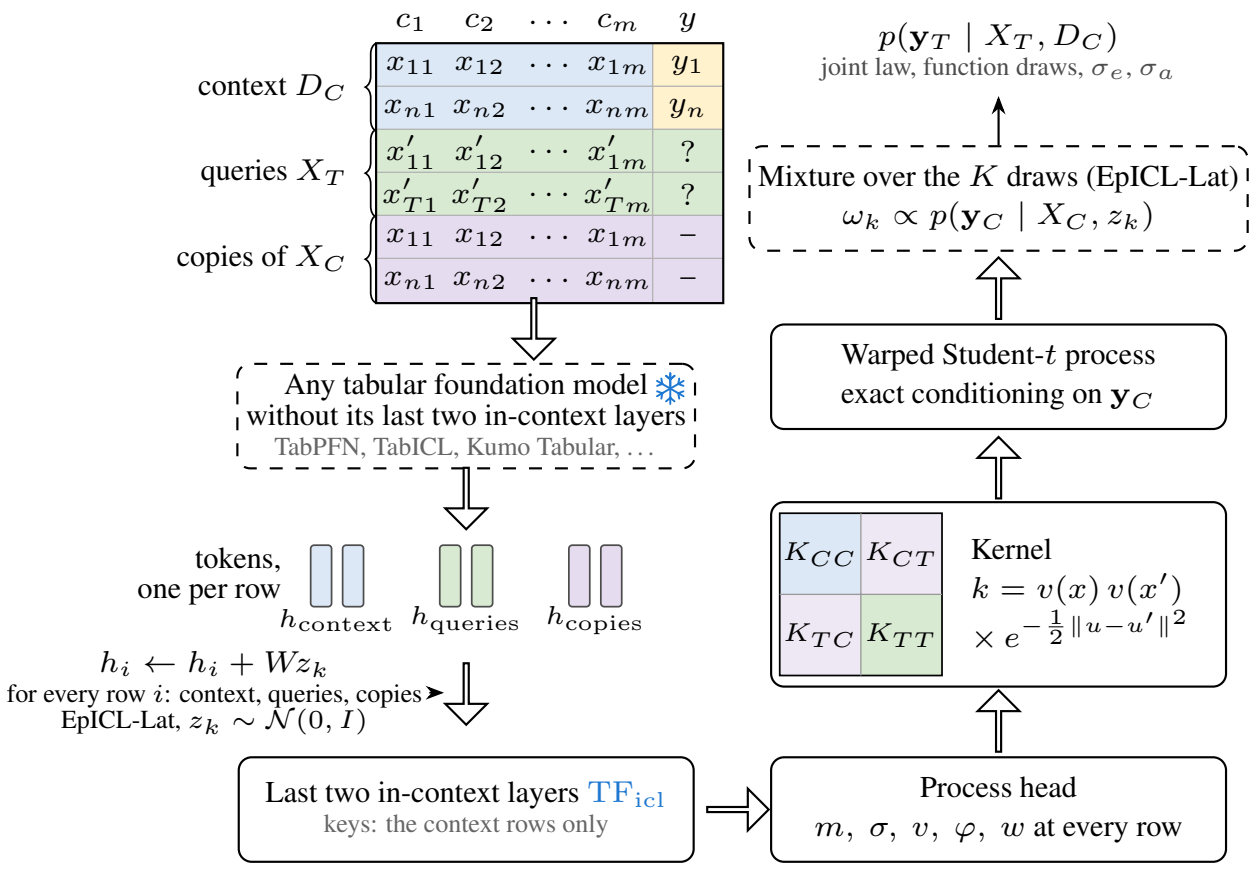

A dataset is a context $D_C=(X_C,\y_C)$ of $n$ labeled rows and a block $D_T=(X_T,\y_T)$ of $T$ queries, whose
labels are to be predicted. TFMs are trained on datasets $D$ drawn from a prior: a random mechanism $\psi$, such as a
causal graph with its functions and noise, generates rows that are i.i.d.\ given $\psi$. The first TFMs
\citep{mueller2022transformers,hollmann2025accurate} predict for each query a density $q_\theta(y\mid x,D_C)$, a
histogram over bins, and minimize its log-loss on each query separately,
\[
  \mathcal L_{\mathrm{marg}}(\theta)=\mathbb E_{\psi,D}\Big[-\frac1T\textstyle\sum_{t=1}^T\log q_\theta(y_t\mid x_t,D_C)\Big].
\]
$\mathcal L_{\mathrm{marg}}$ is minimized by the posterior
predictive law of the prior, $p(y\mid x,D_C)=\mathbb E_\psi\big[p(y\mid x,\psi)\mid D_C\big]$ \citep{mueller2022transformers}.
Later TFMs predict quantiles instead of a density: TabICLv2 minimizes a pinball loss on 999 quantile levels, whose
minimizer are the quantiles of the same law \citep{qu2026tabiclv2}. Either way, each query is scored on its own: the loss is minimized by the \emph{marginal}
posterior predictive of each query, and nothing ties the queries together. We train on the whole block instead,
\[
  \mathcal L_{\mathrm{joint}}(\theta)=\mathbb E_{\psi,D}\Big[-\frac1T\log q_\theta(\y_T\mid X_T,D_C)\Big],
\]
whose minimizer, by the same argument applied to the whole block, is the \emph{joint} posterior predictive law,
\[
  p(\y_T\mid X_T,D_C)=\mathbb E_\psi\Big[\textstyle\prod_tp(y_t\mid x_t,\psi)\,\Big|\,D_C\Big].
\]
The queries are independent given $\psi$, but not given $D_C$ alone: they share the unknown $\psi$, and this shared
uncertainty is epistemic, i.e., reducible with more data (\S\ref{sec:split}).
\S\ref{sec:epicl} builds this joint law from one process, \S\ref{sec:epicl-lat} mixes processes through a latent
variable, \S\ref{sec:plug} gives the joint law to any TFM, and \S\ref{sec:split} reads the epistemic/aleatoric split
from the three. Figure~\ref{fig:model} summarizes the architecture.

\subsection{EpICL: a warped Student-\texorpdfstring{$t$}{t} process conditioned in context}\label{sec:epicl}

\paragraph{A process emitted in context.} The network reads three sets of rows: the context $D_C$ with its labels, the
queries $X_T$, and copies of the context inputs $X_C$ without their labels. As in other TFMs, the representation of a query depends on
the context and on itself, never on the other queries, and the copy of a context input $x_c$ is processed exactly like a query. At
every query and copy, the head emits a mean $m(x)$, a noise variance $\sigma^2(x)>0$, an amplitude $v(x)$ and kernel
features $\varphi(x)\in\mathbb R^r$ ($r=32$). As they come from the in-context representation, all four depend on the
whole context: the process before conditioning is itself inferred in context. We write $m(x)$ for $m(x|D_C)$, and
likewise for the other outputs. The copies make this process consistent at the
context inputs, where the head reads the input on the same pathway as a query: the process at a context input and at a
query come from the same map.

\paragraph{The kernel.} The head defines a Gaussian process with heteroscedastic noise $\sigma^2(x)$ and the kernel
\begin{equation}\label{eq:kvv}
  k(x,x')=v(x)\,v(x')\exp\!\big(-\tfrac12\|u(x)-u(x')\|^2\big),
\end{equation}
with $u=\varphi/\sqrt r$: a radial basis function (RBF) kernel on features learned in context, as in deep kernel
learning \citep{wilson2016deep} but inferred by a forward pass instead of fitted to each dataset, multiplied by an
amplitude per row. Gaussian neural processes predict a covariance of this form \citep{markou2021efficient}. Here it is
the covariance of the process before conditioning, which is then conditioned exactly on the context labels. Its form gives four properties. It is positive semi-definite whatever the network outputs, as the
product of the rank-one kernel $v(x)v(x')$ and an RBF. Its diagonal is $k(x,x)=v(x)^2$: the
amplitude is the standard deviation of the function at $x$ before conditioning, which varies with $x$, so the process is non-stationary. It has no separate
length-scale: dividing by $\sqrt r$ makes $\|u-u'\|^2$ an average over the features, and the length-scale is carried by
the norm of $\varphi$. Finally, it has full rank, so the posterior variance can shrink at the context inputs while
staying large between and away from them (Appendix~\ref{app:kernel}).

\paragraph{Exact conditioning on the context labels.} For sets of rows $A$ and $B$, write $K_{AB}=[k(x_a,x_b)]$, $m_A$
for the means and $\Lambda_A=\operatorname{diag}(\sigma^2(x_a))$ for the noise, with $C$ and $T$ the rows of $X_C$ and
$X_T$. The context quantities are read at the copies of $X_C$.
Conditioning the process on the context labels gives, at the queries, the mean and covariance
\begin{align}
  \mu_T&=m_T+K_{TC}(K_{CC}+\Lambda_C)^{-1}(\y_C-m_C),\label{eq:mu}\\
  \Sigma_T&=\Gamma_T+\Lambda_T,\label{eq:sigma}\\
  \Gamma_T&=K_{TT}-K_{TC}(K_{CC}+\Lambda_C)^{-1}K_{CT},\nonumber
\end{align}
where $\Gamma_T$ is the posterior covariance of the function. The context labels thus enter twice: through the network,
as in any TFM, and through this update. The update always gives a valid covariance, whose variance shrinks at the
context inputs and returns to its value before conditioning, $v(x)^2$, away from them. It
costs one Cholesky factorization of the
$n\times n$ matrix $K_{CC}+\Lambda_C$.

\paragraph{Student-$t$ process and warp.} A Gaussian process has Gaussian marginals, and the scale of its uncertainty is
fixed by the kernel before the labels are seen. We add two mechanisms to relax this. First, the kernel and the noise share an
inverse-gamma scale with $\nu$ degrees of freedom, integrated out, which turns the process into a Student-$t$ process
\citep{shah2014student}. Conditioning stays in closed form: the queries follow a multivariate Student-$t$ law with
$\nu+n$ degrees of freedom, mean $\mu_T$ and covariance $\kappa\,\Sigma_T$. With $\beta$ the squared Mahalanobis norm
of the context residuals,
\begin{align}
  \beta&=(\y_C-m_C)^\top(K_{CC}+\Lambda_C)^{-1}(\y_C-m_C),\nonumber\\
  \kappa&=\frac{\nu+\beta-2}{\nu+n-2}.\label{eq:tp}
\end{align}
The uncertainty grows when the context residuals are larger than the process before conditioning expects ($\beta>n$) and shrinks otherwise,
and its tails are heavier when $n$ is small. A single $\nu\ge3$ is learned. Second, a monotone rational-quadratic
spline $w(\cdot\mid x)$ emitted per row maps each label to the space where the process lives, as in warped GPs
\citep{snelson2003warped}: Eqs.~\eqref{eq:mu}--\eqref{eq:tp} apply to the warped labels $w(\y)$, and the density of the
labels stays exact through the Jacobian,
\begin{multline}\label{eq:lik}
  \log p(\y_T\mid X_T,D_C)=\log t_{\nu+n}\big(w(\y_T);\,\mu_T,\,\kappa\Sigma_T\big)\\
  +\textstyle\sum_{t}\log w'(y_t\mid x_t),
\end{multline}
where $t_{\nu+n}(\cdot\,;\mu_T,\kappa\Sigma_T)$ is the density of the multivariate Student-$t$ law above, with $\nu+n$
degrees of freedom, mean $\mu_T$ and covariance $\kappa\Sigma_T$ (Eq.~\eqref{eq:mvt}), and
$w'(y\mid x)={\partial w(y\mid x)/\partial y}$.
The warp shapes the marginals (skewed, bounded or saturating labels). As it is monotone, quantiles and function draws
are exact. Appendices~\ref{app:tp} and~\ref{app:warp} derive Eqs.~\eqref{eq:mu}--\eqref{eq:lik}.

\paragraph{Training objective.} EpICL is trained on datasets from a synthetic prior (\S\ref{sec:pretrain}) by
minimizing the exact joint negative log-likelihood (NLL) of the query block, $\mathcal L=-\frac1T\log p(\y_T\mid X_T,D_C)$
from Eq.~\eqref{eq:lik}, in closed form and in one forward pass. The joint objective matters for the split. Under a
marginal objective, every division of the predictive variance between function and noise fits equally well
\citep[Prop.~1]{bergna2026decoupled}. Under the joint one, with independent noise, the covariance between distinct
queries is the function's alone, so the joint likelihood rewards the right split (\S\ref{sec:metric} and Appendix~\ref{app:ident}).

\subsection{EpICL-Lat: a latent over processes}\label{sec:epicl-lat}

\paragraph{Neural processes.} Neural processes (NPs) meta-learn a map from a context set to a predictive law over
functions \citep{garnelo2018conditional,garnelo2018neural}. A conditional NP encodes the context deterministically and
decodes each query independently, so its predictions are marginal, as are those of a TFM. A latent NP adds a global
latent variable $z$, drawn given the context from a learned encoder $q(z\mid D_C)$, and a decoder $p(y\mid x,z)$ that factorizes over the queries given $z$:
draws of $z$ give coherent function draws, and the uncertainty about the function lives in $z$. Attentive and
transformer NPs improve the encoder \citep{kim2019attentive,nguyen2022transformer}, and the latent is trained through
an evidence lower bound with an amortized posterior, or through a Monte-Carlo estimate of the marginal likelihood
\citep{foong2020meta}. Other NPs model the joint law directly, with a predicted Gaussian covariance
\citep{markou2021efficient,markou2022practical} or autoregressive rollouts \citep{bruinsma2023autoregressive}. As the decoder factorizes
given $z$, a latent NP must carry through $z$ both the dependence between queries and the fit to the context, and
latent NPs tend to underfit their context \citep{kim2019attentive}.

\paragraph{A latent over processes.} EpICL-Lat keeps the architecture of a latent NP. Latent draws
$z_k\sim\N(0,I_{16})$, $k=1,\dots,K$, enter the network (a learned linear map of $z_k$ is added to the representation
of every row in an intermediate in-context layer), so that everything the head emits changes with $z_k$:  mean, noise, kernel and warp. Each draw thus defines its own EpICL process, with parameters $\theta_k=\theta(D_C,z_k)$. Two
things change with respect to a NP. First, the decoder of each draw is an EpICL process conditioned exactly on the
context labels (\S\ref{sec:epicl}): it fits the context and its uncertainty shrinks near the context rows on its own, and the latent only
carries what the context leaves uncertain about the process, such as its length-scale, amplitude, noise level or
marginal shape. Second, the prior $q(z\mid D_C)$ of the latent is not learned: since the decoder already sees the context, a fixed
$\N(0,I)$ suffices, and the update by the data is left to the weights below.

\paragraph{Training objective.} Given $z$, the labels follow the process of $z$, and Bayes' formula gives
$p(z\mid D_C)\propto\N(z;0,I)\,p(\y_C\mid X_C,z)$. The predictive law integrates the latent out against this
posterior. Writing the integral and the normalizer of the posterior as expectations under $\N(0,I)$, and averaging
over $K$ draws $z_k\sim\N(0,I)$ instead, gives its self-normalized importance-sampling estimate, with the prior as
proposal:
\begin{align}
  p(\y_T\mid X_T,D_C)&=\textstyle\int p(\y_T\mid X_T,D_C,z)\,p(z\mid D_C)\,dz\nonumber\\
  &\approx\textstyle\sum_{k=1}^K\omega_k\,p(\y_T\mid X_T,D_C,z_k),\label{eq:mix}\\
  \omega_k&=\frac{p(\y_C\mid X_C,z_k)}{\sum_{j=1}^Kp(\y_C\mid X_C,z_j)}.\nonumber
\end{align}
The draws that explain the context get the mass. Both densities are in closed form: $p(\y_T\mid X_T,D_C,z_k)$ is
Eq.~\eqref{eq:lik} under the conditioned process of draw $k$, and the evidence is the density of the context labels
under its process \emph{before conditioning}, read at the copies of $X_C$,
\begin{align*}
  p(\y_C\mid X_C,z_k)&=t_\nu\big(w_k(\y_C);\,m_{k,C},\,K_{k,CC}+\Lambda_{k,C}\big)\\
  &\quad\times\textstyle\prod_cw_k'(y_c\mid x_c),
\end{align*}
at no extra cost, as the conditioning reuses its Cholesky factor. As the network computes this process from $D_C$, the labels are used twice. The evidence is then a score of the
context, not a density of $\y_C$, so the weights are a learned weighting of the draws rather than an exact posterior.
Eq.~\eqref{eq:mix} remains a valid density of $\y_T$, which the loss below trains (Appendix~\ref{app:lat}). The loss is the negative log-likelihood of
Eq.~\eqref{eq:mix} on the whole block, for a dataset from the synthetic prior and fresh draws $z_{1:K}$,
\begin{equation}\label{eq:ml}
  \mathcal L=-\frac1T\log\textstyle\sum_{k=1}^K\omega_k\,p(\y_T\mid X_T,D_C,z_k),
\end{equation}
a ratio of importance-sampling estimates of $p(\y_C,\y_T)$ and $p(\y_C)$, consistent as $K\to\infty$ and biased at
finite $K$. Gradients flow through the weights as well as through the processes, only the relative evidence of the
draws matters, and there is no encoder and no evidence lower bound. 

\subsection{EpICL's joint law for any model}\label{sec:plug}

TFMs are progressing quickly, and EpICL's predictive power for marginals might not be competitive for long. We employ \emph{copula coupling} \citep{schefzik2013uncertainty} to transform EpICL's marginals into those of another TFM while leaving its copula intact. A joint law over the queries has two ingredients: the law of each query on its own, its
\emph{marginal}, and the law of their ranks, its \emph{copula}. The copula encodes the way the queries vary together. Copula coupling keeps the copula of EpICL and swaps its marginals, without retraining either model. We name the result after both models. \textbf{KumoL-Epi} has the marginals of
Kumo \mbox{Tabular-L} and the copula of EpICL. 



A joint draw of KumoL-Epi is a joint draw $\hat{\y}_T$ of EpICL in which each value is replaced
by the quantile of Kumo \mbox{Tabular-L} at the same rank, $y_t=F_t^{-1}\big(F^{\mathrm{Ep}}_t(\hat y_t)\big)$, with $F_t$ and
$F^{\mathrm{Ep}}_t$ the marginal cumulative distribution functions (CDFs) of Kumo \mbox{Tabular-L} and EpICL. Each $y_t$ then
follows the marginal of Kumo \mbox{Tabular-L} exactly, and the queries keep the ranks of EpICL. The law of these ranks is the
\emph{copula} of EpICL: every joint law with continuous marginals is its marginals plus its copula
\citep{sklar1959fonctions}. Read the other way, with $h_t(y_t)=(F^{\mathrm{Ep}}_t)^{-1}\big(F_t(y_t)\big)$ the value of
EpICL at the rank of $y_t$, the joint NLL of KumoL-Epi per query is the marginal NLL of Kumo \mbox{Tabular-L} minus
$\frac1T\log c$. The dependence term $\log c$ compares how likely EpICL finds the matched values $h_t(y_t)$ together
and one by one, and is positive when the labels vary together as EpICL expects. It is in closed form for EpICL, whose
copula is a $t$ copula, and computed by bisection for EpICL-Lat (Appendix~\ref{app:copula}).

\subsection{Epistemic and aleatoric uncertainty}\label{sec:split}

The predictive spread at a query $x_t$ has two sources: the uncertainty about the noise-free function given the
context, which more data near $x_t$ would remove (epistemic), and the noise of the label around this function, which no
amount of data removes (aleatoric). Our goal is to split the predictive variance into these two parts,
$\operatorname{Var}(y_t\mid x_t,D_C)=\se^2(x_t)+\sa^2(x_t)$. Let $\psi$ be the unknowns that all rows share, the function
among them, given which the labels are independent. The law of total variance over $\psi$
\citep{kendall2017uncertainties,depeweg2018decomposition} induces the decomposition:
\begin{equation}\label{eq:ltv}
  \begin{aligned}
    \se^2(x_t)&=\Var_\psi\big(\mathbb E[y_t\mid\psi]\big),\\
    \sa^2(x_t)&=\mathbb E_\psi\big[\Var(y_t\mid\psi)\big].
  \end{aligned}
\end{equation}
Here, $\mathbb E[y_t\mid\psi]=g(x_t)$ is the noise-free function at $x_t$, so $\se^2$ is the variance of the function and
$\sa^2$ the mean variance of the noise around it.

\paragraph{Uncertainty decomposition for EpICL.} EpICL writes each query label as a function of three standard random variables
(Appendix~\ref{app:tp}),
\begin{equation*}
\begin{aligned}
  y_t&=Y_t(r,\xi_t,\varepsilon_t)\\
  &=w^{-1}\Big(\mu_t+\sqrt{\kappa r}\,\big(\gamma_t\,\xi_t+\sigma(x_t)\,\varepsilon_t\big)\;\Big|\;x_t\Big),
\end{aligned}
\end{equation*}
with $\gamma_t=[\Gamma_T]_{tt}^{1/2}$. The scale $r$ of the Student-$t$ process and the function $\xi_t\sim\N(0,1)$,
correlated across queries through $\Gamma_T$, introduce dependencies between rows, while the noise $\varepsilon_t\sim\N(0,1)$ is drawn
afresh for every label. With $g(x_t)=\mathbb E_\varepsilon\big[Y_t(r,\xi_t,\varepsilon)\big]$ the function in the units of
$y$ and $\bar y_t=\mathbb E_{r,\xi}[g(x_t)]$ the predictive mean, Eq.~\eqref{eq:ltv} reads
\begin{equation}\label{eq:split}
\begin{aligned}
  \se^2(x_t)&=\mathbb E_{r,\xi}\Big[\big(g(x_t)-\bar y_t\big)^2\Big],\\
  \sa^2(x_t)&=\mathbb E_{r,\xi,\varepsilon}\Big[\big(Y_t(r,\xi_t,\varepsilon_t)-g(x_t)\big)^2\Big].
\end{aligned}
\end{equation}
With the identity warp, $\se^2=\kappa\,[\Gamma_T]_{tt}$, the posterior variance of the function, and
$\sa^2=\kappa\,\sigma^2(x_t)$, the noise. With the warp, both terms are computed by Gauss--Hermite quadrature
\citep{golub1969calculation} over at most three dimensions, without sampling, and fixing $(r,\boldsymbol\xi)$ on a grid
of inputs gives the coherent function draws of Figure~\ref{fig:teaser}. Appendix~\ref{app:split} derives the split of
the four models: EpICL, EpICL-Lat, whose epistemic part adds the spread between its latent draws, and KumoL-Epi and
KumoL-Epi-Lat, which keep the total variance of Kumo \mbox{Tabular-L} and split it with the weights of EpICL.

\section{Pretraining and Inference}\label{sec:pretrain}

EpICL is a head: it can be trained from scratch with any in-context architecture, or on top of a released TFM. We
take the second route, which keeps the TFM's representation of datasets at a fraction of its pretraining cost.

\paragraph{On top of a released TFM.} We freeze the trunk of a released TFM up to the input of its in-context layer
$L-2$ and train the rest: the last two in-context layers, the final normalization and the output MLP, whose last linear
layer is replaced by one that emits the parameters of the process, with the warp initialized at the identity. For EpICL-Lat, the
latent is added at the input of layer $L-2$: the frozen part runs once, and only the last two layers and the head run
once per draw. The final models use the trunk of Kumo Tabular \citep{qu2026kumo}, small (S) and large (L), the
strongest open-weight tabular regressors when we trained them. The linear algebra of the process, which follows the
network, runs in float64 with a small jitter.
The training datasets are drawn on the fly from the synthetic prior of Kumo Tabular \citep{qu2026kumo}, with a
curriculum on the context size from 1 to 10K rows. Appendix~\ref{app:pretrain} gives the prior, the curriculum, the
optimization, the preprocessing and precision and the numerics, and Appendix~\ref{app:ablation} the search that chose the head.

\paragraph{Inference.} A prediction is one forward pass over the context, the queries and the copies of $X_C$,
followed by the closed-form conditioning of \S\ref{sec:epicl}. The factorization costs $O(n^3)$ and is shared by all
queries, which add $O(n^2T+nT^2)$. As the queries do not attend to each other, a long test set can be split into
blocks, each scored jointly against the same context, and we use blocks of at most 1K queries. EpICL-Lat repeats the
last two layers, the head and the conditioning for each of its $K=32$ draws. When the $(n+T)^2$ float64 matrices of
all draws do not fit in memory, it conditions them in successive groups, so that all draws stay exact at every
context size, at the cost of time. Exact conditioning
thus runs on every context of our protocol, up to 19K rows. KumoL-Epi needs no training of its own: it runs Kumo \mbox{Tabular-L} and EpICL once each, then
Eqs.~\eqref{eq:lcop}--\eqref{eq:tcop}. The uncertainty decomposition adds, for every query, the quadrature of \S\ref{sec:split}, whose cost does not depend on $n$. Runtimes are reported in \S\ref{sec:bench}.

\paragraph{Large contexts.} Exact conditioning costs $O(n^3)$ time and $O(n^2)$ memory: in float64, one $(n+T)^2$
kernel matrix takes 29\,GB at $n=60$K. Replacing the RBF factor of Eq.~\eqref{eq:kvv} by $D$ random Fourier features
\citep{rahimi2007random} gives a kernel of rank $D$, which brings the conditioning down to $O(nD^2+D^3)$ time and
$O(nD)$ memory (0.5\,GB at $n=60$K for $D=1024$). The price is an approximate kernel, whose posterior variance can be
too small far from the data. Appendix~\ref{app:rff} gives the construction.

\paragraph{Ablation studies.} Appendix~\ref{app:ablation} reports extensive ablations of our model
(Tables~\ref{tab:ablation}--\ref{tab:ablation-np}). In particular, they compare EpICL with current neural process
models \citep{garnelo2018neural,kim2019attentive} trained in the same conditions, and show that our approach gives
much better joint laws.

\section{Experiments}\label{sec:exp}
\setcounter{dbltopnumber}{1}\setcounter{topnumber}{1} 
\begin{figure*}[t]
\centering
\includegraphics[width=\textwidth]{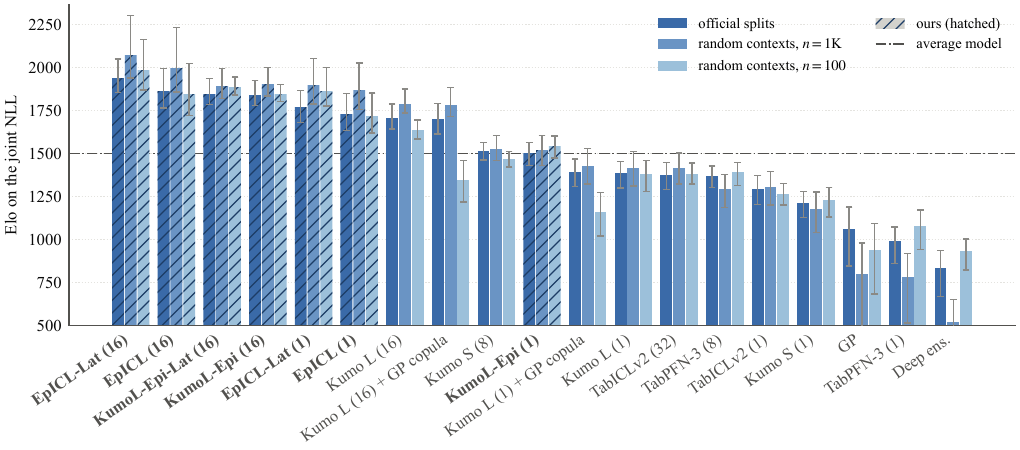}
\caption{Elo on the joint NLL on BeyondArena, with 95\% bootstrap intervals, on the official splits (dark, contexts
of up to 19K rows) and on 5 random contexts per dataset, of 1K rows on the 25 datasets with at least 1.3K rows (middle)
and of 100 rows on all 38 datasets (light). Models go from best to worst by their Elo on the official splits. Ours are hatched. In parentheses, the number of estimators of the TFM (for EpICL, of views of
the dataset).
The dash-dotted line is the average model. The Elo scores are fitted on all models, including variants left out of the
plot, whose results are in Appendix~\ref{app:bench}.}
\label{fig:elo}
\end{figure*}

The experiments come in two parts. The first part is a benchmark a benchmark of the joint negative log-likelihood of the queries on BeyondArena (\S\ref{sec:bench}).
The second part explores different applications of the proposed model, consistently demonstrating high-impact improvements on a wide range of new tasks (\S\ref{sec:apps}). 
Appendix~\ref{app:baselines} describes the baselines of each experiment. All comparisons are
paired over datasets, and $m_{\pm h}$ denotes a mean with the half-width of its 95\% Student interval
(Appendix~\ref{app:bench} gives the intervals of Elo scores and medians).

\subsection{Benchmark: joint predictive laws on BeyondArena}\label{sec:bench}

\paragraph{Benchmark.} We use 38 of the 44 regression tasks of BeyondArena \citep{purucker2026beyond}, which include
the 13 of TabArena \citep{erickson2025tabarena}, leaving aside the 6 tasks whose data files exceed 100\,MB. Table~\ref{tab:tables} (Appendix~\ref{app:tables}) shows the datasets used for every experiment. We use the first repetition
(repeat~0) of the official splits of each task: a 3-fold cross-validation for the 31 tasks with i.i.d.\ or grouped splits,
and for the 7 time-split tasks one fold that trains on earlier rows and tests on later ones. On the 11 tasks with more
than 20K rows, we keep a random subset of 20K rows, the same for every model. The context is the whole training fold (median 2551 rows, up to 19K),
and the test fold is scored in
blocks of at most 1K queries, each jointly against the same context. As the epistemic part is
larger with fewer rows, a second protocol draws 5 random contexts per dataset, of $n=100$ and of $n=1$K rows, on every
dataset large enough for them (Table~\ref{tab:tables}, Appendix~\ref{app:tables}). Each context is scored on one block of at most 300 queries, a third of the rows on datasets with fewer than 900. Labels
are standardized with the statistics of the context, so that NLLs are in nats per query of a standardized label.

\paragraph{Models.} The baselines are four TFMs, Kumo \mbox{Tabular-L} and S, TabICLv2 and TabPFN-3 \citep{grinsztajn2026tabpfn3}, respectively with a 
number of estimators (16, 8, 32 and 8, in parentheses) and with one estimator. We add an exact GP with a Mat\'ern-5/2
kernel, the standard choice for GP regression \citep{rasmussen2006gaussian}, fitted by marginal likelihood, and a deep
ensemble of 5 multilayer perceptrons (Appendix~\ref{app:base-shared}). A GP copula ties the marginals of Kumo \mbox{Tabular-L}, with 16 or 1 estimators, by the correlations of this GP fitted on the context: it tests whether our dependence beats a
classical one at the same marginals. The TFMs output marginal laws only, so their joint NLL is the sum of their marginal ones. We report EpICL and EpICL-Lat, and also transfer their copulas to Kumo Tabular-L, TabPFN-3, and TabICLv2, denoted by the -Epi and -Epi-Lat suffixes. Implementation details for several estimators are deferred to Appendix~\ref{app:cop}. TabPFN-3-Epi and TabICLv2-Epi tie the marginals
of TabPFN-3 and TabICLv2, with 8 estimators each, by the copula of EpICL. On the 7 datasets with more than
100 features, only the GP sees a PCA, to 100 inputs. Every other model sees all
the columns, each with its own handling of wide datasets. On the other 31 datasets, all models see the same inputs.

\paragraph{Metrics.}\label{sec:metric} We score a model by the joint NLL of a block of $T$ queries, per query,
$\mathrm{NLL}_{\mathrm{joint}}=-\frac1T\log p(\y_T\mid X_T,D_C)$, alongside the marginal scores (marginal NLL, CRPS,
MSE), which score each query on its own. The joint NLL is strictly proper for the joint law of the block: its
expectation is minimized by the true joint law only \citep{gneiting2007strictly}, whereas any law with the right
marginals minimizes the marginal scores, whatever its dependence. This dependence is epistemic: the labels are independent given the unknowns $\psi$ that all rows share
(\S\ref{sec:split}), so two queries covary only through the uncertainty about $\psi$,
$\operatorname{Cov}(y_t,y_s\mid D_C)=\operatorname{Cov}\big(g(x_t),g(x_s)\mid D_C\big)$ with
$g(x)=\mathbb E[y\mid x,\psi]$, which is $\se^2$ for two queries at the same input (Proposition~\ref{prop:rep}). As the joint NLL per query depends on how many
queries are scored together, every model is scored on the same blocks. Models that output quantiles, such as
TabICLv2 and Kumo Tabular, get the density of a quantile function linear between their 999 levels, with exponential
tails, as in TabICLv2's code. We rank the models by their Elo score on the joint NLL (Appendix~\ref{app:bench}).

\paragraph{Our models are state-of-the-art under every protocol.} Our models hold the five highest Elo scores under
every protocol, with whole training folds as with 1K or 100 context rows (Figure~\ref{fig:elo}). EpICL-Lat (16) leads
under every protocol. Kumo
\mbox{Tabular-L} (16), the strongest existing TFM, ranks below our models. With a single estimator, EpICL-Lat and
EpICL have a higher Elo score than Kumo \mbox{Tabular-L} with its 16 estimators. KumoL-Epi (16) also achieves a smaller joint NLL on 36 of the 38 datasets than Kumo Tabular-L (16). As the marginals are equal, the whole gain over it comes from
the dependence of EpICL.

\paragraph{The gain comes from the dependence EpICL learned, not from any copula.} On the same marginals of
Kumo \mbox{Tabular-L}, the copula of the GP fitted on the context does not help consistently: it is often worse than no dependence.

\begin{figure*}[t]
\centering
\includegraphics[width=\textwidth]{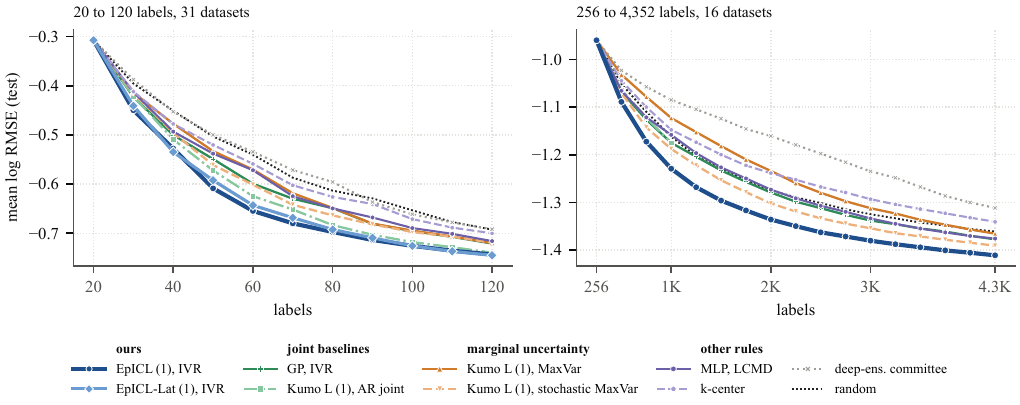}
\caption{Batch active learning with real labels, every rule scored by Kumo \mbox{Tabular-L}: mean log RMSE on the test rows
against the number of labels, the log averaged over seeds and then over datasets. Left: from 20 to 120 labels (20 initial, then batches of 10). Right: from 256 to
4,352 labels (256 initial, then batches of 256), the budget of \citet{holzmuller2023framework}, where the AR joint of Kumo \mbox{Tabular-L} is a light version, run on the first 3 batches. Appendix~\ref{app:al} gives the error relative to random acquisition (Figure~\ref{fig:al-rel}) and the other
rules.}
\label{fig:al-curves}
\end{figure*}

\paragraph{The dependence of EpICL carries over to other TFMs.} The copula of EpICL was trained on the trunk of
Kumo \mbox{Tabular-L}, yet on the marginals of TabPFN-3 and TabICLv2 it lowers the joint NLL on 35 of the 38 datasets for the official split (Table~\ref{tab:paired}).

\paragraph{With large contexts, the marginals matter more.} As the context grows, the posterior over $P_{Y|X}$ contracts,
so the epistemic part fades, and with it the dependence between queries. On i.i.d.\ data, the gain of the dependence
shrinks from $n=100$ to $n=1$K, and the marginals weigh more. On the official splits, those of Kumo \mbox{Tabular-L} stay a little better than the one of our models (Table~\ref{tab:bench-ci}). 
EpICL also sees far fewer large datasets in
training than these TFMs, for lack of GPU time: only its last two stages, 22K steps, go beyond 1K context rows
(Appendix~\ref{app:pretrain}). Training on the joint law costs marginal likelihood too (Appendix~\ref{app:ablation}).
This is why KumoL-Epi takes its marginals from the base model.

\paragraph{Our marginals fall behind on a few datasets, the copulas do not.} The marginal NLL of EpICL (16) is lower
than that of Kumo \mbox{Tabular-L} (16) on 22 of the 38 datasets, but higher by more than 0.1~nats on 12 of them, and
by 0.65 to 1.5~nats on five of the seven datasets with discrete labels (Tables~\ref{tab:per-dataset-marg}
and~\ref{tab:per-dataset-joint}, Appendix~\ref{app:bench}). We suspect the warp: a smooth monotone map of a
Student-$t$ law cannot put spikes on the few values of a discrete label, which the 999 quantiles of Kumo
\mbox{Tabular-L} can. At equal marginals, the copula of EpICL is more consistent. For applications
where the marginals matter most, we thus recommend the copula versions.

\paragraph{The dependence helps most on unseen groups.} Some tasks are not iid: their rows come in groups, such as
patients, videos or hardware configurations, and the official split keeps whole groups out of the context. The test
rows of a new group are then clearly out of distribution with respect to the context. On these tasks, the gain of the
joint law is even larger than on iid splits, which suggests that the model separates its two sources of uncertainty
well. A joint law matters most when the test rows differ from the context.

\paragraph{Cost.} With 100 or 1K context rows, EpICL (1) takes less than a second per context (Table~\ref{tab:cost}, Appendix~\ref{app:cost}). Over the whole training folds, its exact
conditioning, cubic in the context size, makes it 1.4 times as long as Kumo \mbox{Tabular-L} (1), and EpICL (16) 4.3
times as long as Kumo \mbox{Tabular-L} (16). These times are measured on one NVIDIA RTX 8000.

\subsection{Applications of the joint law and the split}\label{sec:apps}

We now ask what the joint law and its split bring beyond the joint NLL, in five use-cases where the marginal law of a TFM is
not enough: choosing rows to label (\S\ref{sec:app-al}), intervals for treatment effects on groups
(\S\ref{sec:app-cate}), predicting the spread of an aggregate (\S\ref{sec:app-agg}), estimating the Bayes risk (\S\ref{sec:app-bayes}), and
credible intervals for functionals of $P(Y\mid x)$ (\S\ref{sec:app-func}). Two other uses, decisions on a total of outcomes and flagging queries unlike the context, are in
Appendices~\ref{app:dec} and~\ref{app:ood}. 
Our main models are EpICL and EpICL-Lat. For the uses with larger
contexts, the Bayes risk and the credible intervals, we also show KumoL-Epi: it has the marginals of Kumo \mbox{Tabular-L}, so every gain over Kumo
\mbox{Tabular-L} comes from the joint law or the split. The baselines run at their default settings, and Appendix~\ref{app:time} gives the compute time of every model. The GP and
the deep ensemble are classical joint laws, and a TFM that samples its own draws autoregressively is the costly joint
alternative. 

\paragraph{Semi-synthetic BeyondArena.} For those uses that need the ground-truth $P_{Y|X}$ to score the models, we keep
the real inputs of BeyondArena and generate the labels from a semi-synthetic ground truth: the 999 out-of-fold quantiles of
gradient-boosted trees (LightGBM, \citealp{ke2017lightgbm}, not a TFM) fitted on each dataset, recalibrated to nominal coverage on the real labels
and smoothed. We then know $\mathbb E[Y\mid x]$ and $\operatorname{Var}(Y\mid x)$ (for the Bayes risk)
for every row. We
use 36 of the 38 datasets. On the other two, the labels are censored or mostly zero, and the quantiles of the trees do
not describe them well.

\subsubsection{Batch active learning}\label{sec:app-al}

\paragraph{Setup.} Which rows should be labeled next, so that the error falls fastest? At each step, a rule picks a
batch of rows to label from an unlabeled pool. We use integrated variance reduction \citep[IVR,][]{cohn1996active}: it picks the
batch whose labels would most reduce the epistemic variance of the function at the test inputs, from the joint covariance that EpICL or EpICL-Lat produce in one pass. We compare it with
uncertainty sampling (MaxVar), committees, $k$-center \citep{sener2018active}, LCMD \citep{holzmuller2023framework}, IVR
under other covariances (a GP, or the autoregressive joint of a TFM) and stochastic batch acquisition \citep{kirsch2023stochastic},
at two budgets, from 20 to 120 labels and from 256 to 4,352. Every rule's labels are scored by the same predictor, so that only the acquisition differs
(Appendices~\ref{app:al} and~\ref{app:base-al}).

\paragraph{IVR under EpICL is the best rule at both budgets.} It has the lowest
error after every batch, against every baseline we ran, and its lead peaks early in the budget, under EpICL
as under EpICL-Lat. At the large budget, it reaches the error of random acquisition with a median of 20 to 30\% fewer labels, and the gain is largest where the error
still falls with labels. Random acquisition is notoriously hard to beat: popular active learning
rules often fail to \citep{emam2021active}. IVR under EpICL beats it by a wide margin. At the large budget, the
only other rules that beat it use our covariance, or draw each batch at random in proportion to an uncertainty.
Details can be found in Appendix~\ref{app:al}.

\paragraph{Marginal uncertainty does not pick good batches.} MaxVar with any TFM and the committees gain
at most about half as much as IVR at the small budget, and none of them beats random acquisition at the large one.
Drawing each batch at random in proportion to the uncertainty, rather than taking its largest values
\citep{kirsch2023stochastic}, helps at the large budget, not at the small one. 

\paragraph{The covariance matters more than the criterion.} Under a GP fitted to the context, the same criterion gains
about half as much at the small budget and nothing at the large one. LCMD spreads each batch under the tangent
kernel of its network. Given the covariance of EpICL instead, it improves, but stays behind IVR under that
same covariance.

\paragraph{IVR beats the costly joint alternative, at a ninth of its cost.} At the small budget, among the rules that do not use our covariance, only the
autoregressive joint of Kumo \mbox{Tabular-L} comes close, for about nine times the compute. At the large budget it is out of
reach: a light version, restricted to three batches, already costs more than the whole run of IVR, and does no better
than random acquisition.

\paragraph{Ensembles do not replace the joint law.} Committees of forests or of deep ensembles do no better than random
acquisition.

\subsubsection{Intervals for treatment effects on groups}\label{sec:app-cate}

\paragraph{Setup.} A hospital wants the effect of a treatment on its own patients, not on one patient or on the whole
population. The effect on a unit with covariates $x$ is $\tau(x)=\mathbb E[Y\mid x,\text{treated}]-\mathbb E[Y\mid
x,\text{control}]$. It is never observed, as each unit receives only one of the two arms. We follow the protocol of
\citet{schulman2026unitlevel}. Their six benchmarks have 40 datasets each, of 747 to 4.8K units. Four are simulated, and
IHDP \citep{hill2011bayesian} and ACIC 2016 \citep{dorie2019automated} have real covariates and simulated outcomes. The
target is the mean effect $\theta_S=k^{-1}\sum_{i\in S}\tau(x_i)$ over a random subset $S$ of $k$ units, from one unit ($k=1$) to all of them
($k=n$, the average treatment effect, ATE). Each model gives a 95\% interval for $\theta_S$, scored by its coverage, at 16
subset sizes (Appendix~\ref{app:cate}).

\begin{figure}[t]
\centering
\includegraphics[width=\columnwidth]{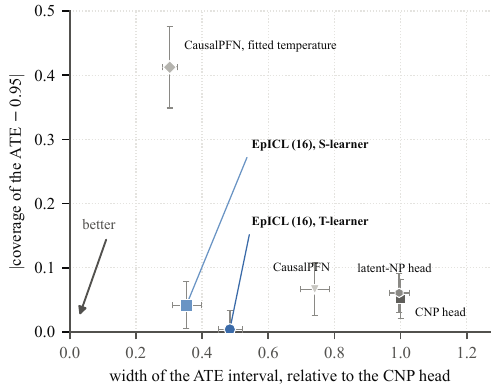}
\caption{Intervals for the ATE on the six benchmarks of \citet{schulman2026unitlevel} (240 datasets): distance of the
coverage of the 95\% interval to its nominal level, against the width of the interval relative to that of the CNP head
(geometric mean over datasets). Appendix~\ref{app:cate} gives the coverage at every subset size (Figure~\ref{fig:cate-k}) and per
benchmark (Table~\ref{tab:cate}).}
\label{fig:cate}
\end{figure}

\begin{figure*}[t]
\centering
\includegraphics[width=\textwidth]{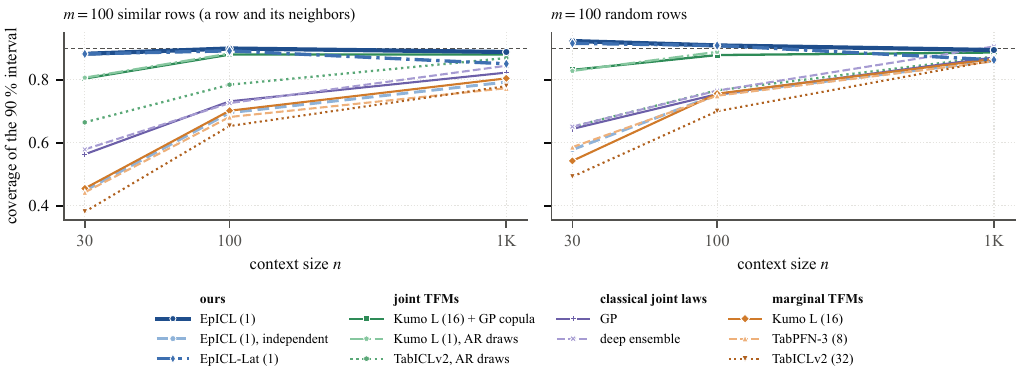}
\caption{Uncertainty quantification for aggregates of outcomes on BeyondArena, real labels: coverage of the 90\% interval of the sum of $m=100$ test
rows against the context size $n$, for a row and its 99 nearest neighbors (left) and for random rows (right). Mean over
datasets. EpICL (1), independent: its marginals, drawn independently. Dashed: the nominal 0.90.}
\label{fig:totals}
\end{figure*}

\paragraph{Models.} \citet{schulman2026unitlevel} show that CausalPFN \citep{balazadeh2025causalpfn}, a TFM for causal
effects, combines the laws of single units as if their errors were independent, and covers less and less as $k$ grows.
Their fix is two heads trained on the hidden states of the frozen CausalPFN to predict $\theta_S$. We use EpICL as it is, with no training on causal tasks, and build two learners from it
\citep{kunzel2019metalearners}. The T-learner reads the treated units as the context of one joint law of
$\mathbb E[Y\mid x]$ over all the units, and the controls as the context of a second one, independent of the first. The
S-learner reads all the units as one context, with the arm as an extra input.

\paragraph{EpICL is as well calibrated as heads trained for the task, with intervals twice as narrow.} Over the 240 datasets, its T-learner interval covers the ATE $0.95_{\pm0.03}$ of the time, against
$0.90_{\pm0.03}$ for the CNP head and $0.89_{\pm0.03}$ for the latent NP. Its coverage stays close to 0.95 at every
subset size, as theirs does. Its intervals are 2.1 times narrower than those of the CNP head. Its error on $\tau(x)$ is lower than theirs on three of the six benchmarks, and a little more than half of
theirs on average (Table~\ref{tab:cate}, Appendix~\ref{app:cate}). As an S-learner, EpICL is more accurate still,
with a lower error than both heads on all six benchmarks, and covers the ATE $0.91_{\pm0.04}$ of the time, with intervals
2.8 times narrower than those of the CNP head.

\paragraph{The dependence does the work.} CausalPFN with its own calibration, which treats the units as independent, covers the ATE only $0.54_{\pm0.06}$ of the
time, with intervals narrower than ours.

\subsubsection{Uncertainty quantification for aggregates of outcomes}\label{sec:app-agg}

\begin{figure*}[t]
\centering
\includegraphics[width=\textwidth]{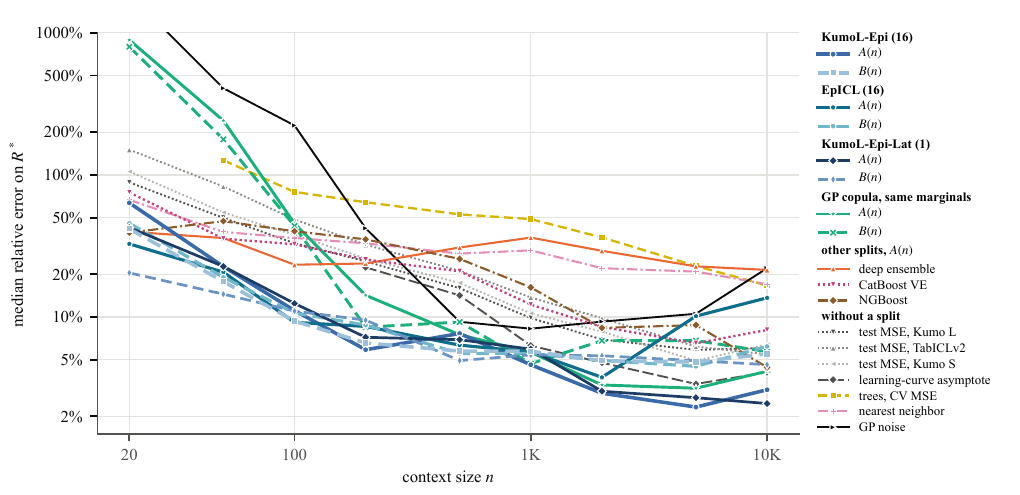}
\caption{Bayes risk on semi-synthetic BeyondArena (36 datasets): median over datasets of the relative error of each
estimate of $R^*$, $\exp|\log(\text{estimate}/R^*)|-1$, against the context size (points with at least 10 datasets).
Blue: $A(n)$, the mean aleatoric variance of KumoL-Epi (16), EpICL (16) and KumoL-Epi-Lat (1), and $B(n)$,
the test MSE of each times the aleatoric share of its predictive variance.}
\label{fig:bayes}
\end{figure*}

\paragraph{Setup.} A grid operator forecasts the electricity production of many plants, but what they need is their
total, the sum of their productions. Plants in similar conditions, such as the wind farms of one region, share the
errors of the model: if it overestimates one, it likely overestimates the others. The interval of the sum then depends
on how these errors move together, which only a joint law provides. An interval that treats them as independent is too
narrow. Each model gives a 90\% interval for the sum of 100 test rows, either similar rows, like the wind farms of one
region, or random rows, like the plants of the whole country, and we score how often it covers the observed sum, 0.90
when the spread is right, at several context sizes (Appendix~\ref{app:agg}). The same joint draws give an interval
for any other aggregate, such as an average, a weighted sum, a maximum or the number of plants below a threshold.

\paragraph{Why the dependence matters.} With additive noise,
\begin{align*}
  \operatorname{Var}(S_G\mid D_C)&=\textstyle\sum_{i\in G}\operatorname{Var}(Y_i\mid D_C)\\
  &\quad+\textstyle\sum_{i\neq k}\operatorname{Cov}\big(f(x_i),f(x_k)\mid D_C\big),
\end{align*}
where $S_G=\sum_{i\in G}Y_i$ is the sum over a group $G$ of $m$ rows. The first term grows like $m$, as independent
errors partly cancel in the sum. For similar rows the covariances are close to the variances of the function, so the
second term grows like $m^2$ and dominates: the spread of the sum is epistemic. 

\paragraph{EpICL is calibrated on totals, marginal laws are overconfident.} As shown in Figure~\ref{fig:totals}, with 30 context rows,
EpICL covers the sum of 100 similar rows $0.88_{\pm0.04}$ of the time, and it stays between 0.88 and 0.92 for
both kinds of group and every context size. EpICL-Lat does as well with few context rows, and covers
a little less with 1K context rows. Kumo \mbox{Tabular-L} (16) covers that sum only $0.46_{\pm0.04}$ of the time,
and so do the marginals of EpICL made independent: the dependence does all the work. The GP and the deep
ensemble, although joint, reach only 0.56 and 0.58. Every marginal law covers less as the group grows (Appendix~\ref{app:agg}).

\paragraph{Our dependence beats the other joint laws.} A GP copula fitted to the context, on the marginals of
Kumo \mbox{Tabular-L} (16), covers less with few context rows (0.80 against 0.88 for similar rows at $n=30$), and
about as well from $n=100$. Kumo \mbox{Tabular-L} sampling its own draws does as well
as the GP copula, but needs hundreds of passes through the model per context, which is too slow with 1K context rows.
TabICLv2 sampling its own draws stays overconfident.

\paragraph{Our models also take the best decisions on a total.} An additional experiment asks the models to take a
decision on a total, not only to predict its spread. A hospital, for instance, must stock blood for its next
100 patients, and running out costs far more than a unit that expires. We pose such decisions on semi-synthetic
BeyondArena, where the best decision is known (Appendix~\ref{app:dec}). Our models
have by far the lowest regret: every TFM has about twice as much or more at every context size, and more on all datasets
but one. Every joint baseline stays behind them.

\subsubsection{Estimating the Bayes risk}\label{sec:app-bayes}

\paragraph{Setup.} How small can the squared error get on a dataset? The Bayes risk is the smallest expected squared
error of any prediction, $R^*=\min_g\mathbb E[(Y-g(X))^2]=\mathbb E_X[\operatorname{Var}(Y\mid X)]$, reached by
$g(x)=\mathbb E[Y\mid X=x]$. Knowing it tells whether buying more data is worth it: if the error of the model is already
close to $R^*$, more rows or a better model can gain little. It can also be used for other error metrics
\citep{braun2025conditional,berta2026vece}. The expected squared error of a prediction $\hat y(x)$
is the Bayes risk plus the error on the mean, $\mathbb E[(Y-\hat y(x))^2\mid x]=\operatorname{Var}(Y\mid
x)+(f(x)-\hat y(x))^2$, and KumoL-Epi estimates both terms. On $T$ test inputs, it gives two estimates of $R^*$.
$A(n)$ conditions on the $n$ context rows and averages the aleatoric variance over the $T$ test inputs. With the test labels, $B(n)$ is the test MSE times the
aleatoric share of the predictive variance:
\begin{align*}
  A(n)&=\tfrac1T\textstyle\sum_t\sa^2(x_t),\\
  B(n)&=\tfrac1T\textstyle\sum_t(y_t-\hat y(x_t))^2\cdot\dfrac{\textstyle\sum_t\sa^2(x_t)}{\textstyle\sum_t\big[\se^2(x_t)+\sa^2(x_t)\big]}.
\end{align*}
$B(n)$ is $A(n)$ once the predictive variance is rescaled by one factor to match the test MSE, with its split
unchanged. It is exact when the aleatoric share is right, whatever the calibration of the total variance.
On semi-synthetic datasets, whose $R^*$ is known, we compare them with estimates without a split (the test MSE of TFMs, a
learning curve, cross-validated boosted trees, nearest neighbors, the noise of a GP) and with the aleatoric part of
other models (a deep ensemble, CatBoost virtual ensembles and NGBoost). A GP copula keeps the marginals of KumoL-Epi and takes its split from a GP fitted to the context: it tells
whether the estimate comes from the split of EpICL or from the marginals (Appendix~\ref{app:base-bayes}).

\paragraph{The aleatoric part estimates the Bayes risk from about 200 context rows.} On a
typical dataset, $A(n)$ is
within 8\% of $R^*$ from $n=200$ and about 3\% from 2K rows. It needs only the context: no test label and no learning curve. 
With larger contexts, the GP copula and the learning curve asymptote come close. 

\paragraph{Other decompositions put the error in the wrong part.} The deep ensemble, CatBoost virtual ensembles and
NGBoost give epistemic variances 5 to 1000 times smaller than their actual error on the mean. The deep ensemble and
NGBoost put part of that error in their aleatoric part, which then overestimates $R^*$. CatBoost virtual ensembles get
the aleatoric part right on a typical dataset, but it scatters widely from one dataset to the next.

\subsubsection{Credible intervals for functionals of \texorpdfstring{$P_{Y|X}$}{P(Y|x)}}\label{sec:app-func}

\paragraph{Setup.} A TFM gives a single candidate for the law $P_{Y\mid x}$ of the label, its predictive law, and so a
single value of any functional of it, such as the conditional mean $\mathbb E[Y\mid x]$: its predictive interval covers a
new label, which is too wide for $\mathbb E[Y\mid x]$. KumoL-Epi gives a distribution of candidates, one per epistemic draw
(\S\ref{sec:split}), and so a posterior over any functional of $P_{Y\mid x}$, in the same forward pass. Martingale
posteriors rebuild such intervals on frozen TFMs \citep{nagler2025uncertainty,ng2026tabmgp}, at the cost of many forward
passes. On semi-synthetic datasets, whose $\mathbb E[Y\mid x]$ is known, we measure how often the 80\% credible interval of
$\mathbb E[Y\mid x]$ covers it, at contexts of 20 to 10K rows, for EpICL, KumoL-Epi and EpICL-Lat. We compare with an
exact GP, the epistemic parts of a deep ensemble, NGBoost and CatBoost virtual ensembles, and two martingale posteriors
on the frozen Kumo \mbox{Tabular-L} (1): the copula updates of \citet{nagler2025uncertainty} (copula MP) and the
rollouts of TabMGP \citep{ng2026tabmgp}
(Appendix~\ref{app:func}). The Bayesian guarantee holds on
average over tasks, not dataset by dataset.

\begin{figure}[t]
\centering
\includegraphics[width=\columnwidth]{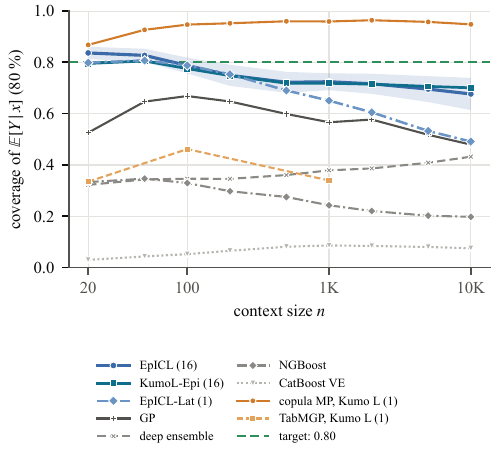}
\caption{Credible intervals for $\mathbb E[Y\mid x]$ on semi-synthetic BeyondArena (30 datasets, 12 at 10K rows):
coverage of the 80\% interval against the context size, mean over datasets (points with at least 5 datasets), for EpICL (16), with a 95\% Student band, for KumoL-Epi (16), for
EpICL-Lat (1), and for the baselines of Appendix~\ref{app:func} on the same rows: an exact GP, the epistemic parts of a
deep ensemble, NGBoost and CatBoost virtual ensembles, and the copula martingale posterior (copula MP) and TabMGP on Kumo
\mbox{Tabular-L} (1), TabMGP at three context sizes only. Green dashed line: the target, the nominal coverage 0.80.}
\label{fig:cov}
\end{figure}

\paragraph{The intervals are valid with small contexts, and too narrow with large ones.} Up to 100 context rows, KumoL-Epi covers $\mathbb E[Y\mid x]$ at the nominal rate. With larger contexts, it falls short, at about 0.71 from 500 rows. Its total uncertainty stays
right, but its epistemic part is too small. EpICL-Lat falls further behind with larger contexts. Although not exact, our approach 
is the closest to the desired coverage level. A recalibration of the level, fitted on other datasets, could close the gap with large
contexts, and we leave it for future work.

\paragraph{No baseline gives calibrated intervals.} The exact GP comes
closest: its intervals are a little wider than those of KumoL-Epi. The epistemic parts of the ensembles are several times too small,
and their intervals cover $\mathbb E[Y\mid x]$ less than half of the time, those of CatBoost almost never. The copula martingale posterior errs the
other way: it covers $\mathbb E[Y\mid x]$ 0.87 to 0.96 of the time, with intervals 2.0 to 4.7 times as wide as those of
KumoL-Epi. TabMGP is far too narrow, and covers 0.33 to 0.46 of the time. It is also very costly, about one GPU-hour
per context, and does not scale: we could run it only up to 1K rows.

\paragraph{At equal coverage, our intervals are the narrowest.} An oracle
recalibration rescales the interval of each model on each dataset, so that it covers $\mathbb E[Y\mid x]$ 0.80 of the
time on that dataset. It uses the ground-truth of the dataset, so it is not a practically viable method, but it compares the models at equal coverage. The intervals of KumoL-Epi are then 1.6 to 4.8 times narrower than those of the GP and of the ensembles,
1.1 to 1.5 times narrower than those of the copula martingale posterior, and 1.4 to 2.3 times narrower than those of
TabMGP, on average over datasets.

\section{Related Work}\label{sec:related}
\paragraph{Uncertainty of TFMs.} A TFM approximates the posterior predictive law of its prior
\citep{mueller2022transformers}, one marginal law per query, and even an exact marginal law does not identify the
epistemic/aleatoric split (\citealp{bergna2026decoupled}, Prop.~1). Two routes have been taken so far. The first
re-runs the model on resampled or truncated contexts, through martingale posteriors
\citep{fong2023martingale,nagler2025uncertainty,ng2026tabmgp} or a predictive central limit theorem
\citep{fortini2026uncertainty}, and pays for the uncertainty about the function with many forward passes. The second
supervises the split with labels of the noise-free target and of the noise level, taken from the prior's generator,
and its outputs stay marginal \citep{bergna2026decoupled}. 

\paragraph{Joint predictions.} Most benchmarks score each test point on its own. Decisions taken on several points at
once depend instead on the joint law of their outcomes, which joint log-losses score
\citep{wen2021predictions,osband2022evaluating}. A GP or a Student-$t$ process gives this law in closed form
\citep{rasmussen2006gaussian,shah2014student}. A neural network gets a joint law by drawing a whole function, then evaluating it at every query. The function can
be a member of an ensemble \citep{lakshminarayanan2017simple}, or fixed by a random index fed to the network, as in the
epinet, a small network added to a trained one \citep{osband2023epistemic}. Its prior
network can be pretrained on a warped GP, but it is still trained on the labels of each task
\citep{wanghenderson2025pretrained}. TFMs output marginals. Sampled autoregressively, one query at a time given the
previous draws, they give joint draws. \citet{hassan2026efficient} make this cheaper with a causal buffer trained with
the model, and the draws depend on the order of the queries \citep{klotergens2026agree}. Neural processes, which get a
joint law from a latent variable or a predicted covariance, are discussed below.

\paragraph{The epistemic/aleatoric split.} \citet{hullermeier2021aleatoric} review the two notions. The usual
estimator splits the predictive variance over a latent quantity of the model, such as its weights
\citep{depeweg2018decomposition}; an epistemic term learned as an output, as in evidential regression
\citep{amini2020deep}, is not faithful \citep{bengs2022pitfalls}; and the usual estimators are often entangled in
practice \citep{mucsanyi2024benchmarking}. In a GP the split is structural, the posterior covariance of the function
against the noise \citep{rasmussen2006gaussian}. 

\paragraph{Processes as output layers.} Neural processes learn a process from many datasets
\citep{garnelo2018neural,nguyen2022transformer}, but their decoder is a network, not a process conditioned exactly on
the context. Gaussian neural processes predict a joint Gaussian law whose covariance is an RBF kernel on learned
features times an amplitude per row, the form EpICL uses (Eq.~\eqref{eq:kvv}), but this covariance is read off the
network rather than conditioned on the labels \citep{markou2021efficient,markou2022practical}. Their copula variant also warps the marginals, but through the inverse CDF of one parametric family chosen for each
task \citep{markou2022practical}, whereas the warp of EpICL is a
flexible monotone spline emitted per row. A GP on learned features
fits its kernel to each dataset \citep{wilson2016deep}, or meta-learns one kernel shared by all tasks
\citep{patacchiola2020bayesian}. 

\section{Limitations}\label{sec:limits}
\paragraph{Regression only.} EpICL models real-valued labels. Classification needs a likelihood under which the process
is no longer conditioned in closed form, and labels with atoms are poorly
fitted by a continuous law. Class labels, binary or multiclass, can still borrow its dependence, through a copula on
the marginals of a classifier, and it helps with few context rows (Appendix~\ref{app:clf}). A head trained for
classification is left for future work.

\paragraph{Exact conditioning is cubic in the context size.} EpICL is trained on contexts of up to 10K rows and run
exactly up to 19K, the official folds of BeyondArena
reach 800K rows. With whole training folds, KumoL-Epi (16) nearly doubles the time
of Kumo \mbox{Tabular-L} (16). Random features make the cost linear in $n$
(Appendix~\ref{app:rff}), at the price of an epistemic part biased downwards far from the data. The joint law also
matters less as the context grows: the epistemic part fades, and the dependence between queries with it, down to
$0.01_{\pm0.01}$ nats per query with 1K rows on iid data (\S\ref{sec:bench}). Large contexts still need it where the
test rows differ from the context, as on unseen groups.

\paragraph{The latent version does not scale yet.} EpICL-Lat is trained on contexts of up to 5K rows only, against 10K
for EpICL: it skips the third stage of the curriculum (Appendix~\ref{app:pretrain}). Yet it is our only model
that carries uncertainty about the kernel, the noise level and the warp. EpICL treats them as known, apart from one
uncertain scale for the whole dataset (Appendix~\ref{app:expressive}).

\section{Conclusion}\label{sec:conclusion}

We introduced EpICL, the first epistemic tabular foundation model (ETFM), a model that reads a dataset in one forward pass, as a TFM does, but outputs the posterior $\pi(P_{Y|X} \mid D_C)$ around its prediction, not only its mean. Our experiments show that EpICL already unlocks new use-cases for TFMs. We hope that EpICL will trigger more research in many follow-up directions: For example, extensions to classification and larger datasets will unlock more applications. A central challenge is the expressiveness of the generative head, as autoregressive or flow-based approaches cannot generate full posteriors that decompose aleatoric and epistemic uncertainty. Establishing a living and unified benchmark for the applications supported by ETFMs could greatly accelerate further progress, similar to what TabArena and BeyondArena have done for supervised tabular learning \citep{erickson2025tabarena, purucker2026beyond}. Beyond the applications explored in this paper, this could include Bayesian optimization, feature importance estimation, uncertainty estimation for the Bayes risk, estimating the uncertainty in derivatives, and so on. Paired with a better theoretical understanding, such benchmarks could provide a better idea of when the uncertainty of ETFMs can be trusted for downstream quantities where a direct validation on a validation set is not possible.

\section*{Acknowledgments}

Authors acknowledge funding from the European Union (ERC-2022-SYG-OCEAN-101071601). Views and opinions expressed are however those of the author(s) only and do not necessarily reflect those of the European Union or the European Research Council Executive Agency. Neither the European Union nor the granting authority can be held responsible for them.
This publication is part of the Chair ``Markets and Learning'', supported by Air Liquide, BNP PARIBAS ASSET MANAGEMENT Europe, EDF, Orange and SNCF, sponsors of the Inria Foundation.
This work has also received support from the French government, managed by the National Research Agency, under the France 2030 program with the reference ``PR[AI]RIE-PSAI'' (ANR-23-IACL-0008).
This work was granted access to the HPC resources of IDRIS under the allocation 2026-AD011018081 made by GENCI.

Finally, the authors would like to thank Eugène Berta and Axel Benyamine for their valuable feedback on the paper.

\section*{AI Use Statement}\label{app:ai}

We think scientific integrity requires that we disclose how AI tools were used in this work.
This section details how AI tools were used in this work, part by part. The authors checked every output and take full responsibility for the paper.

\paragraph{Tools.} This work used Claude Opus 5, 5.5 and Fable 5.2 from Anthropic. All the core ideas of this work come from the authors 
(using a Student-t process to model the epistemic uncertainty of a TFM, adding the latent variable in context...). Most of the experiment 
and analysis code was written by Claude under the authors’ direction, and reviewed by them.
We now detail specifically how these tools were used in the different parts of the work.

\paragraph{Main text.}
A first version of the main text was drafted fully by human authors. Opus 5.5 was then used to improve the clarity of the text, generate figures, 
and help to identify relevant takeaways for the experiments. All the experiments in the main text were proposed by the authors. This includes the idea 
of using our model to estimate the Bayes risk. AI has not been used to generate blocks of text, but only to reformulate initial paragraphs. 

The use of AI tools is more pronounced in the appendices, so we decided to detail section by section how AI tools were used. 

\paragraph{Appendices.}
\begin{itemize}[nosep,leftmargin=*]
  \item Claude Opus 5.5 has been used to generate tables and figures from our real results. When the legends of those plots are technical (e.g., involving lots of technical details from the experiments / baselines, which concerns most of the plots), they are generated by the same model. For appendix results, some technical paragraphs describing the experiments and results have been generated by Opus 5.5, and then modified and read carefully by the authors.
  \item The model proposed the Gauss–Hermite quadrature to estimate the integral for epistemic and aleatoric variances instead of the initial Monte Carlo sampling proposed by the authors. 
  \item The model also proposed using the GHK simulator in Appendix~\ref{app:clf}. 
  \item The idea of using the same copula on top of a binary classification model has been proposed by the authors, and Claude proposed a more interesting approach in the multiclass case (initial human idea: treating each class as a real number and treating it as a regression).
  \item Most derivations are standard and cited, so Opus 5.5 has been used to gather relevant references for the kernel
  and the copula, and to help with the derivations. The derivations have been checked by the authors. Opus 5.5 has proposed point (iii) of Proposition~\ref{prop:lat}, 
  which has been checked by the authors. It has also been used to write Appendix~\ref{app:ident}, which provides an intuition for explaining why the joint law allows 
  one to get an uncertainty decomposition.
  \item Using random Fourier features to approximate the kernel has been proposed by the authors, and Opus 5.5 has been used to help with the derivation of the variance decomposition in Appendix~\ref{app:rff}.
  \item Ablations of the head (Appendix~\ref{app:ablation}): The block of text has been generated by Opus 5.5, and modified by the authors. 
  \item Decisions on a total of outcomes (Appendix~\ref{app:dec}): This experiment is the only application of the text that has been proposed by 
  Opus 5.5. The model proposed it after a prompt from the authors asking it to find an experiment in a peer-reviewed paper that could be used to show the benefit of the joint law.
\end{itemize}

\bibliography{bibliography}
\bibliographystyle{icml2026}

\appendix
\onecolumn
\setcounter{topnumber}{1} 
\etocdepthtag.toc{mtappendix}
\etocsettagdepth{mtmain}{none}
\etocsettagdepth{mtappendix}{subsection}
\etocsettocstyle{\section*{Contents of the appendix}}{}
\tableofcontents

\numberwithin{table}{section}
\numberwithin{figure}{section}

\newpage
\section{Derivations}\label{app:deriv}

This appendix derives the formulas of \S\ref{sec:method} and proves the claims made there:
\begin{itemize}
  \item the properties of the kernel (\S\ref{app:kernel});
  \item exact conditioning and the Student-$t$ process, Eqs.~\eqref{eq:mu}--\eqref{eq:tp} (\S\ref{app:tp});
  \item the warp and Eq.~\eqref{eq:lik} (\S\ref{app:warp});
  \item the mixture of EpICL-Lat and its loss, Eqs.~\eqref{eq:mix}--\eqref{eq:ml} (\S\ref{app:lat});
  \item the copulas that give EpICL's joint law to any model, Eqs.~\eqref{eq:lcop} and~\eqref{eq:tcop}
        (\S\ref{app:cop});
  \item the epistemic/aleatoric splits of the four models (\S\ref{app:split});
  \item why the joint likelihood, unlike the marginal one, sees the split (\S\ref{app:ident}).
\end{itemize}
Throughout, the inputs and the
context $D_C$ are fixed. The head outputs $m$, $\sigma$, $v$, $\varphi$ and $w$ at every row are then fixed numbers,
and every law below is a valid law of the query labels whatever values the network outputs.

\paragraph{Notation.} The warped labels are $\tilde y_i=w(y_i\mid x_i)$, row by row, and $S=K+\Lambda$ is their prior
covariance under the Gaussian process. As the noise is independent across rows, it only enters the diagonal blocks:
$S_{CC}=K_{CC}+\Lambda_C$, $S_{TT}=K_{TT}+\Lambda_T$ and $S_{TC}=K_{TC}$. For $\nu>2$, $t_\nu(\mathbf x;\mu,S)$ is the
density of the $d$-dimensional Student-$t$ law with $\nu$ degrees of freedom, location $\mu$ and \emph{covariance} $S$,
\begin{equation}\label{eq:mvt}
  t_\nu(\mathbf x;\mu,S)=\frac{\Gamma\big(\frac{\nu+d}2\big)}{\Gamma\big(\frac\nu2\big)\,\big((\nu-2)\pi\big)^{d/2}\,
  |S|^{1/2}}\Big(1+\frac{(\mathbf x-\mu)^\top S^{-1}(\mathbf x-\mu)}{\nu-2}\Big)^{-\frac{\nu+d}2},
\end{equation}
with $\Gamma(\cdot)$ the gamma function. It is the law of $\mathbf x=\mu+\sqrt\tau\,S^{1/2}\mathbf a$, with
$\mathbf a\sim\N(0,I_d)$ and an independent scale $\tau=(\nu-2)/\chi^2_\nu$. We write $\mathrm{IG}(\alpha,b)$ for the
inverse gamma law, whose density is proportional to $\tau^{-\alpha-1}e^{-b/\tau}$, with mean $b/(\alpha-1)$ and
variance $b^2/\big((\alpha-1)^2(\alpha-2)\big)$. If $W\sim\chi^2_\nu$, then $(\nu-2)/W\sim\mathrm{IG}\big(\frac\nu2,
\frac{\nu-2}2\big)$, of mean $1$, so that $\operatorname{Cov}\mathbf x=S$; and if $\tau\sim\mathrm{IG}(\alpha,b)$, then
$\tau/c\sim\mathrm{IG}(\alpha,b/c)$ for every $c>0$. Finally, $t_\nu$ and $T_\nu$ are the density and the CDF of the
standard univariate Student-$t$ law (scale 1, variance $\nu/(\nu-2)$), and $t_{\nu,R}$ is the density of
$\sqrt{\nu/\chi^2_\nu}\,R^{1/2}\mathbf a$, the multivariate Student-$t$ law with shape matrix $R$.

\subsection{The kernel}\label{app:kernel}

The kernel of Eq.~\eqref{eq:kvv} is a valid covariance whatever the network outputs. Its RBF factor is positive
definite on distinct features \citep{wendland2004scattered}, and multiplying a kernel by $v(x)v(x')$, with
$v>0$, keeps it one \citep{rasmussen2006gaussian}: every Gram matrix is positive semi-definite, and positive
definite when the features $u(x_i)$ of its rows are distinct. The next two properties hold for any Gaussian process.
The posterior variance of the function at a query of input $x$, $\Gamma(x)=v(x)^2-k_{xC}S_{CC}^{-1}k_{Cx}$, the
diagonal entry of $\Gamma_T$ in Eq.~\eqref{eq:sigma}, never exceeds the prior one, $k(x,x)=v(x)^2$. Far from the
context in the features, where $k(x,x_c)\to0$ for every context row, the posterior returns to the prior:
$\Gamma(x)\to v(x)^2$ and $\mu(x)\to m(x)$. The last property comes from the architecture.

\begin{proposition}[An input seen $m$ times]\label{prop:kernel}
If $m$ context rows have the input $x$, then $\Gamma(x)\le
\sigma^2(x)/m$, whatever the network outputs.
\end{proposition}
\begin{proof}
Conditioning a Gaussian vector on more coordinates never increases a variance, so $\Gamma(x)$ is at most the variance
of $f(x)$ given the labels of these $m$ rows alone. Their copies and the query are rows of input $x$ without a label,
and the in-context layers attend to the context rows only: all get the same representation, hence the same head outputs
$v=v(x)$ and $\sigma=\sigma(x)$. The $m$ labels are then $m$ noisy observations of $f(x)$, with prior variance $v^2$
and noise variance $\sigma^2$, and the variance of $f(x)$ given them is $\big(v^{-2}+m\sigma^{-2}\big)^{-1}
=v^2\sigma^2/(\sigma^2+mv^2)\le\sigma^2/m$.
\end{proof}

In the warped space, EpICL's epistemic variance is $\kappa\,\Gamma(x)$ (\S\ref{app:split}). At an input seen $m$ times
in the context, it is thus at most $\kappa\sigma^2(x)/m$, the variance of a mean of $m$ labels, whatever the network
outputs. Far from the context, in the features $u$ that the network infers, it returns to the prior $\kappa v(x)^2$. A
kernel of finite rank cannot do both (Appendix~\ref{app:rff}).

\subsection{Exact conditioning and the Student-\texorpdfstring{$t$}{t} process}\label{app:tp}

EpICL's process is one process over the context inputs and the queries, whose parameters at a context input are read
at its copy (\S\ref{sec:epicl}). We first condition the Gaussian process, then mix over a shared scale.

\paragraph{Gaussian conditioning.} Let $f$ be a Gaussian process with mean $m$ and kernel $k$, and $\tilde
y_i=f(x_i)+\varepsilon_i$ at every row, with $\varepsilon_i\sim\N(0,\sigma^2(x_i))$ independent across rows and of $f$.
Given $\tilde\y_C$, the function at the queries follows $f_T\sim\N(\mu_T,\Gamma_T)$ and the labels $\tilde\y_T\sim
\N(\mu_T,\Sigma_T)$, with the closed forms of Eqs.~\eqref{eq:mu}--\eqref{eq:sigma}: these are the predictive equations
of a Gaussian process with a mean function \citep[\S\S2.2 and~2.7]{rasmussen2006gaussian}, with the diagonal $\Lambda$
in place of a constant noise. $\Gamma_T$ is a conditional covariance, so $\Sigma_T=\Gamma_T+\Lambda_T$ is a valid
covariance whatever the network outputs.

\paragraph{The Student-$t$ process.} It shares one random scale between the kernel and the noise:
$\tau\sim\mathrm{IG}\big(\frac\nu2,\frac{\nu-2}2\big)$ and, given $\tau$, the Gaussian model above with the kernel
$\tau k$ and the noise variances $\tau\sigma^2(x)$. Then $\tilde\y\mid\tau\sim\N(m,\tau S)$ over any set of rows and, mixing over $\tau$,
$\tilde\y\sim t_\nu(m,S)$ by Eq.~\eqref{eq:mvt}. Sharing the scale is what keeps the noisy labels a Student-$t$ process:
an independent Student-$t$ noise added to a Student-$t$ process would not give one \citep{shah2014student}.

\begin{proposition}[Conditioning the Student-$t$ process]\label{prop:tp}
Let $\nu'=\nu+n$, and $\beta$ and $\kappa$ as in Eq.~\eqref{eq:tp}.
\begin{enumerate}[label=(\roman*)]
  \item $\tilde\y_C\sim t_\nu(m_C,S_{CC})$.
  \item $\tau\mid\tilde\y_C\sim\mathrm{IG}\big(\frac{\nu'}2,\frac{\nu+\beta-2}2\big)$, whose mean is $\kappa$.
        Equivalently, $\tau=\kappa\,r$ with $r=(\nu'-2)/\chi^2_{\nu'}$, of mean $1$.
  \item Given $\tilde\y_C$, with $r$ as in (ii) and $\mathbf a,\mathbf e\sim\N(0,I_T)$, all three independent,
        \begin{equation}\label{eq:rep}
          f_T=\mu_T+\sqrt{\kappa r}\,\Gamma_T^{1/2}\mathbf a,\qquad
          \tilde\y_T=f_T+\sqrt{\kappa r}\,\Lambda_T^{1/2}\mathbf e,
        \end{equation}
        so that $\tilde\y_T\mid\tilde\y_C\sim t_{\nu'}(\mu_T,\kappa\Sigma_T)$.
  \item $p(\tilde\y_C,\tilde\y_T)=t_\nu(\tilde\y_C;m_C,S_{CC})\,t_{\nu'}(\tilde\y_T;\mu_T,\kappa\Sigma_T)$.
\end{enumerate}
\end{proposition}
\begin{proof}
(i) and the law of $\tilde\y_T\mid\tilde\y_C$ are Lemmas~1 and~3 of \citet{shah2014student}, in the same
parameterization by the covariance, and (iv) is their product. (ii) is the conjugate update of the inverse-gamma
prior: given $\tau$, the context labels have the likelihood $\propto\tau^{-n/2}e^{-\beta/(2\tau)}$, which turns
$\mathrm{IG}\big(\frac\nu2,\frac{\nu-2}2\big)$ into $\mathrm{IG}\big(\frac{\nu+n}2,\frac{\nu+\beta-2}2\big)$, and
$r=\tau/\kappa$ is then $\mathrm{IG}\big(\frac{\nu'}2,\frac{\nu'-2}2\big)$. What we add is Eq.~\eqref{eq:rep}, which
the split needs (\S\ref{app:split}). Given $\tau$, the model is Gaussian with the kernel $\tau k$ and the noise
$\tau\sigma^2$: its posterior mean $\mu_T$ does not depend on $\tau$, and its covariances are $\tau\Gamma_T$ and
$\tau\Lambda_T$. The function and the noise in standard units, $\mathbf a$ and $\mathbf e$, are thus $\N(0,I_T)$ whatever
$\tau$, hence independent of it, and $\tau=\kappa r$ by (ii). The function and the noise share $r$: they are
uncorrelated but not independent, as \citet{shah2014student} note.
\end{proof}

\paragraph{Reading $\kappa$.} Under the prior, given $\tau$, $\beta/\tau$ is the squared Mahalanobis norm of a draw of
$\N(0,S_{CC})$, a $\chi^2_n$ variable, so that $\mathbb E[\beta]=n\,\mathbb E[\tau]=n$: $\kappa>1$ exactly when the context
residuals are larger than the prior expects. Writing
\[
  \kappa=\frac{(\nu-2)\cdot1+n\cdot(\beta/n)}{(\nu-2)+n}
\]
shows $\kappa$ as the average of the prior scale $1$ and the empirical scale $\beta/n$, with the weights $\nu-2$ and $n$.
The posterior variance of the scale, $\operatorname{Var}(\tau\mid\tilde\y_C)=\kappa^2/\big(\frac{\nu+n}2-2\big)
=2\kappa^2/(\nu+n-4)$ for $\nu+n>4$, falls as $1/n$: the scale is learned from the context, and as $\nu'\to\infty$ the
law of the queries tends to $\N(\mu_T,\kappa\Sigma_T)$.

\paragraph{Cost.} One Cholesky factor $L$ of $S_{CC}$ gives everything: $S_{CC}^{-1}(\tilde\y_C-m_C)$ and
$S_{CC}^{-1}K_{CT}$ by triangular solves, $\beta=\|L^{-1}(\tilde\y_C-m_C)\|^2$, and $\log|S_{CC}|=2\sum_i\log L_{ii}$,
which, with $\beta$, gives the evidence (i) at no extra cost.

\subsection{The warp: Eq.~\texorpdfstring{\eqref{eq:lik}}{(6)}}\label{app:warp}

\begin{proposition}\label{prop:warp}
Let the warped labels of the context and the queries have the joint density $\tilde p$, and $y_i=w^{-1}(\tilde y_i\mid
x_i)$ at every row, with every $w(\cdot\mid x)$ strictly increasing and differentiable. Then
\[
  p(\y_T\mid X_T,D_C)=\tilde p\big(w(\y_T)\mid w(\y_C)\big)\textstyle\prod_tw'(y_t\mid x_t),
\]
which is Eq.~\eqref{eq:lik} for the Student-$t$ process of Proposition~\ref{prop:tp}. The $q$-quantile of $y_t$ is the
image by $w^{-1}(\cdot\mid x_t)$ of the $q$-quantile of $\tilde y_t$, and $w^{-1}(\tilde\y_T)$, with $\tilde\y_T$ drawn
from $\tilde p(\cdot\mid w(\y_C))$, is a draw of $\y_T$.
\end{proposition}
\begin{proof}
The map $\y\mapsto(w(y_i\mid x_i))_i$ over the context and the queries is a bijection whose Jacobian matrix is diagonal,
with determinant $\prod_iw'(y_i\mid x_i)$. By the change of variables formula,
$p(\y_C,\y_T)=\tilde p\big(w(\y_C),w(\y_T)\big)\prod_cw'(y_c\mid x_c)\prod_tw'(y_t\mid x_t)$, and likewise
$p(\y_C)=\tilde p\big(w(\y_C)\big)\prod_cw'(y_c\mid x_c)$. In the ratio, the Jacobian of the context cancels. As
$w(\cdot\mid x_t)$ is increasing, $\Pr\big(y_t\le w^{-1}(q\mid x_t)\big)=\Pr(\tilde y_t\le q)$ for every $q$, which gives
the quantiles; the draws follow from the definition of $y_t$.
\end{proof}

The head outputs, the warp included, depend on $D_C$, hence on $\y_C$. The formula is read with them fixed: it is then
the density of $w^{-1}(\tilde\y_T)$, a valid density of $\y_T$ for any head outputs.

\paragraph{Parameterization.} The warp is the monotone rational-quadratic spline of \citet{durkan2019neural}, emitted at
every query and copy. On $[-B,B]$, with $B=4$ in the units of the labels standardized with the context, it has 32
bins of knots $(x_k,y_k)$, $k=0,\dots,32$, with $x_0=y_0=-B$ and $x_{32}=y_{32}=B$, and positive slopes $\delta_k$ at
the knots, with $\delta_0=\delta_{32}=1$; outside $[-B,B]$, it is the identity. In the bin $[x_k,x_{k+1}]$, with
$\xi=(y-x_k)/(x_{k+1}-x_k)\in[0,1]$ and $s_k=(y_{k+1}-y_k)/(x_{k+1}-x_k)$,
\[
  w(y)=y_k+(y_{k+1}-y_k)\,\frac{s_k\xi^2+\delta_k\xi(1-\xi)}{s_k+(\delta_{k+1}+\delta_k-2s_k)\,\xi(1-\xi)},\qquad
  w'(y)=\frac{s_k^2\big(\delta_{k+1}\xi^2+2s_k\xi(1-\xi)+\delta_k(1-\xi)^2\big)}{\big(s_k+(\delta_{k+1}+\delta_k-2s_k)\,
  \xi(1-\xi)\big)^2}>0 .
\]
The widths and heights of the bins are a softmax of head outputs, each at least $10^{-3}$ of the interval, and the
interior slopes a softplus of head outputs, at least $10^{-3}$. 
The inverse solves a quadratic equation in $\xi$, so that
quantiles and draws are in closed form. As the spline maps $[-B,B]$ onto itself and is the identity outside,
$|w^{-1}(\tilde y)-\tilde y|\le2B$ for every $\tilde y$: the moments of $y_t$ exist whenever those of $\tilde y_t$ do,
that is up to the order $\nu'$ excluded, and in particular the variance, as $\nu'=\nu+n>2$. The split in the units of
$y$ (\S\ref{app:split}) needs these moments; a warp with exponential tails, such as $\sinh$, would give a Student-$t$
process an infinite variance in the units of $y$.

\subsection{EpICL-Lat: Eqs.~\texorpdfstring{\eqref{eq:mix} and~\eqref{eq:ml}}{(7) and (8)}}\label{app:lat}

For a latent $z$, the head outputs $\theta(D_C,z)$ define a warped Student-$t$ process. Write
$\ell^C(z)=\log p(\y_C\mid X_C,z)$ for its evidence on the context labels, Proposition~\ref{prop:tp}~(i) with the
Jacobian of the warp, and $\ell^T(z)=\log p(\y_T\mid X_T,D_C,z)$ for the log-density of the queries under the
conditioned process, Eq.~\eqref{eq:lik}; then $\ell^C_k=\ell^C(z_k)$ and $\ell^T_k=\ell^T(z_k)$. Consider the model in
which $z\sim\N(0,I)$ and, given $z$, the labels follow the process of $z$.

\begin{proposition}\label{prop:lat}
\begin{enumerate}[label=(\roman*)]
  \item The posterior of the latent is $p(z\mid D_C)\propto\N(z;0,I)\,e^{\ell^C(z)}$, and
        \[
          p(\y_T\mid X_T,D_C)=\frac{\mathbb E_{z\sim\N(0,I)}\big[e^{\ell^C(z)+\ell^T(z)}\big]}
          {\mathbb E_{z\sim\N(0,I)}\big[e^{\ell^C(z)}\big]} .
        \]
  \item With $z_1,\dots,z_K$ drawn i.i.d.\ from $\N(0,I)$, Eq.~\eqref{eq:mix} is the self-normalized
        importance-sampling estimate of this ratio, with the prior as proposal, and it converges to the ratio almost
        surely as $K\to\infty$.
  \item The loss of Eq.~\eqref{eq:ml} is the negative log of this estimate per query, computed in log space as
        $\mathcal L=-\frac1T\big[\operatorname{logsumexp}_k(\ell^C_k+\ell^T_k)-\operatorname{logsumexp}_k\ell^C_k\big]$.
        If the weights $w^{CT}_k=e^{\ell^C_k+\ell^T_k}$ and $w^C_k=e^{\ell^C_k}$ have finite moments,
        \[
          \mathbb E[\mathcal L]=-\frac1T\log p(\y_T\mid X_T,D_C)+\frac{\mathrm{CV}^2_{CT}-\mathrm{CV}^2_C}{2KT}
          +O(K^{-2}),
        \]
        where $\mathrm{CV}^2_C=\operatorname{Var}(w^C)/(\mathbb E[w^C])^2$ over $z\sim\N(0,I)$, with
        $w^C_k=p(\y_C\mid X_C,z_k)$, measures how unequal the weights of the draws are (0 when every draw explains the
        context equally well, large when a few draws carry the mass), and $\mathrm{CV}^2_{CT}$ the same for
        $w^{CT}_k=p(\y_C,\y_T\mid X_C,X_T,z_k)$.
  \item Eqs.~\eqref{eq:mix} and~\eqref{eq:ml} are unchanged when the same constant is added to every $\ell^C_k$.
\end{enumerate}
\end{proposition}
\begin{proof}
(i) The latent is drawn independently of the inputs, so that its prior given $X_C$ is $\N(z;0,I)$, and given $z$ the
context labels have the density $p(\y_C\mid X_C,z)=e^{\ell^C(z)}$. Bayes' formula then gives
\[
  p(z\mid D_C)=\frac{p(\y_C\mid X_C,z)\,\N(z;0,I)}{p(\y_C\mid X_C)}=\frac{\N(z;0,I)\,e^{\ell^C(z)}}
  {\int\N(z';0,I)\,e^{\ell^C(z')}\,dz'},
\]
where the second equality writes the evidence $p(\y_C\mid X_C)$ as the integral of the numerator over $z$. As it does
not depend on $z$, $p(z\mid D_C)\propto\N(z;0,I)\,e^{\ell^C(z)}$. Given $z$ and the context, the queries follow the conditioned process,
of density $p(\y_T\mid X_T,D_C,z)=e^{\ell^T(z)}$. Integrating $z$ out against its posterior,
\[
  p(\y_T\mid X_T,D_C)=\int e^{\ell^T(z)}\,p(z\mid D_C)\,dz=\frac{\int\N(z;0,I)\,e^{\ell^C(z)+\ell^T(z)}\,dz}
  {\int\N(z';0,I)\,e^{\ell^C(z')}\,dz'},
\]
and an integral against $\N(z;0,I)$ is an expectation over $z\sim\N(0,I)$, which gives the ratio of (i). By
Proposition~\ref{prop:tp}~(iv) and Proposition~\ref{prop:warp}, the conditioned process is the conditional law of the
joint one, so that, by the chain rule,
$e^{\ell^C(z)+\ell^T(z)}=p(\y_C\mid X_C,z)\,p(\y_T\mid X_T,D_C,z)=p(\y_C,\y_T\mid X_C,X_T,z)$: the numerator is the
evidence of the context and the queries together, $p(\y_C,\y_T)$, and the denominator that of the context alone,
$p(\y_C)$.

(ii) Dividing the numerator and the denominator of
$\sum_k\omega_ke^{\ell^T_k}=\sum_ke^{\ell^C_k+\ell^T_k}\big/\sum_je^{\ell^C_j}$ by $K$ gives two averages of i.i.d.\
terms of finite means $p(\y_C,\y_T)$ and $p(\y_C)$. They converge almost surely by the strong law of large numbers, and
so does their ratio.

(iii) $\operatorname{logsumexp}_k(\ell^C_k+\ell^T_k)-\operatorname{logsumexp}_k\ell^C_k=
\log\sum_ke^{\ell^C_k}e^{\ell^T_k}\big/\sum_je^{\ell^C_j}=\log\sum_k\omega_ke^{\ell^T_k}$. Let $\hat Z=\frac1K\sum_kw_k$
be the average of $K$ i.i.d.\ positive weights of mean $Z$, so that $\mathbb E[\hat Z-Z]=0$,
$\mathbb E[(\hat Z-Z)^2]=Z^2\,\mathrm{CV}^2/K$ and $\mathbb E[(\hat Z-Z)^3]=O(K^{-2})$. Expanding the logarithm around $Z$,
\[
  \mathbb E[\log\hat Z]=\log Z+\frac{\mathbb E[\hat Z-Z]}Z-\frac{\mathbb E[(\hat Z-Z)^2]}{2Z^2}+O(K^{-2})
  =\log Z-\frac{\mathrm{CV}^2}{2K}+O(K^{-2}).
\]
The loss is $-\frac1T\big(\log\hat Z_{CT}-\log\hat Z_C\big)$, with $\hat Z_{CT}$ and $\hat Z_C$ the averages of
$w^{CT}_k$ and $w^C_k$, of means $p(\y_C,\y_T)$ and $p(\y_C)$, and the difference of the two expansions gives its bias.

(iv) Adding $c$ to every $\ell^C_k$ multiplies every $e^{\ell^C_k}$ by $e^c$, which cancels in $\omega_k$ and in the
difference of the two log-sum-exps.
\end{proof}

Each of $\log\hat Z_{CT}$ and $\log\hat Z_C$ is, in expectation, a lower bound on its target by Jensen's inequality,
which tightens as $K$ grows \citep{burda2016importance}. The loss is their difference: it is neither a bound nor
unbiased, and its bias at finite $K$ has the sign of $\mathrm{CV}^2_{CT}-\mathrm{CV}^2_C$, positive when the draws
disagree more on the context and the queries together than on the context alone. 

\paragraph{The weights are an approximation.} Proposition~\ref{prop:lat}~(i) would be exact if the process of each
draw did not depend on the context labels, but in EpICL-Lat it does. The copies attend to the labelled context rows, so
the head chooses $\theta(D_C,z)$ after seeing $\y_C$, and $e^{\ell^C(z)}$ scores the labels with parameters fitted to
them. As a function of $\y_C$, this score is not a density. In the extreme case, a Gaussian head that copied a single
label $y_1$ into its mean, with unit variance, would score every $y_1$ at $1/\sqrt{2\pi}$, and its integral over $y_1$
would be infinite. The weights of Eq.~\eqref{eq:mix} are thus an approximation of the posterior of $z$, in the spirit
of empirical Bayes, where the prior is also fitted to the data it then scores. The predictive law is not affected.
For the observed context, the normalized weights define a law of $z$, each draw is conditioned analytically with its
parameters held fixed, and the mixture is a valid density of $\y_T$. Statements (ii) to (iv) hold for this mixture,
with $\mathbb E[e^{\ell^C+\ell^T}]$ and $\mathbb E[e^{\ell^C}]$ in place of $p(\y_C,\y_T)$ and $p(\y_C)$. As the loss
is the log score of the mixture on the queries, training still pushes it toward the joint predictive law of the prior
(\S\ref{app:ident}). For the same reason, the per-row scores in the chain
rule below are computed in sample, and tend to overstate how well a draw predicts the context.

\paragraph{Why the weights concentrate.} By the chain rule, in any order of the context rows,
$\ell^C(z)=\sum_{c=1}^n\log p(y_c\mid x_c,\y_{<c},z)$, where $\y_{<c}$ are the labels of the rows before $c$ and the
head outputs are fixed: the evidence of a draw is its cumulative log score in predicting each context label from the
previous ones, the prequential view of \citet{dawid1984present}. The log-ratio of the weights of two draws,
$\ell^C_k-\ell^C_j$, is thus a sum of $n$ per-row differences of log scores. It grows linearly with $n$ when the two
draws predict the context differently, so that the weights concentrate, exponentially fast in $n$, on the draws that
predict it best. These draws agree where the context constrains them, near the data, and may still disagree away from
it: the between-draw term of Eq.~\eqref{eq:semixapp} vanishes with $n$ near the data, and stays where the context says
little.

\subsection{EpICL's joint law for any model: Eqs.~\texorpdfstring{\eqref{eq:lcop} and~\eqref{eq:tcop}}{(16) and (17)}}
\label{app:cop}

Let $\y_T$ have a density $p$ and continuous marginal CDFs $F_t$, with densities $f_t>0$. The vector
$\mathbf U=(F_t(y_t))_t$ has uniform marginals, and its law is the copula of $\y_T$. As $\y\mapsto(F_t(y_t))_t$ has the
diagonal Jacobian $\prod_tf_t(y_t)$, the copula density is $c(\mathbf u)=p\big(F_1^{-1}(u_1),\dots,F_T^{-1}(u_T)\big)
\big/\prod_tf_t\big(F_t^{-1}(u_t)\big)$, and conversely
\begin{equation}\label{eq:sklar}
  p(\y_T)=c\big(F_1(y_1),\dots,F_T(y_T)\big)\textstyle\prod_tf_t(y_t),
\end{equation}
Sklar's theorem for densities \citep{sklar1959fonctions}. Two facts follow. (a) If every $g_t$ is strictly increasing,
$(g_t(y_t))_t$ has the same copula as $\y_T$, since the CDF of $g_t(y_t)$, taken at $g_t(y_t)$, is $F_t(y_t)$:
$\mathbf U$ is unchanged. (b) The joint log-density of a law built from marginals and a copula is the sum of the
marginal log-densities and of $\log c$, so that its joint NLL per query is its marginal NLL minus
$\frac1T\log c(\mathbf U)$. KumoL-Epi and the other models of \S\ref{sec:plug} keep the marginals of their base model, and change this last
term only.

\begin{proposition}[Matching ranks]\label{prop:lcop}
Let $\hat\y_T\sim p^{\mathrm{Ep}}$, with continuous marginal CDFs $F^{\mathrm{Ep}}_t$ and densities
$f^{\mathrm{Ep}}_t>0$, and $y_t=h_t^{-1}(\hat y_t)$, with $h_t=(F^{\mathrm{Ep}}_t)^{-1}\circ F_t$. Then $y_t$ has the
CDF $F_t$, $\y_T$ has the copula of $p^{\mathrm{Ep}}$, and the density of $\y_T$ is Eq.~\eqref{eq:lcop}, whose term
$\log c$ is the log-density of this copula at the ranks $u_t=F_t(y_t)$.
\end{proposition}
\begin{proof}
$F^{\mathrm{Ep}}_t(\hat y_t)$ is uniform, so $y_t=F_t^{-1}\big(F^{\mathrm{Ep}}_t(\hat y_t)\big)$ has the CDF $F_t$, and
the increasing maps $h_t^{-1}$ keep the copula by (a). The map $\y\mapsto h(\y)=(h_t(y_t))_t$ is a bijection with a
diagonal Jacobian, and differentiating $F^{\mathrm{Ep}}_t(h_t(y))=F_t(y)$ gives $h_t'(y)=f_t(y)/f^{\mathrm{Ep}}_t
(h_t(y))$. Hence $p(\y_T)=p^{\mathrm{Ep}}(h(\y_T))\prod_tf_t(y_t)/f^{\mathrm{Ep}}_t(h_t(y_t))$, which is
Eq.~\eqref{eq:lcop}. As $h_t(y_t)=(F^{\mathrm{Ep}}_t)^{-1}(u_t)$, the expression of the copula density above, applied
to $p^{\mathrm{Ep}}$, shows that $\log c$ is the log-density of its copula at $\mathbf u$.
\end{proof}

Eq.~\eqref{eq:lcop} thus never needs a closed-form copula: only $p^{\mathrm{Ep}}$ at one point and $T$ univariate
inversions, which is how it is computed for EpICL-Lat, whose mixture has none (Appendix~\ref{app:latcop}). Draws of
KumoL-Epi and KumoL-Epi-Lat are draws of EpICL and EpICL-Lat pushed through $h^{-1}$. For EpICL, the copula itself is in closed form.

\begin{proposition}[Copula of EpICL]\label{prop:tcop}
The copula of EpICL's labels, $\y_T=w^{-1}(\tilde\y_T)$ with $\tilde\y_T\sim t_{\nu'}(\mu_T,\kappa\Sigma_T)$, is the
$t$ copula with $\nu'$ degrees of freedom and the correlation matrix $R=D^{-1/2}\Sigma_TD^{-1/2}$ of $\Sigma_T$, with
$D=\operatorname{diag}(\Sigma_T)$:
\[
  c(\mathbf u)=\frac{t_{\nu',R}(\mathbf s)}{\prod_tt_{\nu'}(s_t)},\qquad s_t=T_{\nu'}^{-1}(u_t).
\]
It depends neither on $\mu_T$, nor on the warp, nor on $\kappa$, hence nor on $\beta$, and its logarithm is
Eq.~\eqref{eq:tcop}, the dependence term of Eq.~\eqref{eq:lcop} for EpICL. As $\nu'\to\infty$, it tends to the Gaussian copula with
the correlation matrix $R$.
\end{proposition}
\begin{proof}
By (a), neither the increasing map $w^{-1}$ nor the increasing affine maps $\tilde y_t\mapsto s_t=(\tilde y_t-\mu_t)
\big/\big(\kappa[\Sigma_T]_{tt}(\nu'-2)/\nu'\big)^{1/2}$ change the copula. By Proposition~\ref{prop:tp}~(iii),
$\tilde\y_T=\mu_T+\sqrt{\kappa r}\,\Sigma_T^{1/2}\mathbf a'$ with $r=(\nu'-2)/\chi^2_{\nu'}$ and
$\mathbf a'\sim\N(0,I_T)$, so that
\[
  \mathbf s=\sqrt{\frac{\kappa r\,\nu'}{\kappa(\nu'-2)}}\;D^{-1/2}\Sigma_T^{1/2}\mathbf a'
  =\sqrt{\frac{\nu'}{\chi^2_{\nu'}}}\;D^{-1/2}\Sigma_T^{1/2}\mathbf a',\qquad
  D^{-1/2}\Sigma_T^{1/2}\mathbf a'\sim\N(0,R):
\]
$\kappa$ cancels, and $\mathbf s\sim t_{\nu',R}$, whose marginals are standard $t_{\nu'}$ laws, as $R$ has a unit
diagonal. The copula density of $\mathbf s$ is its density divided by the product of its marginal densities, at
$s_t=T_{\nu'}^{-1}(u_t)$, which is the formula; its logarithm is Eq.~\eqref{eq:tcop}. As $\nu'\to\infty$, $\nu'/\chi^2_{\nu'}\to1$ in probability, so that $\mathbf s\to\N(0,R)$ in law,
and $T_{\nu'}^{-1}\to\Phi^{-1}$ pointwise.
\end{proof}

Unlike the Gaussian copula, the $t$ copula has tail dependence: two queries of correlation $R_{ts}<1$ are extreme
together with the limiting probability $\lambda_{ts}=2\,T_{\nu'+1}\big(-\sqrt{(\nu'+1)(1-R_{ts})/(1+R_{ts})}\big)$
\citep{demarta2005t}. For $R_{ts}=0.5$, $\lambda_{ts}$ is $0.08$ at $\nu'=10$, $0.003$ at $\nu'=30$ and below $10^{-7}$
at $\nu'=100$: the two copulas differ with small contexts only.

\paragraph{With several estimators.} A TFM averages its predictions over estimators, each of which sees its own view of
the dataset. Kumo Tabular draws the views of its $M$ estimators from a fixed recipe: each feature is standardized,
transformed by one of four maps assigned to the estimators in turn (identity, power transform, robust scaling with soft
clipping, rank-Gaussian) and clipped at 4 standard deviations; each column and the label change sign with probability
1/2; the columns are permuted, with coupled Latin permutations across the estimators, and the first 500 are kept. At
each of its 999 levels, its marginal quantile is the 20\% trimmed mean of those of the estimators. We ensemble our
models over $M$ views drawn from the same recipe, with a seed fixed per context. On view $i$, EpICL reads the
transformed features and the labels $s_i\y_C$, with $s_i=\pm1$ the sign of the label in that view, and conditions
exactly on them; its law of $s_i\y_T$ gives a law $p_i$ of $\y_T$. EpICL ($M$) is the mixture
$p(\y_T)=\frac1M\sum_ip_i(\y_T)$, and EpICL-Lat ($M$) mixes the laws of EpICL-Lat on the views in the same way. KumoL-Epi ($M$) keeps the marginals of Kumo \mbox{Tabular-L} ($M$) and averages the copulas
of the views, $c(\mathbf u)=\frac1M\sum_ic_i(\mathbf u)$, where $c_i$ is the copula of EpICL on view $i$, with the
correlation matrix $R_i$ of its $\Sigma_T$, taken at the ranks $\mathbf u$, or at $1-\mathbf u$ if $s_i=-1$; the two
coincide, as Gaussian and $t$ copulas are symmetric under $\mathbf u\mapsto1-\mathbf u$. An average of copulas has
uniform marginals, so it is a copula, and by Eq.~\eqref{eq:sklar} KumoL-Epi ($M$) has exactly the marginals of
Kumo \mbox{Tabular-L} ($M$). Its joint draws cycle through the views: each takes ranks from the copula of one view, then the
quantiles of Kumo \mbox{Tabular-L} ($M$) at these ranks. KumoL-Epi-Lat ($M$) averages the copulas of EpICL-Lat on the views in
the same way, at $1-\mathbf u$ for the views that flip the label, as a mixture has no such symmetry. With $M=1$, EpICL
reads the dataset as in training (\S\ref{sec:pretrain}), without a view. Each view costs a forward pass and an exact
conditioning on the context (Appendix~\ref{app:cost}). With $M=16$, the default number of estimators of Kumo \mbox{Tabular-L}, the experiments report EpICL (16), EpICL-Lat (16),
KumoL-Epi (16) and KumoL-Epi-Lat (16).

\subsection{The epistemic and aleatoric splits}\label{app:split}

Eq.~\eqref{eq:ltv} conditions on a random variable $\psi$ given which the query rows are independent, and in the units
of $y$, which variable is $\psi$ changes the split. All four models write their joint law of the queries as such a
mixture, over what we call the mechanism $\psi$:
\begin{equation}\label{eq:mech}
  p(\y_T\mid X_T,D_C)=\int\textstyle\prod_tp(y_t\mid x_t,\psi)\;\pi(d\psi),
\end{equation}
with $\pi$ the law of $\psi$ given $D_C$. So does the Bayesian posterior predictive law of the prior, where $\psi$ is the
mechanism that generates the dataset, given which its rows are i.i.d. With $g(x)=\mathbb E[y\mid x,\psi]$, the
regression function given the mechanism, the law of total variance, conditional on $\psi$, gives Eq.~\eqref{eq:ltv}
with
\[
  \se^2(x)=\operatorname{Var}_\pi g(x),\qquad\sa^2(x)=\mathbb E_\pi\big[\operatorname{Var}(y\mid x,\psi)\big].
\]

\begin{proposition}[The split is the covariance of two replicates]\label{prop:rep}
Under Eq.~\eqref{eq:mech}, let two queries $t\ne s$ have the same input $x$, so that $p(\cdot\mid x_t,\psi)=p(\cdot\mid
x_s,\psi)$. Then
\[
  \operatorname{Cov}(y_t,y_s\mid D_C)=\se^2(x),\qquad\operatorname{Var}(y_t\mid D_C)-\operatorname{Cov}(y_t,y_s\mid
  D_C)=\sa^2(x),
\]
and for any two queries $t\ne s$, $\operatorname{Cov}(y_t,y_s\mid D_C)=\operatorname{Cov}_\pi\big(g(x_t),g(x_s)\big)$.
The split thus depends on the joint law only through the law of two replicates: two representations $(\psi,\pi)$ of the
same joint law give the same split.
\end{proposition}
\begin{proof}
As the rows are independent given $\psi$, $\mathbb E[y_ty_s]=\mathbb E_\pi\big[\mathbb E[y_t\mid\psi]\,\mathbb E[y_s
\mid\psi]\big]=\mathbb E_\pi[g(x_t)g(x_s)]$, and $\mathbb E[y_t]=\mathbb E_\pi[g(x_t)]$. Hence
$\operatorname{Cov}(y_t,y_s)=\operatorname{Cov}_\pi(g(x_t),g(x_s))$, which is $\operatorname{Var}_\pi g(x)=\se^2(x)$ for
replicates, and Eq.~\eqref{eq:ltv} gives the rest.
\end{proof}

In all our models, two queries of the same input get the same head outputs, as the queries do not attend to each
other. The proposition applies, and the split of each model is the covariance of two replicates under its own joint
law. We now identify $\psi$ for each model and compute the split.

\paragraph{EpICL.} Given the context labels, EpICL draws the warped queries as in Eq.~\eqref{eq:rep},
\[
  \tilde y_t=\mu_t+\sqrt{\kappa r}\,\big([\Gamma_T^{1/2}\mathbf a]_t+\sigma(x_t)\,e_t\big),
\]
where $\mu_T$, $\Gamma_T$, $\sigma$ and $\kappa$ are the closed forms of Eqs.~\eqref{eq:mu}--\eqref{eq:tp}, and three
independent random quantities remain: the scale $r=(\nu'-2)/\chi^2_{\nu'}$ shared by all rows, of mean 1
(Proposition~\ref{prop:tp}~(ii)); $\mathbf a\sim\N(0,I_T)$, the function at the queries in standard units,
$f_T=\mu_T+\sqrt{\kappa r}\,\Gamma_T^{1/2}\mathbf a$; and $\mathbf e\sim\N(0,I_T)$, the noise in standard units. The head
outputs $m$, $\sigma$, $v$, $\varphi$ and $w$, hence the kernel, the noise level and the warp, are not random: one
forward pass fixes them given the inputs and $D_C$, as does training for $\nu$. As the coordinates of $\mathbf e$ are
independent given $(r,\mathbf a)$, Eq.~\eqref{eq:mech} holds with $\psi=(r,\mathbf a)$, the shared scale and the
function. EpICL thus commits to one kernel given the context; EpICL-Lat does not, and its $\psi$ also contains the
draw (below). Two replicates share their function value, as
$[\Gamma_T^{1/2}\mathbf a]_t-[\Gamma_T^{1/2}\mathbf a]_s$ has the variance $[\Gamma_T]_{tt}+[\Gamma_T]_{ss}-2[\Gamma_T]_{ts}
=0$ when the rows $t$ and $s$ of $\Gamma_T$ are equal. In the warped space,
$\mathbb E[\tilde y_t\mid\psi]=\mu_t+\sqrt{\kappa r}\,[\Gamma_T^{1/2}\mathbf a]_t$ and
$\operatorname{Var}(\tilde y_t\mid\psi)=\kappa r\,\sigma^2(x_t)$. As $r$ and $\mathbf a$ are independent, with
$\mathbb E[r]=1$ and $\mathbb E\big[[\Gamma_T^{1/2}\mathbf a]_t^2\big]=[\Gamma_T]_{tt}$,
\[
  \se^2=\kappa\,\mathbb E[r]\,[\Gamma_T]_{tt}=\kappa\,[\Gamma_T]_{tt},\qquad
  \sa^2=\kappa\,\mathbb E[r]\,\sigma^2(x_t)=\kappa\,\sigma^2(x_t),
\]
the split of \S\ref{sec:split}. In the warped space, conditioning on the function value
$f_t=\mu_t+\sqrt{\kappa r}\,[\Gamma_T^{1/2}\mathbf a]_t$ alone gives the same split, as $\mathbb E[e_t\mid f_t]=0$. In
the units of $y$, $y_t=w^{-1}\big(f_t+\sqrt{\kappa r}\,\sigma(x_t)\,e_t\mid x_t\big)$, and it does not: given $f_t$ only,
the scale $\sqrt{\kappa r}\,\sigma(x_t)$ of the noise is still random, and a nonlinear warp turns a change of the noise
scale into a change of the mean of $y_t$. As $f_t$ is a function of $(r,\mathbf a)$,
$\operatorname{Var}\mathbb E[y_t\mid f_t]\le\operatorname{Var}\mathbb E[y_t\mid r,\mathbf a]$, conditioning on less
giving a conditional mean of smaller variance, and Proposition~\ref{prop:rep} decides between the two: replicates share
$(r,\mathbf a)$, so that
\[
  \se^2=\operatorname{Var}_{r,a}\big(\mathbb E_e[y_t]\big),\qquad\sa^2=\mathbb E_{r,a}\big[\operatorname{Var}_e[y_t]\big],
\]
with $a=[\Gamma_T^{1/2}\mathbf a]_t/[\Gamma_T]_{tt}^{1/2}\sim\N(0,1)$ and $e=e_t$: the split that we compute, by the
quadrature below. In
the units of $y$, the regression function $g(x)=\mathbb E[y\mid x,r,\mathbf a]$ depends on the noise level whenever the
warp is nonlinear, so that the uncertainty about the scale shared by all rows is uncertainty about $g$: it is
epistemic, and it vanishes as the scale is learned (\S\ref{app:tp}). Both moments are finite (\S\ref{app:warp}).

\paragraph{EpICL-Lat.} Draw $k\sim\omega$, then $(r,\mathbf a,\mathbf e)$ as above for the process of draw $k$:
Eq.~\eqref{eq:mech} holds with $\psi=(k,r,\mathbf a)$. The draw $k$ carries the head outputs of draw $k$, hence its
kernel, noise level and warp: the uncertainty about them, which EpICL ignores, is now part of $\psi$. With a warp shared by the draws, in the warped space, the law of
total variance over $k$ gives
\begin{equation}\label{eq:semixapp}
  \se^2=\mathbb E_k\Big[\operatorname{Var}\big(\mathbb E[\tilde y_t\mid\psi]\,\big|\,k\big)\Big]+\operatorname{Var}_k\mathbb E
  \big[\mathbb E[\tilde y_t\mid\psi]\,\big|\,k\big]=\textstyle\sum_k\omega_k\kappa_k[\Gamma_{k,T}]_{tt}
  +\sum_k\omega_k(\mu_{k,t}-\bar\mu_t)^2,
\end{equation}
and $\sa^2=\mathbb E\big[\operatorname{Var}(\tilde y_t\mid\psi)\big]=\sum_k\omega_k\kappa_k\sigma_k^2(x_t)$, with
$\bar\mu_t=\sum_k\omega_k\mu_{k,t}$: the posterior variance of the function within each draw plus the spread of the
means of the draws, and the noise.
With a warp per draw, the same conditioning gives, in the units of $y$ and draw by draw,
\[
  \se^2=\textstyle\sum_k\omega_k\,\mathbb E_{r,a}\big[(\mathbb E_e[y_t])^2\big]-\big(\sum_k\omega_k\,\mathbb E_{r,a}
  \big[\mathbb E_e[y_t]\big]\big)^2,\qquad\sa^2=\sum_k\omega_k\,\mathbb E_{r,a}\big[\operatorname{Var}_e[y_t]\big].
\]

\paragraph{KumoL-Epi.} In the proof of Proposition~\ref{prop:tcop}, $\mathbf s=\sqrt{r'}\,D^{-1/2}\Sigma_T^{1/2}
\mathbf a'$ with $r'=\nu'/\chi^2_{\nu'}$. As $\Sigma_T^{1/2}\mathbf a'$ and $\Gamma_T^{1/2}\mathbf a+\Lambda_T^{1/2}
\mathbf e$ have the same law $\N(0,\Sigma_T)$, the same joint law of the labels is obtained with
\[
  s_t=\sqrt{r'}\,\big(\sqrt{1-\rho_t}\,a_t+\sqrt{\rho_t}\,e_t\big),\qquad
  a_t=\frac{[\Gamma_T^{1/2}\mathbf a]_t}{[\Gamma_T]_{tt}^{1/2}},\qquad\rho_t=\frac{\sigma^2(x_t)}{[\Sigma_T]_{tt}},
  \qquad y_t=F_t^{-1}\big(T_{\nu'}(s_t)\big),
\]
where $a_t,e_t\sim\N(0,1)$ and $\rho_t$ is the noise share of EpICL's variance at $x_t$. Given $\psi=(r',\mathbf a)$,
the $e_t$ are independent, so that Eq.~\eqref{eq:mech} holds and $\se^2=\operatorname{Var}_{r',a}\mathbb E_e[y_t]$. As
$s_t\sim t_{\nu'}$, $T_{\nu'}(s_t)$ is uniform and $y_t\sim F_t$: the total variance is the base model's, and
$\sa^2=\operatorname{Var}_{F_t}(y_t)-\se^2$. The scores of two replicates have the correlation $1-\rho_t$: EpICL sets
how much of the spread replicates share, the base model the spread itself. With the Gaussian copula, $\nu'=\infty$,
$r'=1$ and $s_t=\sqrt{1-\rho_t}\,a_t+\sqrt{\rho_t}\,e_t$. With the copula of EpICL-Lat, $y_t=h_t^{-1}(\hat y_t)$, with
$\hat\y_T$ drawn from EpICL-Lat, and $\psi=(k,r,\mathbf a)$ as for EpICL-Lat.

\paragraph{Quadrature.} In every case $\se^2=\operatorname{Var}_\psi\mathbb E_e[y_t]$, where only $(k,r,a_t)$ matter for
the query $t$. We compute $\mathbb E_e$ and the expectation over $a_t$ by Gauss--Hermite quadrature with 32 nodes each,
exact for polynomials of degree up to 63; the expectation over $r$ at the 32 midpoint quantiles of its law, rescaled to
mean 1 so that the split is exact in the warped space; and the one over $k$ with the weights $\omega_k$. This costs at
most $32^3$ evaluations of $w_k^{-1}$, or of $F_t^{-1}$, per query and latent draw $z_k$, with no Monte-Carlo noise. For the copulas, the quadrature
misses the total variance by up to about 5\% on heavy tails, so $\se^2$ and $\sa^2$ are both rescaled to sum to the exact
variance of the base model's quantile law, tails included. The copula of EpICL uses 20 Gauss--Hermite nodes for $e$ and
for $a_t$, and 8 for $r'$, taken in a standard normal variable $z$ through $r'=\nu'/\chi^2_{\nu'}$ at the level $\Phi(z)$.

\paragraph{Function draws.} Fixing $\psi$ and averaging over the noise $e$ at every input of a grid gives a curve, a
draw of the function in the units of $y$. The function values of a grid are drawn jointly, with the posterior
correlation of the function ($\Gamma^{1/2}\mathbf a$ above), so that the curve is coherent. Near the context the curves
agree, and between and beyond the data they fan out (Figure~\ref{fig:teaser}). The label at $e=0$, the median label
given $\psi$, is a cheaper curve, equal to $g$ with a linear warp.

\subsection{Why the joint likelihood sees the split}\label{app:ident}

Let $Q$ be the true joint law of the labels of a block of queries given the context (under the synthetic prior, the
Bayesian posterior predictive law), and $P$ the model's, with the marginals $Q_t$ and $P_t$.

\paragraph{The joint log score is strictly proper; the marginal one only for the marginals.} The expected joint NLL,
$\mathbb E_Q[-\log p(\y_T)]=\mathbb E_Q[-\log q(\y_T)]+\mathrm{KL}(Q\,\|\,P)$, is minimized by $P=Q$ only
\citep{gneiting2007strictly}, while the marginal one, $\sum_t\mathbb E_{Q_t}[-\log p_t(y_t)]=\sum_t\big(\mathbb
E_{Q_t}[-\log q_t(y_t)]+\mathrm{KL}(Q_t\,\|\,P_t)\big)$, is minimized by every $P$ with $P_t=Q_t$ for all $t$, whatever
its dependence.

\paragraph{What the joint law identifies.} Take $y=g+\varepsilon$ at one input, with $g\sim\N(0,\se^2)$ and
$\varepsilon\sim\N(0,\sa^2)$, and $(\se^2,\sa^2)=(1,0)$ in a first model, $(0,1)$ in a second. Both marginals are
$\N(0,1)$, as in Proposition~1 of \citet{bergna2026decoupled}, but two replicates have the joint law
$\N\big(0,\big[\begin{smallmatrix}1&1\\1&1\end{smallmatrix}\big]\big)$ under the first and $\N(0,I_2)$ under the second.
Under Eq.~\eqref{eq:mech}, where the rows are independent given $\psi$, the covariance of two replicates is always
$\se^2$ (Proposition~\ref{prop:rep}), and a model trained with the joint NLL on blocks with replicates is pushed toward
the true $\se^2$. Training blocks have distinct inputs. There the model is pushed toward
$\operatorname{Cov}_Q(y_t,y_s)=\operatorname{Cov}_\pi\big(g(x_t),g(x_s)\big)$, which tends to $\se^2(x)$ as
$x_s\to x_t=x$ if $g$ is continuous in mean square. The split at $x$ is thus learned through pairs of nearby inputs. It also rests on the covariance alone. A noise scale shared
by the rows can tie their extremes without any epistemic part: with $g\equiv0$ and $y=s\,\varepsilon$, where $s$ is
drawn once per dataset and $\varepsilon$ is independent across rows, the labels are uncorrelated and $\se^2=0$, yet
large values come together when $s$ is large. The scale $r$ of our Student-$t$ process acts in the same way on the
noise, and Eq.~\eqref{eq:split} counts that part as aleatoric, as Proposition~\ref{prop:rep} does.

\paragraph{The cost of a wrong split.} Take two replicates with Gaussian laws, unit variances and the exact marginals.
The true law has the correlation $e=\se^2$ and the model the correlation $e'$. With
$R_e=\big[\begin{smallmatrix}1&e\\e&1\end{smallmatrix}\big]$, the excess joint NLL of the model is
\[
  \mathrm{KL}\big(\N(0,R_e)\,\|\,\N(0,R_{e'})\big)=\frac12\Big[\operatorname{tr}\big(R_{e'}^{-1}R_e\big)-2
  +\log\frac{|R_{e'}|}{|R_e|}\Big]=\frac12\Big[\frac{2-2ee'}{1-e'^2}-2+\log\frac{1-e'^2}{1-e^2}\Big]:
\]
$0.144$~nats per pair for $e=0.5$ and $e'=0$, a model that puts all the variance in the noise, and $0.031$~nats for
$e'=0.3$, while the marginal NLL is the same.

\paragraph{What a joint law gains over its marginals.} By Eq.~\eqref{eq:sklar}, if $P$ has the true marginals, its
expected gain in joint NLL over the product of these marginals, the joint law of a marginal TFM, is
\[
  \mathbb E_Q\big[\log c_P(\mathbf U)\big]=\mathbb E_Q\big[\log c_Q(\mathbf U)\big]-\mathbb E_Q\Big[\log\frac{c_Q}{c_P}
  (\mathbf U)\Big]=\mathrm{TC}(Q)-\mathrm{KL}(c_Q\,\|\,c_P),
\]
where $\mathrm{TC}(Q)=\mathrm{KL}\big(Q\,\|\,\prod_tQ_t\big)=\mathbb E_Q[\log c_Q(\mathbf U)]$ is the total correlation of
$Q$. KumoL-Epi thus beats Kumo \mbox{Tabular-L} in expectation if and only if its copula is closer to the truth, in
Kullback--Leibler divergence, than the independence copula, which is at the divergence $\mathrm{TC}(Q)$. For a Gaussian
$Q$ with the correlation matrix $R$, $\mathrm{TC}(Q)=-\frac12\log|R|$, and for $t\ne s$, $R_{ts}$ is the covariance of
the function at $x_t$ and $x_s$ over the total standard deviations: the whole gain comes from the epistemic part, and
it vanishes when the function is known. For $T$ queries that share their function value,
$R=(1-\rho_e)I_T+\rho_e\mathbf 1\mathbf 1^\top$, with $\rho_e=\se^2/(\se^2+\sa^2)$ and the eigenvalues $1-\rho_e$
($T-1$ times) and $1+(T-1)\rho_e$, so that the gain per query,
\[
  \frac{\mathrm{TC}(Q)}T=-\frac1{2T}\Big[(T-1)\log(1-\rho_e)+\log\big(1+(T-1)\rho_e\big)\Big],
\]
grows with $T$ toward $-\frac12\log(1-\rho_e)$: $0.11$, $0.35$ and $0.80$~nats for $\rho_e=0.2$, $0.5$ and $0.8$. The
joint likelihood rewards the dependence most where the epistemic share is large, as with small contexts.

\subsection{The copula construction}\label{app:copula}

This section details \S\ref{sec:plug}. Appendix~\ref{app:cop} proves Eqs.~\eqref{eq:lcop} and~\eqref{eq:tcop}, and
the end of this section computes the copula of EpICL-Lat.

\paragraph{Dependence on the scale of ranks.} To combine the two, the dependence has to be stated apart from the
marginals, and ranks do this. Replace each label by its rank, the quantile level at which it falls in its own
marginal: $u_t=F_t(y_t)\in(0,1)$, with $F_t$ the cumulative distribution function (CDF) of the marginal. Every $u_t$ is
then uniform, and what is left in $(u_1,\dots,u_T)$ is the dependence alone: when one query falls at its 90th
percentile, where do the others fall in theirs? The law of the ranks is called the \emph{copula}, and every joint law
with continuous marginals is its marginals plus its copula \citep{sklar1959fonctions}. An increasing map of a label,
such as EpICL's warp, does not change its rank, hence not the copula.

\paragraph{Sampling.} A joint draw of KumoL-Epi takes three steps: draw the queries jointly from EpICL; replace each
drawn value $\hat y_t$ by its rank under EpICL's marginal at that query, $u_t=F^{\mathrm{Ep}}_t(\hat y_t)$; and take the
quantile of Kumo \mbox{Tabular-L} at the same level, $y_t=F_t^{-1}(u_t)$. Each $y_t$ then follows the marginal of Kumo \mbox{Tabular-L} exactly, and the queries keep the ranks of EpICL, hence its dependence: a TFM that predicts one query at a time gets
coherent joint draws.

\paragraph{Density.} The joint likelihood follows from the same matching of ranks, read the other way. Each label is
matched to the value of EpICL at the same rank, $h_t(y_t)=(F^{\mathrm{Ep}}_t)^{-1}\big(F_t(y_t)\big)$, and
(Appendix~\ref{app:cop})
\begin{align}
  \log p(\y_T)&=\textstyle\sum_t\log f_t(y_t)+\log c,\label{eq:lcop}\\
  \log c&=\log p^{\mathrm{Ep}}\big(h(\y_T)\big)-\textstyle\sum_t\log f^{\mathrm{Ep}}_t\big(h_t(y_t)\big),\nonumber
\end{align}
where $f_t$ is the marginal density of Kumo \mbox{Tabular-L}, read with $F_t$ from its 999 quantiles
(see below), and $p^{\mathrm{Ep}}$ and $f^{\mathrm{Ep}}_t$ are EpICL's joint and marginal densities.
The first term is the log-likelihood of Kumo \mbox{Tabular-L}, which treats the queries as independent. The second, the
dependence term, compares how likely EpICL finds the matched values together and one by one: it is zero if EpICL deems
the queries independent, positive when the labels vary together as EpICL expects, and negative otherwise. The joint NLL
of KumoL-Epi per query is thus the marginal NLL of Kumo \mbox{Tabular-L} minus $\frac1T\log c$.

\paragraph{EpICL: in closed form.} For EpICL, the dependence term needs no inversion. The warp and the scale $\kappa$
change the values of the queries but not their ranks, so they drop out, and what remains is the dependence of a
Student-$t$ law with $\nu'=\nu+n$ degrees of freedom and the correlation matrix $R$ of $\Sigma_T$, called a $t$ copula.
With each rank written in the units of a standard Student-$t$ variable, $s_t=T_{\nu'}^{-1}(u_t)$,
\begin{equation}\label{eq:tcop}
  \log c=\log t_{\nu',R}(\mathbf s)-\textstyle\sum_t\log t_{\nu'}(s_t),
\end{equation}
where $T_{\nu'}$ and $t_{\nu'}$ are the CDF and density of the standard Student-$t$ law, and $t_{\nu',R}$ the density of
the multivariate one with correlation matrix $R$. On top of one forward pass of each model, it costs one
$T$-dimensional density per block of queries.

\paragraph{EpICL-Lat: by bisection.}\label{app:latcop} The mixture of Eq.~\eqref{eq:mix} has no closed-form copula, but
Eq.~\eqref{eq:lcop} only needs its joint and marginal densities and its marginal CDFs, which are known: at each query,
the marginal CDF of EpICL-Lat is the weighted sum of the CDFs of its $K$ draws. Bisection inverts it to give $h_t$, and
Eq.~\eqref{eq:lcop} then gives KumoL-Epi-Lat, with the whole dependence of EpICL-Lat, within and between draws, each
draw with its own warp.
With the draws $z_{1:K}$ and the weights $\omega_k$ of Eq.~\eqref{eq:mix}, the marginal of draw $k$ at query $t$ is a
warped Student-$t$ law with $\nu+n$ degrees of freedom, location $\mu_{k,t}$ and scale
$s_{k,t}=\big(\kappa_k[\Sigma_{k,T}]_{tt}\,(\nu+n-2)/(\nu+n)\big)^{1/2}$. With $T_\nu$ and $t_\nu$ the CDF and density of
the standard Student-$t$ law, and $r_{k,t}(y)=\big(w_k(y\mid x_t)-\mu_{k,t}\big)/s_{k,t}$,
\begin{align*}
  F^{\mathrm{Ep}}_t(y)&=\textstyle\sum_k\omega_k\,T_{\nu+n}\big(r_{k,t}(y)\big),\\
  f^{\mathrm{Ep}}_t(y)&=\textstyle\sum_k\omega_k\,t_{\nu+n}\big(r_{k,t}(y)\big)\,w_k'(y\mid x_t)/s_{k,t}.
\end{align*}

The CDF $F_t$ and density $f_t$ of the base model come from its 999 quantiles, linear between the levels and with
exponential tails, and are evaluated in float64: in float32, $F_t$ rounds to 1 for a query far in the right tail. The
level $u_t=F_t(y_t)$ is clipped to $[10^{-12},1-10^{-12}]$, and $h_t(y_t)=(F^{\mathrm{Ep}}_t)^{-1}(u_t)$ is found by
bisection: a bracket that starts at $[-8,8]$ in standardized units and doubles until it contains the level, then 64
halvings. The joint density $p^{\mathrm{Ep}}(h(\y_T))$ is the mixture of the $K$ conditioned processes at $h(\y_T)$,
warp Jacobians included, and the three terms of Eq.~\eqref{eq:lcop} use the same draws and weights. The cost is a few
hundred evaluations of a $K$-component mixture per query, small next to the forward pass.

\subsection{Random Fourier features for large contexts}\label{app:rff}

Exact conditioning builds the $(n+T)^2$ kernel matrix of the context and the queries and factorizes its $n\times n$
context block: $O(n^3)$ time and $O(n^2)$ memory. One such matrix takes 0.85\,GB in float64 at $n=10$K and 29\,GB at
$n=60$K, before the backward pass. We replace the RBF factor of Eq.~\eqref{eq:kvv} by $D$ random Fourier features
\citep{rahimi2007random}. By Bochner's theorem, $\exp(-\frac12\|u-u'\|^2)=\mathbb E\big[2\cos(\xi^\top u+b)\cos(\xi^\top
u'+b)\big]$ for $\xi\sim\N(0,I_r)$ and $b\sim\mathcal U(0,2\pi)$. Drawing $D$ pairs $(\xi_d,b_d)$ once gives the
features $\zeta(u)=\sqrt{2/D}\,\big(\cos(\xi_d^\top u+b_d)\big)_{d\le D}$, and $k(x,x')\approx a(x)^\top a(x')$ with
$a(x)=v(x)\,\zeta(u(x))\in\mathbb R^D$. The kernel then has rank $D$. With $A_C$ the matrix of the features of the
context rows, the Woodbury identity gives
\[
  (K_{CC}+\Lambda_C)^{-1}=\Lambda_C^{-1}-\Lambda_C^{-1}A_C\big(I_D+A_C^\top \Lambda_C^{-1}A_C\big)^{-1}A_C^\top
  \Lambda_C^{-1},
\]
so the conditioning of Eqs.~\eqref{eq:mu}--\eqref{eq:sigma} and $\beta$ only need the factorization of a $D\times D$
matrix: $O(nD^2+D^3)$ time and $O(nD)$ memory, 0.5\,GB at $n=60$K for $D=1024$. Our models are trained and evaluated
with the exact kernel, which fits every context of our protocol (\S\ref{sec:pretrain}); random features are an option
for larger contexts. As the head is unchanged, a model trained with the exact kernel can be read with random features,
whose frequencies are drawn once with a fixed seed. The price is a kernel error of order $1/\sqrt D$ and the variance starvation of rank-$D$
posteriors far from the data \citep{wang2018batched}, which would bias the epistemic part downwards. With
$k(x,x')=a(x)^\top a(x')$, the function is $f(x)=a(x)^\top\boldsymbol\omega$ with $\boldsymbol\omega\sim\N(0,I_D)$, and conditioning on the context
gives $\boldsymbol\omega$ the posterior precision $I_D+A_C^\top\Lambda_C^{-1}A_C$, so that
\[
  \Gamma(x)=a(x)^\top\big(I_D+A_C^\top\Lambda_C^{-1}A_C\big)^{-1}a(x)\le\frac{\|a(x)\|^2}{1+\lambda_{\min}\big(A_C^\top\Lambda_C^{-1}A_C\big)} .
\]
Once the features of the context span the $D$ directions, $\lambda_{\min}$ grows with $n$ and the posterior variance falls
at every $x$, far from the data included, where $\|a(x)\|^2\approx v(x)^2$ is the prior variance, to which the exact
kernel returns (Appendix~\ref{app:kernel}). Random features only pay when $n\gg D$.

\section{The uncertainty that each model expresses}\label{app:expressive}

Here we compare the kinds of uncertainty that an exact GP, whose hyperparameters are fitted to the context, EpICL and
EpICL-Lat express. Like a GP, EpICL gives pairwise correlations between queries. Unlike a GP, it also gives non-Gaussian
marginals and an aleatoric noise that varies locally and is learned from the data. Its kernel adapts to the importance
of each feature, all read off the context in one forward pass, where a GP adapts its kernel only sometimes, when its
length scales are well tuned. EpICL reads a single kernel, noise level and warp off the context, and treats them as
known, apart from one uncertain scale for the whole dataset, from its Student-$t$ process. EpICL-Lat goes further. Its
draws differ in the aleatoric noise, so it alone expresses uncertainty about the noise. They differ in the kernel, such
as which features matter, so it mainly carries the uncertainty about feature importance and the kernel in general. And
its mixture spreads the location of a jump over the possible places, which neither a GP nor EpICL can express.
The table below sums up these points. Partly: one uncertain scale for the whole dataset.

\begin{center}\footnotesize\setlength{\tabcolsep}{4pt}
\begin{tabular}{@{}lccc@{}}
\toprule
 & GP & EpICL & EpICL-Lat \\
\midrule
Pairwise correlations between queries & $\checkmark$ & $\checkmark$ & $\checkmark$ \\
Non-Gaussian marginals & & $\checkmark$ & $\checkmark$ \\
Locally varying aleatoric noise, learned from the data & & $\checkmark$ & $\checkmark$ \\
Kernel that adapts to feature importance & sometimes, if tuned & $\checkmark$ & $\checkmark$ \\
Uncertainty about the aleatoric noise & & & $\checkmark$ \\
Uncertainty about feature importance, and the kernel in general & & partly & $\checkmark$ \\
Uncertainty about the location of a jump & & & $\checkmark$ \\
\bottomrule
\end{tabular}
\end{center}

\section{Details of pretraining}\label{app:pretrain}

This section completes \S\ref{sec:pretrain}: the synthetic prior, the curriculum on the context size, the
optimization, the preprocessing and precision, and the numerics.

\paragraph{Synthetic prior.} The training datasets are drawn on the fly from the synthetic prior of Kumo Tabular
\citep{qu2026kumo}, in its regression form: a random structural causal model on a directed acyclic graph, whose
mechanisms mix neural networks, trees, Gaussian processes and simpler functions, over numerical and categorical columns.
We switch off its missing values, which the head does not read. Each dataset has 1 to 100 features and a context size $n$ drawn log-uniformly in the range of the
current stage, the same for all datasets of a micro-batch. It has 256 queries in the first stage and $\max(256,0.2n)$
afterwards, and each step uses 32 datasets.

\paragraph{Context curriculum and optimization.} Training follows the context size in three stages, each warm-started
from the previous one: $n\in[1,1\text{K}]$ for 200K steps, then $n\in[100,5\text{K}]$ for 20K steps, then a short third
stage of 2K steps in which half of the datasets of each step have $n\in[5\text{K},10\text{K}]$ and the other half keep the
range of the second stage, which the model would otherwise forget. As TabICLv2, we use Muon \citep{jordan2024muon,schaipp2025optimization}, with
a linear warmup over the first 2, 5 and 10\% of the steps of the three stages and a cosine decay, at learning rates
$1.4\cdot10^{-3}$, $4\cdot10^{-4}$ and $2\cdot10^{-4}$ on Kumo~L, and $7\cdot10^{-4}$, $2\cdot10^{-4}$ and $10^{-4}$ on Kumo~S. EpICL-Lat,
with $K=8$ draws, follows the first two stages and skips the third. The first two stages of EpICL on Kumo~L take about 37 and 17 hours on 4 V100 GPUs, and the
third 1.5 hours on 4 H100 GPUs. The first two stages of EpICL-Lat take about 20 and 10 hours on 4 H100 GPUs, and its
first stage about 60 hours on one Quadro RTX 8000 or 6000 GPU with Kumo~S.

\paragraph{Preprocessing and precision.} The inputs follow the preprocessing of Kumo Tabular without its ensembling:
features standardized with the context statistics and clipped at $\pm4$ standard deviations, and labels fed to the
trunk standardized with the context statistics and clipped at $\pm10$. During pretraining, the frozen trunk computes in
16-bit floating point, which halves its memory and time, and its output is cast to 32 bits for the trainable part. At
evaluation, the network of EpICL runs in 32 bits, trunk included, and that of EpICL-Lat keeps the 16-bit trunk features
it was trained on.

\paragraph{Numerics.} The linear algebra of the process runs in float64 for EpICL. Every Cholesky factorization of the
process gets a jitter, a multiple of its mean diagonal. In training, the multiple decays linearly from $10^{-2}$ to
$10^{-5}$ over the first stage and stays at $10^{-5}$ in the next two. At inference, it is that of the checkpoint,
$10^{-5}$ for the final models. The jitter adds a small
variance to $f$ and to the noise, and keeps every matrix numerically positive definite, so that no factorization fails,
in training or at inference. EpICL-Lat, whose $K$ draws multiply the cost of the factorizations,
runs them in float32 during training, with a jitter decayed from $10^{-3}$ to $10^{-5}$ over its first stage. A
factorization that fails is retried with a jitter of $10^{-3}$ times the mean diagonal, and the micro-batch is redone in
float64 if it fails again.

\section{Ablations of the head}\label{app:ablation}

\paragraph{Model search on frozen features.} As everything below layer $L-2$ is frozen, the inputs of that layer can be
computed once for many synthetic datasets and stored: a trial then trains the last two layers and the head for one
GPU-hour, and is scored on held-out datasets of the same prior. This search uses the prior of the TabICLv2 code base
\citep{qu2026tabiclv2}, in its regression form: a random directed acyclic graph, random functions from parents to
children, and noise. We chose the head with such trials, and
this section ablates its ingredients on this protocol. 

Unless stated otherwise, the ablations follow this protocol on the trunk of
Kumo \mbox{Tabular-S}. The whole ablation study uses this prior,
not that of Kumo Tabular used for the final models (\S\ref{sec:pretrain}): every run is
trained and scored on its datasets. The inputs of in-context layer $L-2$ are stored for prior
datasets with 1 to 32 features, $n\le1$K context rows and 256 queries. Each trial trains the last two in-context
layers and the head for one GPU-hour, with a warmup and a cosine decay inside the budget, and is scored at its last
step by the joint NLL per query on held-out datasets of the same prior, with labels standardized by the context, in
float64. The reference is EpICL's recipe on this protocol: the kernel of Eq.~\eqref{eq:kvv}, a
Student-$t$ process with one learned $\nu\ge3$, the warp, exact conditioning, the joint loss, a jitter of $10^{-2}$ times
the mean diagonal on every factorization of the training loss, and Muon at a learning rate of $7\cdot10^{-4}$. It
differs from the training of the final models (Appendix~\ref{app:pretrain}) in its prior, its fixed jitter and its
learning rate. Each row of Tables~\ref{tab:ablation}--\ref{tab:ablation-np} changes one ingredient and compares it with a reference trained in
the same conditions, never with the final models. The letter of each row gives these conditions, which depart from the
protocol above for some rows: the marginal loss is ablated on the features of Kumo \mbox{Tabular-L} (setup (d)), and
the latent on EpICL-Lat (setup (f)). In setup (a), two seeds of the reference differ by 0.003~nats.

We compare EpICL-Lat with latent neural processes twice. The main comparison is setup (f), on the trunk of Kumo
\mbox{Tabular-S}, described in the captions of Tables~\ref{tab:ablation-lat} and~\ref{tab:ablation-np}. Setup (g) repeats it on the trunk of
TabICLv2, in the first round of our search, with three models. The first is an earlier version of EpICL-Lat, whose
latent changes only the kernel and the noise of each draw, not its mean or its warp. The second is a latent NP closer to
the original ones \citep{garnelo2018neural}. Its latent enters the network as in EpICL-Lat, but given a draw of $z$, it
predicts each query with its own Student-$t$ law, without warp, instead of a process conditioned on the context. The
queries are then independent given $z$, and their dependence comes only from the mixture over the draws. Its latent is
drawn from an encoder $q(z\mid D_C)$ of the context, trained with an importance-weighted bound
\citep{burda2016importance} whose proposal also sees the query labels, and its held-out NLL averages 32 draws. Two
variants remove its latent, or replace its encoder by the fixed prior $\N(0,I)$. The third model has no latent at all:
it predicts each query on its own with a warped Student-$t$ law, with the warp and the learned $\nu$ of EpICL.

\begin{table}[!htbp]
\centering\footnotesize\setlength{\tabcolsep}{5pt}
\caption{Ablations on the synthetic prior of the TabICLv2 code base: joint NLL per query on held-out datasets of the
prior (standardized labels, lower is better), for a run of the reference recipe and a run with one change trained in
the same conditions, and their difference (change minus reference: positive means the change hurts). One seed per run
unless stated. Second line of a row: marginal NLL. The letter of each row gives its setup.}
\label{tab:ablation}
{\footnotesize
\begin{itemize}[leftmargin=2.4em,labelsep=0.5em,itemsep=0pt,parsep=0pt,topsep=0pt,partopsep=0pt]
\item[(a)] Frozen trunk of Kumo \mbox{Tabular-S}, linear algebra of the training loss in float32, 12.6K steps in
one GPU-hour. Reference and one $\nu$ per dataset: two seeds, mean paired difference.
\item[(b)] As (a), with both runs in float64 (7.5K steps each), each scored on the held-out as it was trained. Here the
reference is the recipe without jitter, and the change adds the jitter of the recipe, fixed at $10^{-2}$ times the
mean diagonal.
\item[(c)] As (a), with both runs recomputing the frozen trunk at each step, hence fewer steps: 7.2K with two layers,
6.0K with four, 4.9K with eight.
\item[(d)] Frozen trunk of Kumo \mbox{Tabular-L}, learning rate $1.4\cdot10^{-3}$, three seeds per arm, mean paired
difference with the half-width of its 95\% Student interval.
\item[(e)] As (a), run a month later next to a rerun of the reference (two seeds, mean paired difference), whose
held-out is 0.03~nats worse than in (a). On the same learned features, the exponential kernel replaces the RBF factor
of Eq.~\eqref{eq:kvv} by $\exp(-\|u(x)-u(x')\|_2)$, and the Laplace kernel by $\exp(-\|u(x)-u(x')\|_1/\sqrt r)$, with
the $\ell_1$ norm. The amortized head, which needs neither
the copies of $X_C$ nor the factorization, makes about 25K steps in the GPU-hour instead of 12.4K.
\end{itemize}}
\vspace{4pt}
\begin{tabular}{@{}llccc@{}}
\toprule
change & & reference & with the change & difference \\
\midrule
\multicolumn{5}{@{}l}{\textit{Ablations of EpICL (no latent)}} \\
Gaussian process ($\nu$ pinned at 1000) & (a) & $-1.49$ & $-1.03$ & $+0.46$ \\
Student-$t$ process with $\nu$ pinned at 30 & (a) & $-1.49$ & $-1.43$ & $+0.06$ \\
One $\nu$ per dataset & (a) & $-1.49$ & $-1.48$ & $+0.01$ \\
Jitter fixed at $10^{-2}$, in training and evaluation & (b) & $-1.79$ & $-1.00$ & $+0.78$ \\
Four trained layers instead of two & (c) & $-1.43$ & $-1.36$ & $+0.07$ \\
Eight trained layers instead of two & (c) & $-1.43$ & $-1.38$ & $+0.05$ \\
Marginal loss & (d) & $-1.48$ & $-1.33$ & $+0.15_{\pm0.03}$ \\
& & $-0.94$ & $-1.11$ & $-0.17_{\pm0.02}$ \\
No warp & (e) & $-1.46$ & $-1.05$ & $+0.41$ \\
Exponential (Mat\'ern-1/2) kernel instead of the RBF & (e) & $-1.46$ & $-1.43$ & $+0.03$ \\
& & $-0.90$ & $-0.68$ & $+0.22$ \\
Laplace kernel ($\ell_1$ norm) instead of the RBF & (e) & $-1.46$ & $-1.46$ & $+0.00$ \\
& & $-0.90$ & $-0.80$ & $+0.09$ \\
No conditioning (amortized head) & (e) & $-1.46$ & $-1.46$ & $+0.00$ \\
& & $-0.90$ & $+0.71$ & $+1.61$ \\
\bottomrule
\end{tabular}
\end{table}

\begin{table}[!htbp]
\centering\footnotesize\setlength{\tabcolsep}{5pt}
\caption{Ablations of EpICL-Lat (latent), on the prior and with the columns of Table~\ref{tab:ablation}. The letter of
each row gives its setup.}
\label{tab:ablation-lat}
{\footnotesize
\begin{itemize}[leftmargin=2.4em,labelsep=0.5em,itemsep=0pt,parsep=0pt,topsep=0pt,partopsep=0pt]
\item[(f)] Frozen trunk of Kumo \mbox{Tabular-S}, EpICL-Lat with $K=8$ draws, learning rate $2.8\cdot10^{-3}$, 10.8K
steps each, held-out NLL of the mixture of 32 draws, two seeds (mean paired difference), one for the number of draws.
The reference adds $z$, through a linear map, to every row at the input of layer $L-2$. With uniform weights, every
draw weighs $1/K$ in training and evaluation instead of its evidence on the context labels. The extra context row is a
key and a value for every row, with a learned attention bias. The number of draws is varied on another way of giving
$z$, which serves as the reference of that row: $z$ is concatenated to the normalized input of every sublayer of the
trained layers and of the head, its weight columns tied to the existing projections. With a learned prior, $z$ is drawn
from a Gaussian $q(z\mid D_C)$ whose mean and scale an MLP reads from the mean over the context rows of the inputs of
layer $L-2$. It starts at $\N(0,I)$ and is trained by the loss alone. The run without latent is EpICL, with 10.0K steps
in one GPU-hour, against the first seed of the reference.
\item[(g)] Frozen trunk of TabICLv2 at the input of in-context layer $L-2$, same prior datasets and held-out, one
GPU-hour per run (5.7K to 12.7K steps), learning rate $1.4\cdot10^{-3}$, one seed per run. The reference is an earlier
version of EpICL-Lat, whose latent changes only the kernel and the noise of each draw, not its mean or its warp.
\end{itemize}}
\vspace{4pt}
\begin{tabular}{@{}llccc@{}}
\toprule
change & & reference & with the change & difference \\
\midrule
Uniform weights instead of evidence weights & (f) & $-2.45$ & $-2.40$ & $+0.05$ \\
Learned prior $q(z\mid D_C)$ instead of $\N(0,I)$ & (f) & $-2.45$ & $-2.41$ & $+0.04$ \\
$z$ as an extra context row & (f) & $-2.45$ & $-2.37$ & $+0.08$ \\
20 draws instead of 8 & (f) & $-2.30$ & $-2.32$ & $-0.02$ \\
No latent (EpICL) & (f) & $-2.47$ & $-1.81$ & $+0.66$ \\
No latent (EpICL) & (g) & $-2.27$ & $-2.13$ & $+0.14$ \\
\bottomrule
\end{tabular}
\end{table}

\begin{table}[!htbp]
\centering\footnotesize\setlength{\tabcolsep}{5pt}
\caption{EpICL-Lat against neural processes, on the prior and with the columns of Table~\ref{tab:ablation}. The
letter of each row gives its setup.}
\label{tab:ablation-np}
{\footnotesize
\begin{itemize}[leftmargin=2.4em,labelsep=0.5em,itemsep=0pt,parsep=0pt,topsep=0pt,partopsep=0pt]
\item[(f)] Frozen trunk of Kumo \mbox{Tabular-S}, learning rate $2.8\cdot10^{-3}$, 10.8K steps each, held-out NLL of
the mixture of 32 draws, two seeds (mean paired difference). The reference is EpICL-Lat with $K=8$ draws, which adds
$z$, through a linear map, to every row at the input of layer $L-2$. The latent NP keeps the latent and the head of
EpICL-Lat, but gives each query, for each draw, its own warped Student-$t$ law, with the mean, the warp and the
variance. Its draws weigh $1/K$, which makes its loss the maximum-likelihood loss of an NP. The attentive NP is the ANP
of \citet{kim2019attentive}, of hidden width 512, trained from scratch on the raw rows with the same loss and no TFM
trunk, for two GPU-hours (50K steps, one seed).
\item[(g)] Frozen trunk of TabICLv2 at the input of in-context layer $L-2$, same prior datasets and held-out, one
GPU-hour per run (5.7K to 12.7K steps), learning rate $1.4\cdot10^{-3}$ for the warped heads and $10^{-3}$ for the
neural processes, one seed per run. The reference is an earlier version of EpICL-Lat, whose latent changes only the
kernel and the noise of each draw. The latent NP is closer to the original ones \citep{garnelo2018neural}: given a draw
of $z$, it predicts each query with its own Student-$t$ law, without warp, and its latent comes from an encoder
$q(z\mid D_C)$ of the context, trained with an importance-weighted bound \citep{burda2016importance}. Its held-out NLL
averages 32 draws. The last row predicts each query on its own with a warped Student-$t$ law and the learned $\nu$ of
EpICL, without latent, against EpICL of setup (g).
\end{itemize}}
\vspace{4pt}
\begin{tabular}{@{}llccc@{}}
\toprule
change & & reference & with the change & difference \\
\midrule
Latent NP in place of EpICL-Lat & (f) & $-2.45$ & $-0.21$ & $+2.24$ \\
Attentive NP from scratch in place of EpICL-Lat & (f) & $-2.45$ & $+0.26$ & $+2.71$ \\
Latent NP in place of EpICL-Lat & (g) & $-2.27$ & $-0.81$ & $+1.46$ \\
Latent NP without its latent & (g) & $-0.81$ & $-0.60$ & $+0.21$ \\
Latent NP with the fixed prior $\N(0,I)$ & (g) & $-0.81$ & $-0.80$ & $+0.01$ \\
One warped Student-$t$ law per query, no latent & (g) & $-2.13$ & $-0.88$ & $+1.25$ \\
\bottomrule
\end{tabular}
\end{table}

\paragraph{The structure of a process alone does not give good joint laws.} Trained on the marginal NLL of each query,
with the kernel, the exact conditioning, the Student-$t$ scale and the warp unchanged, the head has a joint NLL
$0.15_{\pm0.03}$~nats worse than with the joint loss. The process can express a dependence between queries, but only
the joint loss trains it.

\paragraph{A joint loss makes the marginals harder to learn.} At the same budget, the marginal loss gives marginal NLLs
$0.17_{\pm0.02}$~nats better than the joint loss. A model trained for the joint law thus pays in marginals, which is
one motivation for KumoL-Epi (\S\ref{sec:plug}): it takes the dependence from EpICL and the marginals from a model
trained for them.

\paragraph{The Student-$t$ process suits the prior better than a Gaussian one.} Pinning $\nu$ at 1000 makes the process
nearly Gaussian and costs 0.46~nats. We see two possible reasons. The Student-$t$ law has heavy tails, but its
predictive has $\nu+n$ degrees of freedom, so this effect should fade as the context grows and the process tends to a
GP. More likely, the scale $\kappa$ of Eq.~\eqref{eq:tp} readjusts the whole predictive covariance when the prior
emitted by the network is badly wrong on a dataset: the context residuals are then large, and so are $\beta$ and the
uncertainty, while a Gaussian process keeps the scale that its kernel fixed before seeing the labels. Pinning $\nu$ at
30 points to the second reason. The predictive then has at least 31 degrees of freedom, hence nearly Gaussian tails,
but $\kappa\approx\beta/n$ still follows the residuals, whereas at $\nu=1000$ it stays close to 1 for the context sizes
of the prior; the loss is 0.06~nats at $\nu=30$ against 0.46 at $\nu=1000$.

\paragraph{Emitting the predictive law without conditioning is not mature.} An amortized head reads its mean and the
kernel of Eq.~\eqref{eq:kvv} at the queries as their predictive mean and covariance, with no update by the context
labels. It is faster, as it needs neither the copies of $X_C$ nor the factorization: on the frozen features, it makes
twice as many steps in the same GPU-hour, and the gap would grow with the context, where the factorization is cubic.
But it fails in a way that the joint NLL hides: its joint NLL equals that of the conditioned head, while its marginal
NLL is 1.6~nats worse. The kernel has full rank, so the joint law of the $T$ queries can place them well
relative to each other while placing them badly in absolute terms, for instance with a level that all of them miss by
the same amount. The joint NLL rewards this, as by the chain rule it scores each query given the labels of the
others. Nothing then forces the mean to read the context. Our reading is that two trained layers on a frozen trunk do not learn the
regression on the context labels that the exact conditioning performs.

\paragraph{The warp shapes the marginals.} Without its warp, the joint NLL is 0.41~nats worse and the marginal NLL
0.40~nats worse: almost all of the loss is in the marginals, which the warp shapes (\S\ref{sec:epicl}).

\paragraph{Rougher kernels hurt the marginals.} Replacing the RBF factor of Eq.~\eqref{eq:kvv} by the rougher
exponential (Mat\'ern-1/2) kernel $\exp(-\|u(x)-u(x')\|_2)$, on the same learned features, makes the joint NLL only
0.03~nats worse, but the marginal NLL 0.22~nats worse (two seeds). The Laplace kernel with the $\ell_1$ norm,
$\exp(-\|u(x)-u(x')\|_1/\sqrt r)$, leaves the joint NLL unchanged and makes the marginal NLL 0.09~nats worse, on both
seeds. In both cases the head fits the marginals less well, and the dependence makes up for it in the joint likelihood.
We keep the RBF.

\paragraph{The jitter costs likelihood on the prior, but avoids numerical failures.} On the prior,
the best held-out NLL comes without any jitter.
Scored as at inference, with the jitter, the run trained without it is 0.18~nats worse than the run trained with it. In float32,
without the jitter, 14\% of the micro-batches are redone in float64 after a failed factorization, and one GPU-hour
gives 20\% fewer steps. In float64, the jitter changes nothing in speed. We keep it as a safeguard: it bounds the
condition number of every factorization, which then never fails in float64, whatever the head outputs and up to the
largest contexts. Its cost on the prior is that of a floor under the variances, which these datasets do not need. The
final models are therefore trained with a jitter, decayed from $10^{-2}$ to $10^{-5}$, and evaluated with the
jitter of their checkpoint (\S\ref{app:pretrain}).

\paragraph{Training more layers does not help.} Training the last four or eight in-context layers instead of two is
worse after one GPU-hour, and also at the same number of steps (by 0.06 and 0.02~nats at 4.5K steps). Lower learning
rates for the deeper runs, $3\cdot10^{-4}$ and $2\cdot10^{-4}$, do not close the gap ($+0.07$ and $+0.04$~nats after
one GPU-hour).

\paragraph{One $\nu$ per dataset does not help.} Reading $\nu$ off the context, through one more output channel averaged
over the rows, does no better than one $\nu$ for all datasets ($+0.01$~nats over two seeds), and the per-dataset $\nu$ barely leaves its
floor: with a floor of 4, its 10, 50 and 90\% quantiles over the held-out datasets are 4.00, 4.03 and 4.28. The
network finds no difference of tails between the datasets of the prior that is worth reading.

\paragraph{The evidence weights make the epistemic part contract.} With uniform weights instead of the evidence of the
context labels, the held-out NLL is 0.05~nats worse on average. The uncertainty split differs clearly. The evidence weights concentrate on fewer
draws as the context grows, from 13 to 14 effective draws out of 32 at $n\le10$ to 1.3 at $n\ge100$, and the
epistemic standard deviation, in the warped space, falls from 2.0--3.0 at $n\le10$ to 0.19 at $n\ge100$. With uniform
weights, it only falls from 3.2--4.7 to 1.1--1.2.

\paragraph{Adding the latent works better than concatenating it as an extra row.} EpICL-Lat adds $z$, through a linear
map, to the representation of every row at the input of layer $L-2$. Giving $z$ to the trained layers as an extra
context row instead, which every row can attend to, is worse by 0.08~nats over two seeds on the frozen features.

\paragraph{More draws of the latent in training do not help.} With $z$ concatenated, training with 20
draws instead of 8 lowers the held-out NLL by 0.02~nats, less than the spread between seeds at this budget (0.03 to
0.10~nats), for 2.35 times the GPU-hours. On the trunk of TabICLv2, 16 draws did no better than 8 on two other latent
heads.

\paragraph{A latent neural process does not replace the process.} We turned EpICL-Lat into a latent NP and changed
nothing else: the same latent enters the same layer, but each draw decodes every query on its own, with a warped
Student-$t$ law, and the draws are weighed as in an NP. Its held-out NLL is 2.24~nats worse than that of EpICL-Lat, and
1.6~nats worse than that of EpICL, which has no latent at all. A standard attentive NP \citep{kim2019attentive}, trained
from scratch on the raw rows with the same loss, does worse still: 2.71~nats behind EpICL-Lat. Its latent is used: on the held-out datasets, the
mixture of its draws beats its draw at $z=0$ by 0.7~nats. The gap comes from the decoder. With independent queries
given $z$, all of the dependence between queries has to go through the mixture over a few draws, while EpICL emits it
in closed form, through the kernel and the exact conditioning. The first round of our search, on the features of
TabICLv2 (setup (g)), gave the same picture with a latent NP closer to the original ones, whose latent comes from an
encoder and whose Student-$t$ laws have no warp. It is 1.46~nats worse than EpICL-Lat, although its latent helps it by
0.21~nats, and one warped Student-$t$ law per query, without latent, is 1.25~nats worse than EpICL. A discrete latent
with 256 components shared by the queries of a dataset, integrated exactly and with the warp, does not close this gap
either: its held-out NLL is $-0.96$, against $-0.88$ with one component.

\paragraph{A learned prior over the latent does not help.} Drawing $z$ from a learned $q(z\mid D_C)$ instead of
$\N(0,I)$, with the evidence weights unchanged, makes the held-out NLL of EpICL-Lat 0.04~nats worse, on both seeds,
which is within the spread between seeds at this budget. The learned prior moves far from $\N(0,I)$, but the split
does not change: the evidence weights still go from 13 to 14 effective draws out of 32 at $n\le10$ to 1.4 at
$n\ge100$, and the epistemic standard deviation from 2.3--2.4 to 0.19--0.20. The decoder already reads the context,
so an encoder of the context has little to add. The same held for the latent NP of setup (g), whose held-out NLL
changes by 0.01~nats with the fixed prior, against 0.21~nats for its latent. On the trunk of TabICLv2, the latent heads
of our first round, whose latent set the length-scale, amplitude and noise of the kernel, showed the same: a learned
scale of their prior changed their held-out NLL by at most 0.03~nats. We use the fixed prior, which needs no encoder.

\section{Training curve}\label{app:train}

\begin{figure}[!htbp]
\centering
\includegraphics[width=\textwidth]{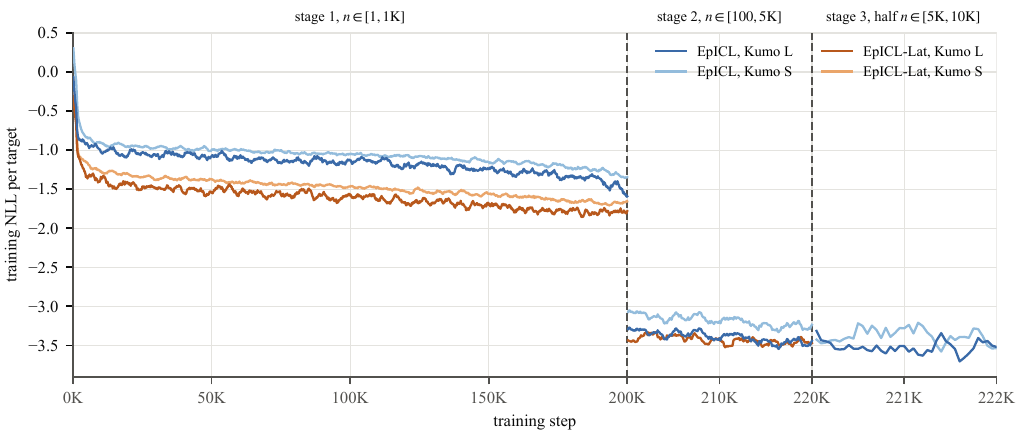}
\caption{Training of EpICL and EpICL-Lat on Kumo \mbox{Tabular-L} and \mbox{Tabular-S} over the three stages of the
curriculum (\S\ref{app:pretrain}): training NLL per query, smoothed over 1\% of the stage (5\% in stage 2 and 10\% in
the short stage 3), in standardized labels. For EpICL-Lat, the NLL is that of the mixture over 8 draws of $z$. Each
stage has its own range of context sizes, so the NLLs of two stages are not on the same scale: larger contexts give
lower NLLs. In stage 3, half of the datasets of each step have 5K to 10K context rows, the other half the range of
stage 2. The training NLL includes the jitter of training. EpICL-Lat on \mbox{Tabular-S} has run stage 1 only, and
EpICL-Lat on \mbox{Tabular-L} stages 1 and 2.}
\label{fig:train}
\end{figure}

Figure~\ref{fig:train} shows the training of EpICL and EpICL-Lat on Kumo \mbox{Tabular-L} and \mbox{Tabular-S}, stage
by stage.

\section{Benchmark: intervals and marginal metrics}\label{app:bench}

Tables~\ref{tab:bench-ci} and~\ref{tab:paired} give the numbers behind the benchmark of \S\ref{sec:bench}.
The Elo score on the joint NLL comes from a Bradley--Terry model fitted on one game per dataset and pair of models, with
a tie below $10^{-3}$ nats, and the average model at 1500. A 400-point gap means 10:1 odds of winning a dataset. Elo
counts wins, not their size, so the few datasets where one density blows up do not dominate.
Table~\ref{tab:bench-ci} gives, on the official splits and on random contexts of 100 rows, the Elo scores with their
bootstrap intervals and the medians over datasets of the joint and marginal metrics, and Table~\ref{tab:bench-ci-1k}
the same on random contexts of 1K rows. Table~\ref{tab:paired} gives the
paired differences between models, and the gain of the dependence by kind of split. Table~\ref{tab:winrate} gives the pairwise
wins on the joint NLL over the official splits. Regarding the splits of the datasets, on the 11 tasks with more than 20K rows, we keep a random subset of 20K rows, the same for every model, and each kept row stays in its official
fold: the splits keep their structure (time order, groups) on fewer rows, so that these contexts are smaller than in
the official benchmark. 

The marginal laws of EpICL are often good, but sometimes very poor. On the official splits, EpICL (1) has a lower
joint NLL than Kumo \mbox{Tabular-L} (1) on 28 of the 38 datasets, yet the two tie on average
(Table~\ref{tab:paired}), because EpICL loses by a wide margin on a few datasets. The dependence is not the cause. On
the marginals of Kumo \mbox{Tabular-L}, the same head, KumoL-Epi (1), has a lower joint NLL on 35 of the 38 datasets.
This is why the average scores of EpICL fall behind those of Kumo \mbox{Tabular-L}, the TFM it is built on. We
therefore recommend using its joint law with the marginals of another TFM, through the copula of \S\ref{sec:plug}.

The marginals of KumoL-Epi-Lat in Table~\ref{tab:per-dataset-marg} differ slightly from those of Kumo
\mbox{Tabular-L}, by at most 0.009~nats per query with one estimator and 0.003 with sixteen. Both come from the same
model with the same random seeds, but KumoL-Epi-Lat was run on H100 GPUs, and Kumo \mbox{Tabular-L} and KumoL-Epi on
RTX 8000 GPUs, whose floating-point results differ. Table~\ref{tab:paired} compares each copula with the marginals it
was computed with, so these differences do not enter its paired gains.

\begin{table}[!htbp]
\centering\footnotesize\setlength{\tabcolsep}{4pt}\renewcommand{\arraystretch}{1.18}
\caption{BeyondArena: Elo on the joint NLL and medians over datasets of the joint NLL, marginal NLL, CRPS and MSE per
query (standardized labels, lower is better), each with its 95\% interval $[m-b,m+a]$ from 1000 bootstrap resamples of
the datasets, written $m^{+a}_{-b}$.}
\label{tab:bench-ci}
\begin{tabular}{@{}lccccc@{}}
\toprule
model & Elo & joint NLL & marginal NLL & CRPS & MSE \\
\midrule
\multicolumn{6}{@{}l}{\textit{Official splits (38 datasets)}} \\
EpICL-Lat (16) & $1935^{+114}_{-80}$ & $-0.195^{+0.632}_{-0.301}$ & $-0.139^{+0.648}_{-0.326}$ & $0.228^{+0.085}_{-0.053}$ & $0.257^{+0.162}_{-0.106}$ \\
EpICL (16) & $1857^{+136}_{-94}$ & $-0.154^{+0.596}_{-0.278}$ & $-0.110^{+0.667}_{-0.311}$ & $0.237^{+0.078}_{-0.064}$ & $0.259^{+0.161}_{-0.109}$ \\
KumoL-Epi-Lat (16) & $1844^{+92}_{-60}$ & $-0.311^{+0.662}_{-0.350}$ & $-0.169^{+0.618}_{-0.312}$ & $0.229^{+0.084}_{-0.053}$ & $0.257^{+0.160}_{-0.107}$ \\
KumoL-Epi (16) & $1839^{+86}_{-60}$ & $-0.311^{+0.690}_{-0.295}$ & $-0.169^{+0.616}_{-0.312}$ & $0.229^{+0.084}_{-0.053}$ & $0.257^{+0.160}_{-0.107}$ \\
EpICL-Lat (1) & $1765^{+101}_{-87}$ & $-0.103^{+0.546}_{-0.314}$ & $-0.012^{+0.544}_{-0.387}$ & $0.229^{+0.085}_{-0.045}$ & $0.265^{+0.152}_{-0.089}$ \\
EpICL (1) & $1726^{+122}_{-94}$ & $-0.029^{+0.635}_{-0.336}$ & $0.171^{+0.534}_{-0.531}$ & $0.254^{+0.060}_{-0.077}$ & $0.289^{+0.154}_{-0.125}$ \\
Kumo L (16) & $1703^{+84}_{-63}$ & $-0.169^{+0.616}_{-0.312}$ & $-0.169^{+0.616}_{-0.312}$ & $0.229^{+0.084}_{-0.053}$ & $0.257^{+0.160}_{-0.107}$ \\
Kumo L (16) + GP copula & $1697^{+92}_{-85}$ & $-0.179^{+0.667}_{-0.412}$ & $-0.169^{+0.616}_{-0.312}$ & $0.229^{+0.084}_{-0.053}$ & $0.257^{+0.160}_{-0.107}$ \\
EpICL-S (8) & $1660^{+93}_{-74}$ & $0.009^{+0.491}_{-0.396}$ & $0.134^{+0.472}_{-0.476}$ & $0.249^{+0.066}_{-0.069}$ & $0.280^{+0.178}_{-0.125}$ \\
KumoS-Epi (8) & $1628^{+44}_{-40}$ & $-0.031^{+0.508}_{-0.352}$ & $0.080^{+0.487}_{-0.427}$ & $0.241^{+0.073}_{-0.064}$ & $0.275^{+0.151}_{-0.124}$ \\
Kumo S (8) & $1512^{+51}_{-50}$ & $0.080^{+0.487}_{-0.427}$ & $0.080^{+0.487}_{-0.427}$ & $0.241^{+0.073}_{-0.064}$ & $0.275^{+0.151}_{-0.124}$ \\
KumoL-Epi (1) & $1499^{+64}_{-70}$ & $-0.064^{+0.602}_{-0.387}$ & $0.082^{+0.511}_{-0.405}$ & $0.256^{+0.057}_{-0.077}$ & $0.260^{+0.159}_{-0.103}$ \\
KumoL-Epi-Lat (1) & $1486^{+65}_{-68}$ & $-0.035^{+0.566}_{-0.412}$ & $0.084^{+0.508}_{-0.405}$ & $0.256^{+0.057}_{-0.077}$ & $0.260^{+0.159}_{-0.103}$ \\
TabPFN-3-Epi (8) & $1481^{+50}_{-51}$ & $0.075^{+0.502}_{-0.360}$ & $0.137^{+0.560}_{-0.392}$ & $0.254^{+0.060}_{-0.066}$ & $0.298^{+0.129}_{-0.134}$ \\
TabICLv2-Epi (8) & $1457^{+65}_{-66}$ & $0.198^{+0.523}_{-0.497}$ & $0.429^{+0.364}_{-0.688}$ & $0.285^{+0.059}_{-0.101}$ & $0.310^{+0.146}_{-0.154}$ \\
Kumo L (1) + GP copula & $1392^{+74}_{-86}$ & $0.087^{+0.548}_{-0.526}$ & $0.082^{+0.511}_{-0.405}$ & $0.256^{+0.057}_{-0.077}$ & $0.260^{+0.159}_{-0.103}$ \\
Kumo L (1) & $1383^{+68}_{-84}$ & $0.082^{+0.511}_{-0.405}$ & $0.082^{+0.511}_{-0.405}$ & $0.256^{+0.057}_{-0.077}$ & $0.260^{+0.159}_{-0.103}$ \\
TabICLv2 (32) & $1373^{+74}_{-84}$ & $0.424^{+0.370}_{-0.694}$ & $0.424^{+0.370}_{-0.694}$ & $0.285^{+0.062}_{-0.101}$ & $0.310^{+0.146}_{-0.155}$ \\
TabPFN-3 (8) & $1370^{+57}_{-67}$ & $0.137^{+0.560}_{-0.392}$ & $0.137^{+0.560}_{-0.392}$ & $0.254^{+0.060}_{-0.066}$ & $0.298^{+0.129}_{-0.134}$ \\
TabICLv2 (1) & $1293^{+79}_{-90}$ & $0.445^{+0.353}_{-0.615}$ & $0.445^{+0.353}_{-0.615}$ & $0.288^{+0.051}_{-0.107}$ & $0.320^{+0.149}_{-0.164}$ \\
Kumo S (1) & $1212^{+66}_{-83}$ & $0.300^{+0.403}_{-0.487}$ & $0.300^{+0.403}_{-0.487}$ & $0.255^{+0.057}_{-0.071}$ & $0.281^{+0.170}_{-0.130}$ \\
GP & $1060^{+127}_{-215}$ & $0.846^{+0.187}_{-0.325}$ & $0.932^{+0.183}_{-0.257}$ & $0.325^{+0.052}_{-0.089}$ & $0.387^{+0.110}_{-0.203}$ \\
TabPFN-3 (1) & $993^{+77}_{-133}$ & $0.604^{+0.265}_{-0.286}$ & $0.604^{+0.265}_{-0.286}$ & $0.261^{+0.054}_{-0.070}$ & $0.300^{+0.132}_{-0.137}$ \\
Deep ens. & $836^{+99}_{-169}$ & $1.069^{+0.177}_{-0.153}$ & $1.051^{+0.182}_{-0.196}$ & $0.355^{+0.027}_{-0.093}$ & $0.449^{+0.057}_{-0.183}$ \\
\midrule
\multicolumn{6}{@{}l}{\textit{Random contexts, $n = 100$ (38 datasets)}} \\
EpICL-Lat (16) & $1980^{+180}_{-113}$ & $0.634^{+0.215}_{-0.529}$ & $0.692^{+0.208}_{-0.473}$ & $0.348^{+0.095}_{-0.091}$ & $0.509^{+0.181}_{-0.247}$ \\
KumoL-Epi-Lat (16) & $1881^{+62}_{-42}$ & $0.385^{+0.498}_{-0.290}$ & $0.452^{+0.474}_{-0.271}$ & $0.349^{+0.093}_{-0.093}$ & $0.509^{+0.179}_{-0.248}$ \\
EpICL-Lat (1) & $1862^{+138}_{-87}$ & $0.637^{+0.219}_{-0.495}$ & $0.693^{+0.214}_{-0.472}$ & $0.349^{+0.096}_{-0.092}$ & $0.528^{+0.160}_{-0.266}$ \\
EpICL (16) & $1842^{+180}_{-122}$ & $0.633^{+0.223}_{-0.505}$ & $0.699^{+0.202}_{-0.449}$ & $0.349^{+0.097}_{-0.091}$ & $0.513^{+0.176}_{-0.252}$ \\
KumoL-Epi (16) & $1842^{+58}_{-39}$ & $0.386^{+0.500}_{-0.287}$ & $0.452^{+0.474}_{-0.271}$ & $0.349^{+0.093}_{-0.093}$ & $0.509^{+0.179}_{-0.248}$ \\
EpICL-S (8) & $1736^{+148}_{-99}$ & $0.719^{+0.213}_{-0.553}$ & $0.765^{+0.205}_{-0.470}$ & $0.356^{+0.093}_{-0.093}$ & $0.521^{+0.181}_{-0.241}$ \\
EpICL (1) & $1712^{+138}_{-95}$ & $0.702^{+0.193}_{-0.517}$ & $0.696^{+0.209}_{-0.385}$ & $0.349^{+0.098}_{-0.090}$ & $0.530^{+0.158}_{-0.266}$ \\
KumoS-Epi (8) & $1667^{+57}_{-41}$ & $0.626^{+0.280}_{-0.421}$ & $0.658^{+0.285}_{-0.392}$ & $0.354^{+0.090}_{-0.094}$ & $0.514^{+0.181}_{-0.234}$ \\
Kumo L (16) & $1638^{+57}_{-55}$ & $0.452^{+0.474}_{-0.271}$ & $0.452^{+0.474}_{-0.271}$ & $0.349^{+0.093}_{-0.093}$ & $0.509^{+0.179}_{-0.248}$ \\
TabPFN-3-Epi (8) & $1585^{+49}_{-42}$ & $0.527^{+0.397}_{-0.313}$ & $0.603^{+0.363}_{-0.321}$ & $0.357^{+0.094}_{-0.091}$ & $0.547^{+0.161}_{-0.266}$ \\
TabICLv2-Epi (8) & $1577^{+83}_{-66}$ & $0.809^{+0.180}_{-0.589}$ & $0.876^{+0.145}_{-0.552}$ & $0.363^{+0.092}_{-0.092}$ & $0.572^{+0.146}_{-0.271}$ \\
KumoL-Epi-Lat (1) & $1566^{+62}_{-64}$ & $0.560^{+0.384}_{-0.313}$ & $0.610^{+0.382}_{-0.344}$ & $0.349^{+0.097}_{-0.091}$ & $0.513^{+0.182}_{-0.248}$ \\
KumoL-Epi (1) & $1542^{+58}_{-69}$ & $0.564^{+0.380}_{-0.327}$ & $0.608^{+0.384}_{-0.342}$ & $0.349^{+0.097}_{-0.091}$ & $0.513^{+0.182}_{-0.248}$ \\
Kumo S (8) & $1468^{+44}_{-48}$ & $0.658^{+0.285}_{-0.392}$ & $0.658^{+0.285}_{-0.392}$ & $0.354^{+0.090}_{-0.094}$ & $0.514^{+0.181}_{-0.234}$ \\
TabPFN-3 (8) & $1389^{+57}_{-76}$ & $0.603^{+0.363}_{-0.321}$ & $0.603^{+0.363}_{-0.321}$ & $0.357^{+0.094}_{-0.091}$ & $0.547^{+0.161}_{-0.266}$ \\
Kumo L (1) & $1381^{+78}_{-103}$ & $0.608^{+0.384}_{-0.342}$ & $0.608^{+0.384}_{-0.342}$ & $0.349^{+0.097}_{-0.091}$ & $0.513^{+0.182}_{-0.248}$ \\
TabICLv2 (32) & $1381^{+63}_{-59}$ & $0.871^{+0.149}_{-0.547}$ & $0.871^{+0.149}_{-0.547}$ & $0.362^{+0.092}_{-0.091}$ & $0.563^{+0.154}_{-0.262}$ \\
Kumo L (16) + GP copula & $1347^{+111}_{-129}$ & $1.083^{+0.293}_{-0.391}$ & $0.452^{+0.474}_{-0.271}$ & $0.349^{+0.093}_{-0.093}$ & $0.509^{+0.179}_{-0.248}$ \\
TabICLv2 (1) & $1266^{+59}_{-66}$ & $0.884^{+0.159}_{-0.497}$ & $0.884^{+0.159}_{-0.497}$ & $0.368^{+0.090}_{-0.085}$ & $0.592^{+0.128}_{-0.274}$ \\
Kumo S (1) & $1230^{+70}_{-101}$ & $0.812^{+0.210}_{-0.403}$ & $0.812^{+0.210}_{-0.403}$ & $0.355^{+0.097}_{-0.091}$ & $0.534^{+0.173}_{-0.248}$ \\
Kumo L (1) + GP copula & $1162^{+111}_{-141}$ & $1.143^{+0.272}_{-0.358}$ & $0.608^{+0.384}_{-0.342}$ & $0.349^{+0.097}_{-0.091}$ & $0.513^{+0.182}_{-0.248}$ \\
TabPFN-3 (1) & $1078^{+92}_{-135}$ & $0.851^{+0.315}_{-0.267}$ & $0.851^{+0.315}_{-0.267}$ & $0.366^{+0.084}_{-0.093}$ & $0.547^{+0.161}_{-0.258}$ \\
GP & $936^{+156}_{-252}$ & $1.422^{+0.401}_{-0.400}$ & $1.418^{+0.243}_{-0.374}$ & $0.486^{+0.055}_{-0.164}$ & $0.807^{+0.097}_{-0.446}$ \\
Deep ens. & $934^{+67}_{-111}$ & $1.259^{+0.077}_{-0.144}$ & $1.217^{+0.100}_{-0.132}$ & $0.448^{+0.043}_{-0.066}$ & $0.703^{+0.083}_{-0.217}$ \\
 
\bottomrule
\end{tabular}
\end{table}

\begin{table}[!htbp]
\centering\footnotesize\setlength{\tabcolsep}{4pt}\renewcommand{\arraystretch}{1.18}
\caption{BeyondArena, random contexts of 1K rows (5 per dataset, on the 25 datasets with at least 1.3K rows): Elo on
the joint NLL and medians over datasets of the joint NLL, marginal NLL, CRPS and MSE per query, as in
Table~\ref{tab:bench-ci}.}
\label{tab:bench-ci-1k}
\begin{tabular}{@{}lccccc@{}}
\toprule
model & Elo & joint NLL & marginal NLL & CRPS & MSE \\
\midrule
EpICL-Lat (16) & $2069^{+233}_{-132}$ & $-0.154^{+0.671}_{-0.633}$ & $-0.152^{+0.670}_{-0.632}$ & $0.238^{+0.127}_{-0.119}$ & $0.246^{+0.238}_{-0.134}$ \\
EpICL (16) & $1993^{+238}_{-135}$ & $-0.155^{+0.670}_{-0.631}$ & $-0.151^{+0.667}_{-0.633}$ & $0.239^{+0.125}_{-0.131}$ & $0.247^{+0.238}_{-0.135}$ \\
KumoL-Epi (16) & $1898^{+101}_{-64}$ & $-0.071^{+0.667}_{-0.913}$ & $-0.066^{+0.661}_{-0.848}$ & $0.238^{+0.120}_{-0.135}$ & $0.245^{+0.240}_{-0.136}$ \\
EpICL-Lat (1) & $1896^{+156}_{-110}$ & $-0.147^{+0.668}_{-0.623}$ & $-0.142^{+0.663}_{-0.621}$ & $0.240^{+0.127}_{-0.111}$ & $0.249^{+0.236}_{-0.133}$ \\
KumoL-Epi-Lat (16) & $1886^{+107}_{-67}$ & $-0.069^{+0.665}_{-0.911}$ & $-0.066^{+0.661}_{-0.848}$ & $0.238^{+0.120}_{-0.135}$ & $0.245^{+0.240}_{-0.136}$ \\
EpICL (1) & $1864^{+161}_{-109}$ & $-0.150^{+0.671}_{-0.616}$ & $-0.143^{+0.665}_{-0.617}$ & $0.241^{+0.124}_{-0.127}$ & $0.248^{+0.237}_{-0.131}$ \\
Kumo L (16) & $1789^{+85}_{-54}$ & $-0.066^{+0.661}_{-0.848}$ & $-0.066^{+0.661}_{-0.848}$ & $0.238^{+0.120}_{-0.135}$ & $0.245^{+0.240}_{-0.136}$ \\
Kumo L (16) + GP copula & $1783^{+100}_{-69}$ & $-0.066^{+0.670}_{-0.868}$ & $-0.066^{+0.661}_{-0.848}$ & $0.238^{+0.120}_{-0.135}$ & $0.245^{+0.240}_{-0.136}$ \\
EpICL-S (8) & $1663^{+120}_{-90}$ & $0.243^{+0.299}_{-1.003}$ & $0.244^{+0.293}_{-1.003}$ & $0.245^{+0.135}_{-0.131}$ & $0.346^{+0.146}_{-0.224}$ \\
KumoS-Epi (8) & $1597^{+75}_{-62}$ & $-0.078^{+0.661}_{-0.587}$ & $-0.070^{+0.653}_{-0.592}$ & $0.243^{+0.120}_{-0.129}$ & $0.348^{+0.145}_{-0.227}$ \\
Kumo S (8) & $1528^{+75}_{-68}$ & $-0.070^{+0.653}_{-0.592}$ & $-0.070^{+0.653}_{-0.592}$ & $0.243^{+0.120}_{-0.129}$ & $0.348^{+0.145}_{-0.227}$ \\
KumoL-Epi (1) & $1519^{+86}_{-90}$ & $0.034^{+0.640}_{-0.829}$ & $0.041^{+0.634}_{-0.769}$ & $0.243^{+0.118}_{-0.139}$ & $0.244^{+0.245}_{-0.130}$ \\
KumoL-Epi-Lat (1) & $1513^{+84}_{-85}$ & $0.036^{+0.638}_{-0.831}$ & $0.041^{+0.634}_{-0.771}$ & $0.243^{+0.118}_{-0.139}$ & $0.244^{+0.245}_{-0.130}$ \\
TabICLv2-Epi (8) & $1481^{+89}_{-88}$ & $0.325^{+0.461}_{-1.023}$ & $0.330^{+0.506}_{-1.022}$ & $0.258^{+0.117}_{-0.125}$ & $0.361^{+0.137}_{-0.237}$ \\
Kumo L (1) + GP copula & $1429^{+99}_{-108}$ & $0.041^{+0.642}_{-0.788}$ & $0.041^{+0.634}_{-0.769}$ & $0.243^{+0.118}_{-0.139}$ & $0.244^{+0.245}_{-0.130}$ \\
Kumo L (1) & $1417^{+92}_{-106}$ & $0.041^{+0.634}_{-0.769}$ & $0.041^{+0.634}_{-0.769}$ & $0.243^{+0.118}_{-0.139}$ & $0.244^{+0.245}_{-0.130}$ \\
TabICLv2 (32) & $1416^{+86}_{-93}$ & $0.324^{+0.515}_{-1.013}$ & $0.324^{+0.515}_{-1.013}$ & $0.259^{+0.117}_{-0.126}$ & $0.362^{+0.134}_{-0.237}$ \\
TabPFN-3-Epi (8) & $1384^{+78}_{-90}$ & $-0.062^{+0.682}_{-0.585}$ & $-0.058^{+0.678}_{-0.583}$ & $0.251^{+0.116}_{-0.117}$ & $0.357^{+0.139}_{-0.229}$ \\
TabICLv2 (1) & $1303^{+92}_{-105}$ & $0.365^{+0.486}_{-0.875}$ & $0.365^{+0.486}_{-0.875}$ & $0.262^{+0.115}_{-0.129}$ & $0.370^{+0.140}_{-0.241}$ \\
TabPFN-3 (8) & $1290^{+86}_{-104}$ & $-0.058^{+0.678}_{-0.583}$ & $-0.058^{+0.678}_{-0.583}$ & $0.251^{+0.116}_{-0.117}$ & $0.357^{+0.139}_{-0.229}$ \\
Kumo S (1) & $1178^{+97}_{-137}$ & $0.112^{+0.545}_{-0.622}$ & $0.112^{+0.545}_{-0.622}$ & $0.246^{+0.118}_{-0.130}$ & $0.348^{+0.148}_{-0.225}$ \\
GP & $800^{+180}_{-349}$ & $0.972^{+0.221}_{-0.471}$ & $0.989^{+0.212}_{-0.481}$ & $0.347^{+0.087}_{-0.164}$ & $0.409^{+0.233}_{-0.250}$ \\
TabPFN-3 (1) & $783^{+136}_{-269}$ & $0.393^{+0.437}_{-0.614}$ & $0.393^{+0.437}_{-0.614}$ & $0.257^{+0.112}_{-0.120}$ & $0.361^{+0.142}_{-0.228}$ \\
Deep ens. & $522^{+130}_{-299}$ & $0.979^{+0.208}_{-0.489}$ & $0.955^{+0.233}_{-0.639}$ & $0.322^{+0.114}_{-0.105}$ & $0.437^{+0.208}_{-0.277}$ \\
 
\bottomrule
\end{tabular}
\end{table}

\begin{table}[!htbp]
\centering\footnotesize\setlength{\tabcolsep}{4pt}
\caption{BeyondArena: paired comparisons per query (standardized labels). Each cell gives the mean over datasets as
$m_{\pm h}$, with $h$ the half-width of its 95\% Student interval, and, in parentheses, the datasets where the first
model is lower (top) or where the dependence helps (bottom). At $n=1$K, only the 25 datasets with at least 1.3K rows.
The kind of split is that of the official split of the dataset, which random contexts ignore. A copula model and the TFM whose
marginals it takes, or two copulas on the same TFM, are compared at equal marginals, by their joint minus marginal NLL.}
\label{tab:paired}
\begin{tabular}{@{}lccc@{}}
\toprule
& official splits & random contexts, $n=100$ & random contexts, $n=1$K \\
\midrule
\multicolumn{4}{@{}l}{\textit{Joint NLL of the first model minus that of the second (datasets where it is lower)}} \\
KumoL-Epi (16) $-$ Kumo L (16) & $-0.113_{\pm 0.113}$ (36/38) & $-0.078_{\pm 0.035}$ (38/38) & $-0.014_{\pm 0.007}$ (23/25) \\
KumoL-Epi (1) $-$ Kumo L (1) & $-0.099_{\pm 0.094}$ (35/38) & $-0.071_{\pm 0.035}$ (38/38) & $-0.013_{\pm 0.006}$ (23/25) \\
KumoL-Epi-Lat (16) $-$ Kumo L (16) & $-0.115_{\pm 0.112}$ (36/38) & $-0.090_{\pm 0.041}$ (38/38) & $-0.014_{\pm 0.007}$ (23/25) \\
KumoL-Epi-Lat (16) $-$ KumoL-Epi (16) & $-0.002_{\pm 0.009}$ (18/38) & $-0.012_{\pm 0.011}$ (31/38) & $-0.000_{\pm 0.001}$ (12/25) \\
TabPFN-3-Epi (8) $-$ TabPFN-3 (8) & $-0.114_{\pm 0.102}$ (35/38) & $-0.085_{\pm 0.039}$ (38/38) & $-0.021_{\pm 0.010}$ (24/25) \\
TabICLv2-Epi (8) $-$ TabICLv2 (8) & $-0.112_{\pm 0.098}$ (35/38) & $-0.084_{\pm 0.027}$ (37/38) & $-0.022_{\pm 0.010}$ (24/25) \\
EpICL (1) $-$ Kumo L (16) & $0.202_{\pm 0.266}$ (22/38) & $0.193_{\pm 0.221}$ (25/38) & $0.150_{\pm 0.228}$ (17/25) \\
EpICL (16) $-$ Kumo L (16) & $0.024_{\pm 0.189}$ (24/38) & $0.135_{\pm 0.205}$ (28/38) & $0.117_{\pm 0.222}$ (18/25) \\
EpICL (1) $-$ Kumo L (1) & $0.006_{\pm 0.254}$ (28/38) & $0.062_{\pm 0.193}$ (30/38) & $-0.034_{\pm 0.179}$ (20/25) \\
EpICL-Lat (16) $-$ Kumo L (16) & $-0.031_{\pm 0.181}$ (26/38) & $0.025_{\pm 0.157}$ (30/38) & $0.080_{\pm 0.218}$ (19/25) \\
EpICL-Lat (16) $-$ EpICL (16) & $-0.055_{\pm 0.031}$ (23/38) & $-0.110_{\pm 0.073}$ (29/38) & $-0.037_{\pm 0.039}$ (15/25) \\
EpICL-Lat (1) $-$ EpICL (1) & $-0.162_{\pm 0.173}$ (21/38) & $-0.134_{\pm 0.093}$ (32/38) & $-0.027_{\pm 0.036}$ (12/25) \\
KumoS-Epi (8) $-$ Kumo S (8) & $-0.115_{\pm 0.112}$ (38/38) & $-0.077_{\pm 0.028}$ (38/38) & $-0.013_{\pm 0.006}$ (24/25) \\
EpICL-S (8) $-$ Kumo S (8) & $-0.084_{\pm 0.145}$ (26/38) & $0.026_{\pm 0.108}$ (30/38) & $0.040_{\pm 0.123}$ (19/25) \\
KumoL-Epi (1), copula on 8 views $-$ KumoL-Epi (1) & $-0.011_{\pm 0.014}$ (31/38) & $-0.008_{\pm 0.006}$ (32/38) & $-0.001_{\pm 0.001}$ (17/25) \\
\midrule
\multicolumn{4}{@{}l}{\textit{Gain of the dependence of KumoL-Epi (16), marginal minus joint NLL (datasets where it is positive)}} \\
all datasets & $0.113_{\pm 0.113}$ (36/38) & $0.078_{\pm 0.035}$ (38/38) & $0.014_{\pm 0.007}$ (23/25) \\
iid splits & $0.015_{\pm 0.009}$ (23/25) & $0.059_{\pm 0.020}$ (25/25) & $0.014_{\pm 0.011}$ (13/14) \\
temporal splits & $0.040_{\pm 0.041}$ (7/7) & $0.036_{\pm 0.014}$ (7/7) & $0.006_{\pm 0.005}$ (5/6) \\
grouped splits & $0.605_{\pm 0.765}$ (6/6) & $0.203_{\pm 0.232}$ (6/6) & $0.024_{\pm 0.023}$ (5/5) \\
 
\bottomrule
\end{tabular}
\end{table}

\begin{table}[!htbp]
\centering\scriptsize\setlength{\tabcolsep}{1.3pt}
\caption{BeyondArena, official splits: pairwise wins on the joint NLL per query. Each cell gives the number of
datasets where the model of the row has a strictly lower joint NLL than the model of the column, out of the datasets where
both have a result. Blue: the row wins on more than half of these datasets, orange: on fewer, darker further from half.
Models in the order of their Elo.}
\label{tab:winrate}
\resizebox{\textwidth}{!}{\begin{tabular}{@{}lcccccccccccccccccccccccc@{}}
\toprule
 & \rotatebox{90}{EpICL-Lat (16)} & \rotatebox{90}{EpICL (16)} & \rotatebox{90}{KumoL-Epi-Lat (16)} & \rotatebox{90}{KumoL-Epi (16)} & \rotatebox{90}{EpICL-Lat (1)} & \rotatebox{90}{EpICL (1)} & \rotatebox{90}{Kumo L (16)} & \rotatebox{90}{Kumo L (16) + GP copula} & \rotatebox{90}{EpICL-S (8)} & \rotatebox{90}{KumoS-Epi (8)} & \rotatebox{90}{Kumo S (8)} & \rotatebox{90}{KumoL-Epi (1)} & \rotatebox{90}{KumoL-Epi-Lat (1)} & \rotatebox{90}{TabPFN-3-Epi (8)} & \rotatebox{90}{TabICLv2-Epi (8)} & \rotatebox{90}{Kumo L (1) + GP copula} & \rotatebox{90}{Kumo L (1)} & \rotatebox{90}{TabICLv2 (32)} & \rotatebox{90}{TabPFN-3 (8)} & \rotatebox{90}{TabICLv2 (1)} & \rotatebox{90}{Kumo S (1)} & \rotatebox{90}{GP} & \rotatebox{90}{TabPFN-3 (1)} & \rotatebox{90}{Deep ens.} \\
\midrule
EpICL-Lat (16) & \cellcolor{black!6} & \cellcolor{winblue!8}23/38 & \cellcolor{winblue!13}25/38 & \cellcolor{winblue!13}25/38 & \cellcolor{winblue!38}37/38 & \cellcolor{winblue!21}29/38 & \cellcolor{winblue!15}26/38 & \cellcolor{winblue!13}25/38 & \cellcolor{winblue!34}35/38 & \cellcolor{winblue!34}35/38 & \cellcolor{winblue!34}35/38 & \cellcolor{winblue!29}33/38 & \cellcolor{winblue!29}33/38 & \cellcolor{winblue!38}37/38 & \cellcolor{winblue!38}37/38 & \cellcolor{winblue!29}33/38 & \cellcolor{winblue!27}32/38 & \cellcolor{winblue!38}37/38 & \cellcolor{winblue!38}37/38 & \cellcolor{winblue!38}37/38 & \cellcolor{winblue!40}38/38 & \cellcolor{winblue!38}37/38 & \cellcolor{winblue!40}38/38 & \cellcolor{winblue!40}38/38 \\
EpICL (16) & \cellcolor{loseorange!8}15/38 & \cellcolor{black!6} & \cellcolor{winblue!11}24/38 & \cellcolor{winblue!8}23/38 & \cellcolor{winblue!15}26/38 & \cellcolor{winblue!32}34/38 & \cellcolor{winblue!11}24/38 & \cellcolor{winblue!11}24/38 & \cellcolor{winblue!32}34/38 & \cellcolor{winblue!27}32/38 & \cellcolor{winblue!32}34/38 & \cellcolor{winblue!23}30/38 & \cellcolor{winblue!23}30/38 & \cellcolor{winblue!34}35/38 & \cellcolor{winblue!38}37/38 & \cellcolor{winblue!23}30/38 & \cellcolor{winblue!23}30/38 & \cellcolor{winblue!38}37/38 & \cellcolor{winblue!36}36/38 & \cellcolor{winblue!38}37/38 & \cellcolor{winblue!34}35/38 & \cellcolor{winblue!36}36/38 & \cellcolor{winblue!40}38/38 & \cellcolor{winblue!38}37/38 \\
KumoL-Epi-Lat (16) & \cellcolor{loseorange!13}13/38 & \cellcolor{loseorange!11}14/38 & \cellcolor{black!6} & \cellcolor{loseorange!4}17/38 & \cellcolor{loseorange!2}18/38 & \cellcolor{winblue!2}20/38 & \cellcolor{winblue!36}36/38 & \cellcolor{winblue!36}36/38 & \cellcolor{winblue!6}22/38 & \cellcolor{winblue!27}32/38 & \cellcolor{winblue!34}35/38 & \cellcolor{winblue!40}38/38 & \cellcolor{winblue!40}38/38 & \cellcolor{winblue!29}33/38 & \cellcolor{winblue!27}32/38 & \cellcolor{winblue!40}38/38 & \cellcolor{winblue!40}38/38 & \cellcolor{winblue!27}32/38 & \cellcolor{winblue!36}36/38 & \cellcolor{winblue!29}33/38 & \cellcolor{winblue!40}38/38 & \cellcolor{winblue!34}35/38 & \cellcolor{winblue!40}38/38 & \cellcolor{winblue!40}38/38 \\
KumoL-Epi (16) & \cellcolor{loseorange!13}13/38 & \cellcolor{loseorange!8}15/38 & \cellcolor{winblue!4}21/38 & \cellcolor{black!6} & \cellcolor{loseorange!2}18/38 & 19/38 & \cellcolor{winblue!36}36/38 & \cellcolor{winblue!36}36/38 & \cellcolor{winblue!6}22/38 & \cellcolor{winblue!23}30/38 & \cellcolor{winblue!34}35/38 & \cellcolor{winblue!40}38/38 & \cellcolor{winblue!40}38/38 & \cellcolor{winblue!29}33/38 & \cellcolor{winblue!27}32/38 & \cellcolor{winblue!40}38/38 & \cellcolor{winblue!40}38/38 & \cellcolor{winblue!27}32/38 & \cellcolor{winblue!34}35/38 & \cellcolor{winblue!29}33/38 & \cellcolor{winblue!40}38/38 & \cellcolor{winblue!34}35/38 & \cellcolor{winblue!40}38/38 & \cellcolor{winblue!40}38/38 \\
EpICL-Lat (1) & \cellcolor{loseorange!38}1/38 & \cellcolor{loseorange!15}12/38 & \cellcolor{winblue!2}20/38 & \cellcolor{winblue!2}20/38 & \cellcolor{black!6} & \cellcolor{winblue!4}21/38 & \cellcolor{winblue!8}23/38 & \cellcolor{winblue!8}23/38 & \cellcolor{winblue!21}29/38 & \cellcolor{winblue!25}31/38 & \cellcolor{winblue!29}33/38 & \cellcolor{winblue!21}29/38 & \cellcolor{winblue!21}29/38 & \cellcolor{winblue!27}32/38 & \cellcolor{winblue!34}35/38 & \cellcolor{winblue!23}30/38 & \cellcolor{winblue!23}30/38 & \cellcolor{winblue!36}36/38 & \cellcolor{winblue!32}34/38 & \cellcolor{winblue!36}36/38 & \cellcolor{winblue!38}37/38 & \cellcolor{winblue!36}36/38 & \cellcolor{winblue!38}37/38 & \cellcolor{winblue!38}37/38 \\
EpICL (1) & \cellcolor{loseorange!21}9/38 & \cellcolor{loseorange!32}4/38 & \cellcolor{loseorange!2}18/38 & 19/38 & \cellcolor{loseorange!4}17/38 & \cellcolor{black!6} & \cellcolor{winblue!6}22/38 & \cellcolor{winblue!6}22/38 & \cellcolor{winblue!21}29/38 & \cellcolor{winblue!19}28/38 & \cellcolor{winblue!23}30/38 & \cellcolor{winblue!17}27/38 & \cellcolor{winblue!17}27/38 & \cellcolor{winblue!25}31/38 & \cellcolor{winblue!36}36/38 & \cellcolor{winblue!19}28/38 & \cellcolor{winblue!19}28/38 & \cellcolor{winblue!36}36/38 & \cellcolor{winblue!29}33/38 & \cellcolor{winblue!36}36/38 & \cellcolor{winblue!29}33/38 & \cellcolor{winblue!32}34/38 & \cellcolor{winblue!36}36/38 & \cellcolor{winblue!38}37/38 \\
Kumo L (16) & \cellcolor{loseorange!15}12/38 & \cellcolor{loseorange!11}14/38 & \cellcolor{loseorange!36}2/38 & \cellcolor{loseorange!36}2/38 & \cellcolor{loseorange!8}15/38 & \cellcolor{loseorange!6}16/38 & \cellcolor{black!6} & \cellcolor{loseorange!8}15/38 & \cellcolor{loseorange!2}18/38 & \cellcolor{winblue!13}25/38 & \cellcolor{winblue!27}32/38 & \cellcolor{winblue!29}33/38 & \cellcolor{winblue!32}34/38 & \cellcolor{winblue!19}28/38 & \cellcolor{winblue!17}27/38 & \cellcolor{winblue!38}37/38 & \cellcolor{winblue!40}38/38 & \cellcolor{winblue!27}32/38 & \cellcolor{winblue!29}33/38 & \cellcolor{winblue!29}33/38 & \cellcolor{winblue!40}38/38 & \cellcolor{winblue!32}34/38 & \cellcolor{winblue!40}38/38 & \cellcolor{winblue!40}38/38 \\
Kumo L (16) + GP copula & \cellcolor{loseorange!13}13/38 & \cellcolor{loseorange!11}14/38 & \cellcolor{loseorange!36}2/38 & \cellcolor{loseorange!36}2/38 & \cellcolor{loseorange!8}15/38 & \cellcolor{loseorange!6}16/38 & \cellcolor{winblue!8}23/38 & \cellcolor{black!6} & \cellcolor{winblue!2}20/38 & \cellcolor{winblue!8}23/38 & \cellcolor{winblue!23}30/38 & \cellcolor{winblue!34}35/38 & \cellcolor{winblue!34}35/38 & \cellcolor{winblue!19}28/38 & \cellcolor{winblue!19}28/38 & \cellcolor{winblue!40}38/38 & \cellcolor{winblue!36}36/38 & \cellcolor{winblue!23}30/38 & \cellcolor{winblue!25}31/38 & \cellcolor{winblue!25}31/38 & \cellcolor{winblue!36}36/38 & \cellcolor{winblue!32}34/38 & \cellcolor{winblue!36}36/38 & \cellcolor{winblue!36}36/38 \\
EpICL-S (8) & \cellcolor{loseorange!34}3/38 & \cellcolor{loseorange!32}4/38 & \cellcolor{loseorange!6}16/38 & \cellcolor{loseorange!6}16/38 & \cellcolor{loseorange!21}9/38 & \cellcolor{loseorange!21}9/38 & \cellcolor{winblue!2}20/38 & \cellcolor{loseorange!2}18/38 & \cellcolor{black!6} & \cellcolor{winblue!11}24/38 & \cellcolor{winblue!15}26/38 & \cellcolor{winblue!15}26/38 & \cellcolor{winblue!15}26/38 & \cellcolor{winblue!32}34/38 & \cellcolor{winblue!32}34/38 & \cellcolor{winblue!15}26/38 & \cellcolor{winblue!15}26/38 & \cellcolor{winblue!32}34/38 & \cellcolor{winblue!32}34/38 & \cellcolor{winblue!34}35/38 & \cellcolor{winblue!29}33/38 & \cellcolor{winblue!36}36/38 & \cellcolor{winblue!38}37/38 & \cellcolor{winblue!40}38/38 \\
KumoS-Epi (8) & \cellcolor{loseorange!34}3/38 & \cellcolor{loseorange!27}6/38 & \cellcolor{loseorange!27}6/38 & \cellcolor{loseorange!23}8/38 & \cellcolor{loseorange!25}7/38 & \cellcolor{loseorange!19}10/38 & \cellcolor{loseorange!13}13/38 & \cellcolor{loseorange!8}15/38 & \cellcolor{loseorange!11}14/38 & \cellcolor{black!6} & \cellcolor{winblue!40}38/38 & \cellcolor{winblue!19}28/38 & \cellcolor{winblue!19}28/38 & \cellcolor{winblue!21}29/38 & \cellcolor{winblue!25}31/38 & \cellcolor{winblue!19}28/38 & \cellcolor{winblue!21}29/38 & \cellcolor{winblue!29}33/38 & \cellcolor{winblue!27}32/38 & \cellcolor{winblue!32}34/38 & \cellcolor{winblue!40}38/38 & \cellcolor{winblue!34}35/38 & \cellcolor{winblue!40}38/38 & \cellcolor{winblue!40}38/38 \\
Kumo S (8) & \cellcolor{loseorange!34}3/38 & \cellcolor{loseorange!32}4/38 & \cellcolor{loseorange!34}3/38 & \cellcolor{loseorange!34}3/38 & \cellcolor{loseorange!29}5/38 & \cellcolor{loseorange!23}8/38 & \cellcolor{loseorange!27}6/38 & \cellcolor{loseorange!23}8/38 & \cellcolor{loseorange!15}12/38 & \cellcolor{loseorange!40}0/38 & \cellcolor{black!6} & \cellcolor{winblue!4}21/38 & \cellcolor{winblue!4}21/38 & \cellcolor{winblue!4}21/38 & \cellcolor{winblue!11}24/38 & \cellcolor{winblue!11}24/38 & \cellcolor{winblue!17}27/38 & \cellcolor{winblue!27}32/38 & \cellcolor{winblue!21}29/38 & \cellcolor{winblue!32}34/38 & \cellcolor{winblue!38}37/38 & \cellcolor{winblue!32}34/38 & \cellcolor{winblue!40}38/38 & \cellcolor{winblue!38}37/38 \\
KumoL-Epi (1) & \cellcolor{loseorange!29}5/38 & \cellcolor{loseorange!23}8/38 & \cellcolor{loseorange!40}0/38 & \cellcolor{loseorange!40}0/38 & \cellcolor{loseorange!21}9/38 & \cellcolor{loseorange!17}11/38 & \cellcolor{loseorange!29}5/38 & \cellcolor{loseorange!34}3/38 & \cellcolor{loseorange!15}12/38 & \cellcolor{loseorange!19}10/38 & \cellcolor{loseorange!4}17/38 & \cellcolor{black!6} & \cellcolor{winblue!4}21/38 & 19/38 & \cellcolor{winblue!2}20/38 & \cellcolor{winblue!32}34/38 & \cellcolor{winblue!34}35/38 & \cellcolor{winblue!8}23/38 & \cellcolor{winblue!8}23/38 & \cellcolor{winblue!17}27/38 & \cellcolor{winblue!32}34/38 & \cellcolor{winblue!32}34/38 & \cellcolor{winblue!38}37/38 & \cellcolor{winblue!40}38/38 \\
KumoL-Epi-Lat (1) & \cellcolor{loseorange!29}5/38 & \cellcolor{loseorange!23}8/38 & \cellcolor{loseorange!40}0/38 & \cellcolor{loseorange!40}0/38 & \cellcolor{loseorange!21}9/38 & \cellcolor{loseorange!17}11/38 & \cellcolor{loseorange!32}4/38 & \cellcolor{loseorange!34}3/38 & \cellcolor{loseorange!15}12/38 & \cellcolor{loseorange!19}10/38 & \cellcolor{loseorange!4}17/38 & \cellcolor{loseorange!4}17/38 & \cellcolor{black!6} & \cellcolor{loseorange!2}18/38 & 19/38 & \cellcolor{winblue!34}35/38 & \cellcolor{winblue!32}34/38 & \cellcolor{winblue!8}23/38 & \cellcolor{winblue!6}22/38 & \cellcolor{winblue!17}27/38 & \cellcolor{winblue!29}33/38 & \cellcolor{winblue!32}34/38 & \cellcolor{winblue!38}37/38 & \cellcolor{winblue!40}38/38 \\
TabPFN-3-Epi (8) & \cellcolor{loseorange!38}1/38 & \cellcolor{loseorange!34}3/38 & \cellcolor{loseorange!29}5/38 & \cellcolor{loseorange!29}5/38 & \cellcolor{loseorange!27}6/38 & \cellcolor{loseorange!25}7/38 & \cellcolor{loseorange!19}10/38 & \cellcolor{loseorange!19}10/38 & \cellcolor{loseorange!32}4/38 & \cellcolor{loseorange!21}9/38 & \cellcolor{loseorange!4}17/38 & 19/38 & \cellcolor{winblue!2}20/38 & \cellcolor{black!6} & \cellcolor{winblue!2}20/38 & \cellcolor{winblue!4}21/38 & \cellcolor{winblue!6}22/38 & \cellcolor{winblue!11}24/38 & \cellcolor{winblue!34}35/38 & \cellcolor{winblue!17}27/38 & \cellcolor{winblue!29}33/38 & \cellcolor{winblue!34}35/38 & \cellcolor{winblue!38}37/38 & \cellcolor{winblue!40}38/38 \\
TabICLv2-Epi (8) & \cellcolor{loseorange!38}1/38 & \cellcolor{loseorange!38}1/38 & \cellcolor{loseorange!27}6/38 & \cellcolor{loseorange!27}6/38 & \cellcolor{loseorange!34}3/38 & \cellcolor{loseorange!36}2/38 & \cellcolor{loseorange!17}11/38 & \cellcolor{loseorange!19}10/38 & \cellcolor{loseorange!32}4/38 & \cellcolor{loseorange!25}7/38 & \cellcolor{loseorange!11}14/38 & \cellcolor{loseorange!2}18/38 & 19/38 & \cellcolor{loseorange!2}18/38 & \cellcolor{black!6} & \cellcolor{winblue!11}24/38 & \cellcolor{winblue!8}23/38 & \cellcolor{winblue!21}29/38 & \cellcolor{winblue!13}25/38 & \cellcolor{winblue!32}34/38 & \cellcolor{winblue!15}26/38 & \cellcolor{winblue!34}35/38 & \cellcolor{winblue!29}33/38 & \cellcolor{winblue!38}37/38 \\
Kumo L (1) + GP copula & \cellcolor{loseorange!29}5/38 & \cellcolor{loseorange!23}8/38 & \cellcolor{loseorange!40}0/38 & \cellcolor{loseorange!40}0/38 & \cellcolor{loseorange!23}8/38 & \cellcolor{loseorange!19}10/38 & \cellcolor{loseorange!38}1/38 & \cellcolor{loseorange!40}0/38 & \cellcolor{loseorange!15}12/38 & \cellcolor{loseorange!19}10/38 & \cellcolor{loseorange!11}14/38 & \cellcolor{loseorange!32}4/38 & \cellcolor{loseorange!34}3/38 & \cellcolor{loseorange!4}17/38 & \cellcolor{loseorange!11}14/38 & \cellcolor{black!6} & \cellcolor{winblue!13}25/38 & 19/38 & \cellcolor{winblue!4}21/38 & \cellcolor{winblue!8}23/38 & \cellcolor{winblue!25}31/38 & \cellcolor{winblue!27}32/38 & \cellcolor{winblue!34}35/38 & \cellcolor{winblue!34}35/38 \\
Kumo L (1) & \cellcolor{loseorange!27}6/38 & \cellcolor{loseorange!23}8/38 & \cellcolor{loseorange!40}0/38 & \cellcolor{loseorange!40}0/38 & \cellcolor{loseorange!23}8/38 & \cellcolor{loseorange!19}10/38 & \cellcolor{loseorange!40}0/38 & \cellcolor{loseorange!36}2/38 & \cellcolor{loseorange!15}12/38 & \cellcolor{loseorange!21}9/38 & \cellcolor{loseorange!17}11/38 & \cellcolor{loseorange!34}3/38 & \cellcolor{loseorange!32}4/38 & \cellcolor{loseorange!6}16/38 & \cellcolor{loseorange!8}15/38 & \cellcolor{loseorange!13}13/38 & \cellcolor{black!6} & \cellcolor{winblue!2}20/38 & 19/38 & \cellcolor{winblue!11}24/38 & \cellcolor{winblue!29}33/38 & \cellcolor{winblue!29}33/38 & \cellcolor{winblue!36}36/38 & \cellcolor{winblue!36}36/38 \\
TabICLv2 (32) & \cellcolor{loseorange!38}1/38 & \cellcolor{loseorange!38}1/38 & \cellcolor{loseorange!27}6/38 & \cellcolor{loseorange!27}6/38 & \cellcolor{loseorange!36}2/38 & \cellcolor{loseorange!36}2/38 & \cellcolor{loseorange!27}6/38 & \cellcolor{loseorange!23}8/38 & \cellcolor{loseorange!32}4/38 & \cellcolor{loseorange!29}5/38 & \cellcolor{loseorange!27}6/38 & \cellcolor{loseorange!8}15/38 & \cellcolor{loseorange!8}15/38 & \cellcolor{loseorange!11}14/38 & \cellcolor{loseorange!21}9/38 & 19/38 & \cellcolor{loseorange!2}18/38 & \cellcolor{black!6} & \cellcolor{loseorange!2}18/38 & \cellcolor{winblue!25}31/38 & \cellcolor{winblue!8}23/38 & \cellcolor{winblue!32}34/38 & \cellcolor{winblue!29}33/38 & \cellcolor{winblue!36}36/38 \\
TabPFN-3 (8) & \cellcolor{loseorange!38}1/38 & \cellcolor{loseorange!36}2/38 & \cellcolor{loseorange!36}2/38 & \cellcolor{loseorange!34}3/38 & \cellcolor{loseorange!32}4/38 & \cellcolor{loseorange!29}5/38 & \cellcolor{loseorange!29}5/38 & \cellcolor{loseorange!25}7/38 & \cellcolor{loseorange!32}4/38 & \cellcolor{loseorange!27}6/38 & \cellcolor{loseorange!21}9/38 & \cellcolor{loseorange!8}15/38 & \cellcolor{loseorange!6}16/38 & \cellcolor{loseorange!34}3/38 & \cellcolor{loseorange!13}13/38 & \cellcolor{loseorange!4}17/38 & 19/38 & \cellcolor{winblue!2}20/38 & \cellcolor{black!6} & \cellcolor{winblue!11}24/38 & \cellcolor{winblue!23}30/38 & \cellcolor{winblue!32}34/38 & \cellcolor{winblue!38}37/38 & \cellcolor{winblue!38}37/38 \\
TabICLv2 (1) & \cellcolor{loseorange!38}1/38 & \cellcolor{loseorange!38}1/38 & \cellcolor{loseorange!29}5/38 & \cellcolor{loseorange!29}5/38 & \cellcolor{loseorange!36}2/38 & \cellcolor{loseorange!36}2/38 & \cellcolor{loseorange!29}5/38 & \cellcolor{loseorange!25}7/38 & \cellcolor{loseorange!34}3/38 & \cellcolor{loseorange!32}4/38 & \cellcolor{loseorange!32}4/38 & \cellcolor{loseorange!17}11/38 & \cellcolor{loseorange!17}11/38 & \cellcolor{loseorange!17}11/38 & \cellcolor{loseorange!32}4/38 & \cellcolor{loseorange!8}15/38 & \cellcolor{loseorange!11}14/38 & \cellcolor{loseorange!25}7/38 & \cellcolor{loseorange!11}14/38 & \cellcolor{black!6} & \cellcolor{winblue!11}24/38 & \cellcolor{winblue!29}33/38 & \cellcolor{winblue!27}32/38 & \cellcolor{winblue!38}37/38 \\
Kumo S (1) & \cellcolor{loseorange!40}0/38 & \cellcolor{loseorange!34}3/38 & \cellcolor{loseorange!40}0/38 & \cellcolor{loseorange!40}0/38 & \cellcolor{loseorange!38}1/38 & \cellcolor{loseorange!29}5/38 & \cellcolor{loseorange!40}0/38 & \cellcolor{loseorange!36}2/38 & \cellcolor{loseorange!29}5/38 & \cellcolor{loseorange!40}0/38 & \cellcolor{loseorange!38}1/38 & \cellcolor{loseorange!32}4/38 & \cellcolor{loseorange!29}5/38 & \cellcolor{loseorange!29}5/38 & \cellcolor{loseorange!15}12/38 & \cellcolor{loseorange!25}7/38 & \cellcolor{loseorange!29}5/38 & \cellcolor{loseorange!8}15/38 & \cellcolor{loseorange!23}8/38 & \cellcolor{loseorange!11}14/38 & \cellcolor{black!6} & \cellcolor{winblue!27}32/38 & \cellcolor{winblue!36}36/38 & \cellcolor{winblue!38}37/38 \\
GP & \cellcolor{loseorange!38}1/38 & \cellcolor{loseorange!36}2/38 & \cellcolor{loseorange!34}3/38 & \cellcolor{loseorange!34}3/38 & \cellcolor{loseorange!36}2/38 & \cellcolor{loseorange!32}4/38 & \cellcolor{loseorange!32}4/38 & \cellcolor{loseorange!32}4/38 & \cellcolor{loseorange!36}2/38 & \cellcolor{loseorange!34}3/38 & \cellcolor{loseorange!32}4/38 & \cellcolor{loseorange!32}4/38 & \cellcolor{loseorange!32}4/38 & \cellcolor{loseorange!34}3/38 & \cellcolor{loseorange!34}3/38 & \cellcolor{loseorange!27}6/38 & \cellcolor{loseorange!29}5/38 & \cellcolor{loseorange!32}4/38 & \cellcolor{loseorange!32}4/38 & \cellcolor{loseorange!29}5/38 & \cellcolor{loseorange!27}6/38 & \cellcolor{black!6} & \cellcolor{loseorange!11}14/38 & \cellcolor{winblue!13}25/38 \\
TabPFN-3 (1) & \cellcolor{loseorange!40}0/38 & \cellcolor{loseorange!40}0/38 & \cellcolor{loseorange!40}0/38 & \cellcolor{loseorange!40}0/38 & \cellcolor{loseorange!38}1/38 & \cellcolor{loseorange!36}2/38 & \cellcolor{loseorange!40}0/38 & \cellcolor{loseorange!36}2/38 & \cellcolor{loseorange!38}1/38 & \cellcolor{loseorange!40}0/38 & \cellcolor{loseorange!40}0/38 & \cellcolor{loseorange!38}1/38 & \cellcolor{loseorange!38}1/38 & \cellcolor{loseorange!38}1/38 & \cellcolor{loseorange!29}5/38 & \cellcolor{loseorange!34}3/38 & \cellcolor{loseorange!36}2/38 & \cellcolor{loseorange!29}5/38 & \cellcolor{loseorange!38}1/38 & \cellcolor{loseorange!27}6/38 & \cellcolor{loseorange!36}2/38 & \cellcolor{winblue!11}24/38 & \cellcolor{black!6} & \cellcolor{winblue!23}30/38 \\
Deep ens. & \cellcolor{loseorange!40}0/38 & \cellcolor{loseorange!38}1/38 & \cellcolor{loseorange!40}0/38 & \cellcolor{loseorange!40}0/38 & \cellcolor{loseorange!38}1/38 & \cellcolor{loseorange!38}1/38 & \cellcolor{loseorange!40}0/38 & \cellcolor{loseorange!36}2/38 & \cellcolor{loseorange!40}0/38 & \cellcolor{loseorange!40}0/38 & \cellcolor{loseorange!38}1/38 & \cellcolor{loseorange!40}0/38 & \cellcolor{loseorange!40}0/38 & \cellcolor{loseorange!40}0/38 & \cellcolor{loseorange!38}1/38 & \cellcolor{loseorange!34}3/38 & \cellcolor{loseorange!36}2/38 & \cellcolor{loseorange!36}2/38 & \cellcolor{loseorange!38}1/38 & \cellcolor{loseorange!38}1/38 & \cellcolor{loseorange!38}1/38 & \cellcolor{loseorange!13}13/38 & \cellcolor{loseorange!23}8/38 & \cellcolor{black!6} \\
\bottomrule
\end{tabular}
 }
\end{table}

\begin{table}[!htbp]
\centering\scriptsize\setlength{\tabcolsep}{3pt}
\caption{BeyondArena, official splits: marginal NLL per query on each dataset (standardized labels, lower is better),
for the variants of EpICL, their copula versions and Kumo \mbox{Tabular-L}. KumoL-Epi and KumoL-Epi-Lat take the
marginals of Kumo \mbox{Tabular-L} with the same number of estimators. Best of each row in bold. $^\dagger$: discrete
labels.}
\label{tab:per-dataset-marg}
\resizebox{\textwidth}{!}{%
\begin{tabular}{@{}lcccccccccc@{}}
\toprule
dataset & EpICL (1) & EpICL (16) & EpICL-Lat (1) & EpICL-Lat (16) & KumoL-Epi (1) & KumoL-Epi (16) & KumoL-Epi-Lat (1)
& KumoL-Epi-Lat (16) & Kumo L (1) & Kumo L (16) \\
\midrule
5g energy consumption & $-0.144$ & $-0.176$ & $-0.161$ & $\mathbf{-0.213}$ & $0.096$ & $-0.110$ & $0.097$ & $-0.111$ & $0.096$ & $-0.110$ \\
airfoil self noise & $-1.036$ & $\mathbf{-1.055}$ & $-1.017$ & $-1.050$ & $-0.716$ & $-0.943$ & $-0.721$ & $-0.941$ & $-0.716$ & $-0.943$ \\
allstate claims severity & $0.979$ & $\mathbf{0.974}$ & $0.982$ & $0.975$ & $1.044$ & $1.009$ & $1.044$ & $1.009$ & $1.044$ & $1.009$ \\
blood tests drink prediction$^\dagger$ & $0.725$ & $0.661$ & $0.621$ & $0.573$ & $0.181$ & $0.007$ & $0.176$ & $\mathbf{0.005}$ & $0.181$ & $0.007$ \\
body density prediction & $0.832$ & $0.829$ & $0.832$ & $\mathbf{0.825}$ & $0.942$ & $0.880$ & $0.942$ & $0.880$ & $0.942$ & $0.880$ \\
california house prices 2020 & $-0.863$ & $\mathbf{-0.880}$ & $-0.851$ & $-0.875$ & $-0.632$ & $-0.771$ & $-0.632$ & $-0.771$ & $-0.632$ & $-0.771$ \\
cirrhosis patient survival prediction & $\mathbf{1.094}$ & $1.102$ & $1.100$ & $1.100$ & $1.244$ & $1.172$ & $1.244$ & $1.172$ & $1.244$ & $1.172$ \\
coffee rating prediction$^\dagger$ & $-0.000$ & $-0.229$ & $0.006$ & $-0.286$ & $-1.004$ & $-1.738$ & $-1.008$ & $\mathbf{-1.740}$ & $-1.004$ & $-1.738$ \\
concrete compressive strength & $-0.739$ & $-0.782$ & $-0.817$ & $-0.885$ & $-0.746$ & $\mathbf{-0.904}$ & $-0.737$ & $-0.904$ & $-0.746$ & $\mathbf{-0.904}$ \\
diamonds & $-1.528$ & $-1.553$ & $-1.509$ & $\mathbf{-1.565}$ & $-1.286$ & $-1.523$ & $-1.285$ & $-1.522$ & $-1.286$ & $-1.523$ \\
early learning predictors & $1.212$ & $\mathbf{1.194}$ & $1.214$ & $1.195$ & $1.262$ & $1.217$ & $1.262$ & $1.217$ & $1.262$ & $1.217$ \\
fiat 500 & $-0.321$ & $-0.404$ & $-0.405$ & $-0.521$ & $-0.439$ & $\mathbf{-0.648}$ & $-0.435$ & $-0.647$ & $-0.439$ & $\mathbf{-0.648}$ \\
food delivery time$^\dagger$ & $1.010$ & $\mathbf{1.000}$ & $1.019$ & $1.002$ & $1.051$ & $1.005$ & $1.051$ & $1.005$ & $1.051$ & $1.005$ \\
forest fires$^\dagger$ & $-0.197$ & $-0.146$ & $-0.394$ & $-0.418$ & $-0.789$ & $\mathbf{-0.913}$ & $-0.786$ & $-0.910$ & $-0.789$ & $\mathbf{-0.913}$ \\
garments worker productivity & $-1.695$ & $-1.668$ & $-1.802$ & $\mathbf{-1.844}$ & $-1.428$ & $-1.807$ & $-1.431$ & $-1.808$ & $-1.428$ & $-1.807$ \\
healthcare insurance expenses & $-2.818$ & $-2.908$ & $-3.199$ & $-3.355$ & $-3.106$ & $\mathbf{-3.676}$ & $-3.107$ & $-3.675$ & $-3.106$ & $\mathbf{-3.676}$ \\
houses & $-0.046$ & $\mathbf{-0.074}$ & $-0.030$ & $-0.066$ & $0.123$ & $0.016$ & $0.122$ & $0.017$ & $0.123$ & $0.016$ \\
immoscout german house prices & $0.342$ & $0.323$ & $0.344$ & $\mathbf{0.315}$ & $0.437$ & $0.366$ & $0.437$ & $0.366$ & $0.437$ & $0.366$ \\
mercedes benz greener manufacturing & $\mathbf{0.439}$ & $0.446$ & $0.443$ & $0.443$ & $0.595$ & $0.536$ & $0.595$ & $0.536$ & $0.595$ & $0.536$ \\
miami housing & $-0.400$ & $\mathbf{-0.412}$ & $-0.386$ & $-0.401$ & $-0.207$ & $-0.313$ & $-0.207$ & $-0.313$ & $-0.207$ & $-0.313$ \\
mutual funds india & $-0.437$ & $-0.437$ & $-0.447$ & $\mathbf{-0.460}$ & $-0.221$ & $-0.367$ & $-0.220$ & $-0.367$ & $-0.221$ & $-0.367$ \\
obesity estimation & $3.826$ & $1.258$ & $1.600$ & $1.172$ & $1.194$ & $1.137$ & $1.194$ & $\mathbf{1.137}$ & $1.194$ & $1.137$ \\
physiochemical protein & $0.895$ & $-0.431$ & $-0.186$ & $\mathbf{-0.511}$ & $-0.243$ & $-0.416$ & $-0.243$ & $-0.415$ & $-0.243$ & $-0.416$ \\
qsar aquatic toxicity & $0.753$ & $\mathbf{0.749}$ & $0.755$ & $0.751$ & $0.864$ & $0.805$ & $0.864$ & $0.805$ & $0.864$ & $0.805$ \\
qsar fish toxicity & $0.686$ & $\mathbf{0.668}$ & $0.695$ & $0.677$ & $0.778$ & $0.704$ & $0.776$ & $0.704$ & $0.778$ & $0.704$ \\
qsar tid 11 & $-0.090$ & $-0.224$ & $-0.107$ & $\mathbf{-0.271}$ & $-0.046$ & $-0.227$ & $-0.049$ & $-0.227$ & $-0.046$ & $-0.227$ \\
rossmann store sales & $0.594$ & $0.330$ & $0.435$ & $\mathbf{0.273}$ & $0.689$ & $0.447$ & $0.687$ & $0.449$ & $0.689$ & $0.447$ \\
santander transaction value & $0.931$ & $0.900$ & $0.923$ & $0.887$ & $0.926$ & $\mathbf{0.855}$ & $0.926$ & $0.855$ & $0.926$ & $\mathbf{0.855}$ \\
sat11 hand algo runtime$^\dagger$ & $-2.598$ & $-2.620$ & $-2.766$ & $\mathbf{-2.964}$ & $-2.279$ & $-2.540$ & $-2.275$ & $-2.541$ & $-2.279$ & $-2.540$ \\
sberbank housing market forecasting & $0.376$ & $0.476$ & $\mathbf{0.296}$ & $0.322$ & $0.591$ & $0.428$ & $0.590$ & $0.428$ & $0.591$ & $0.428$ \\
sf permit time & $1.198$ & $1.177$ & $1.214$ & $1.168$ & $1.213$ & $\mathbf{1.154}$ & $1.213$ & $1.154$ & $1.213$ & $\mathbf{1.154}$ \\
student portuguese performance$^\dagger$ & $0.807$ & $0.759$ & $0.703$ & $0.671$ & $0.069$ & $-0.409$ & $0.072$ & $\mathbf{-0.409}$ & $0.069$ & $-0.409$ \\
superconductivity & $-1.059$ & $\mathbf{-1.103}$ & $-1.024$ & $-1.077$ & $-0.845$ & $-1.023$ & $-0.844$ & $-1.024$ & $-0.845$ & $-1.023$ \\
telemonitoring parkinsons biomedical voice measurements & $\mathbf{1.385}$ & $1.390$ & $1.431$ & $1.422$ & $1.421$ & $1.413$ & $1.422$ & $1.413$ & $1.421$ & $1.413$ \\
video game fps prediction & $-2.114$ & $-2.081$ & $\mathbf{-2.373}$ & $-2.361$ & $-1.641$ & $-2.280$ & $-1.642$ & $-2.281$ & $-1.641$ & $-2.280$ \\
video transcoding time prediction & $-0.408$ & $-0.452$ & $-0.417$ & $\mathbf{-0.470}$ & $-0.199$ & $-0.347$ & $-0.198$ & $-0.347$ & $-0.199$ & $-0.347$ \\
wine quality$^\dagger$ & $-2.455$ & $-3.013$ & $-2.652$ & $-3.229$ & $-3.202$ & $-3.814$ & $-3.198$ & $\mathbf{-3.815}$ & $-3.202$ & $-3.814$ \\
wine world cost & $0.480$ & $0.453$ & $0.460$ & $0.438$ & $0.486$ & $0.343$ & $0.486$ & $\mathbf{0.343}$ & $0.486$ & $0.343$ \\
\midrule
mean & $-0.010$ & $-0.157$ & $-0.144$ & $-0.227$ & $-0.101$ & $-0.297$ & $-0.101$ & $-0.297$ & $-0.101$ & $-0.297$ \\
median & $0.171$ & $-0.110$ & $-0.012$ & $-0.139$ & $0.082$ & $-0.169$ & $0.084$ & $-0.169$ & $0.082$ & $-0.169$ \\
 
\bottomrule
\end{tabular}}
\end{table}

\begin{table}[!htbp]
\centering\scriptsize\setlength{\tabcolsep}{3pt}
\caption{BeyondArena, official splits: joint NLL per query on each dataset (standardized labels, lower is better), in
blocks of at most 1K queries, for the variants of EpICL, their copula versions and Kumo \mbox{Tabular-L}. Kumo
\mbox{Tabular-L} predicts each query on its own: its joint NLL is its marginal NLL. Best of each row in bold.
$^\dagger$: discrete labels.}
\label{tab:per-dataset-joint}
\resizebox{\textwidth}{!}{%
\begin{tabular}{@{}lcccccccccc@{}}
\toprule
dataset & EpICL (1) & EpICL (16) & EpICL-Lat (1) & EpICL-Lat (16) & KumoL-Epi (1) & KumoL-Epi (16) & KumoL-Epi-Lat (1)
& KumoL-Epi-Lat (16) & Kumo L (1) & Kumo L (16) \\
\midrule
5g energy consumption & $-0.311$ & $-0.344$ & $-0.334$ & $\mathbf{-0.375}$ & $-0.068$ & $-0.307$ & $-0.059$ & $-0.309$ & $0.096$ & $-0.110$ \\
airfoil self noise & $-1.127$ & $\mathbf{-1.133}$ & $-1.114$ & $-1.126$ & $-0.812$ & $-1.032$ & $-0.813$ & $-1.027$ & $-0.716$ & $-0.943$ \\
allstate claims severity & $0.979$ & $\mathbf{0.975}$ & $0.982$ & $0.977$ & $1.044$ & $1.009$ & $1.044$ & $1.009$ & $1.044$ & $1.009$ \\
blood tests drink prediction$^\dagger$ & $0.720$ & $0.662$ & $0.614$ & $0.603$ & $0.176$ & $0.002$ & $0.167$ & $\mathbf{-0.002}$ & $0.181$ & $0.007$ \\
body density prediction & $0.818$ & $0.815$ & $0.821$ & $\mathbf{0.813}$ & $0.928$ & $0.866$ & $0.930$ & $0.868$ & $0.942$ & $0.880$ \\
california house prices 2020 & $-0.865$ & $\mathbf{-0.875}$ & $-0.854$ & $-0.863$ & $-0.635$ & $-0.773$ & $-0.636$ & $-0.773$ & $-0.632$ & $-0.771$ \\
cirrhosis patient survival prediction & $\mathbf{1.086}$ & $1.089$ & $1.093$ & $1.090$ & $1.219$ & $1.157$ & $1.213$ & $1.149$ & $1.244$ & $1.172$ \\
coffee rating prediction$^\dagger$ & $-0.010$ & $-0.171$ & $-0.076$ & $-0.218$ & $-1.008$ & $-1.750$ & $-1.024$ & $\mathbf{-1.758}$ & $-1.004$ & $-1.738$ \\
concrete compressive strength & $-0.801$ & $-0.829$ & $-0.887$ & $-0.921$ & $-0.811$ & $-0.974$ & $-0.811$ & $\mathbf{-0.990}$ & $-0.746$ & $-0.904$ \\
diamonds & $-1.530$ & $\mathbf{-1.535}$ & $-1.512$ & $-1.530$ & $-1.288$ & $-1.524$ & $-1.287$ & $-1.524$ & $-1.286$ & $-1.523$ \\
early learning predictors & $1.206$ & $\mathbf{1.201}$ & $1.207$ & $1.203$ & $1.255$ & $1.210$ & $1.255$ & $1.209$ & $1.262$ & $1.217$ \\
fiat 500 & $-0.329$ & $-0.378$ & $-0.419$ & $-0.498$ & $-0.450$ & $\mathbf{-0.663}$ & $-0.447$ & $-0.663$ & $-0.439$ & $-0.648$ \\
food delivery time$^\dagger$ & $1.010$ & $\mathbf{1.004}$ & $1.019$ & $1.011$ & $1.051$ & $1.005$ & $1.051$ & $1.005$ & $1.051$ & $1.005$ \\
forest fires$^\dagger$ & $-0.208$ & $-0.245$ & $-0.415$ & $-0.495$ & $-0.812$ & $-0.949$ & $-0.808$ & $\mathbf{-1.053}$ & $-0.789$ & $-0.913$ \\
garments worker productivity & $-1.735$ & $-1.687$ & $-1.837$ & $\mathbf{-1.894}$ & $-1.498$ & $-1.851$ & $-1.486$ & $-1.842$ & $-1.428$ & $-1.807$ \\
healthcare insurance expenses & $-2.873$ & $-2.938$ & $-3.275$ & $-3.340$ & $-3.159$ & $\mathbf{-3.722}$ & $-3.161$ & $-3.722$ & $-3.106$ & $-3.676$ \\
houses & $-0.048$ & $\mathbf{-0.059}$ & $-0.032$ & $-0.046$ & $0.122$ & $0.015$ & $0.121$ & $0.016$ & $0.123$ & $0.016$ \\
immoscout german house prices & $0.341$ & $0.331$ & $0.342$ & $\mathbf{0.324}$ & $0.436$ & $0.364$ & $0.436$ & $0.364$ & $0.437$ & $0.366$ \\
mercedes benz greener manufacturing & $\mathbf{0.440}$ & $0.443$ & $0.443$ & $0.445$ & $0.595$ & $0.536$ & $0.595$ & $0.536$ & $0.595$ & $0.536$ \\
miami housing & $-0.401$ & $\mathbf{-0.407}$ & $-0.387$ & $-0.395$ & $-0.208$ & $-0.314$ & $-0.208$ & $-0.314$ & $-0.207$ & $-0.313$ \\
mutual funds india & $-0.459$ & $-0.456$ & $-0.478$ & $\mathbf{-0.486}$ & $-0.242$ & $-0.393$ & $-0.240$ & $-0.391$ & $-0.221$ & $-0.367$ \\
obesity estimation & $4.579$ & $1.348$ & $1.487$ & $1.194$ & $1.204$ & $1.142$ & $1.226$ & $1.147$ & $1.194$ & $\mathbf{1.137}$ \\
physiochemical protein & $0.922$ & $-0.388$ & $-0.206$ & $\mathbf{-0.452}$ & $-0.245$ & $-0.418$ & $-0.246$ & $-0.418$ & $-0.243$ & $-0.416$ \\
qsar aquatic toxicity & $0.738$ & $\mathbf{0.738}$ & $0.743$ & $0.740$ & $0.852$ & $0.792$ & $0.852$ & $0.790$ & $0.864$ & $0.805$ \\
qsar fish toxicity & $0.687$ & $\mathbf{0.662}$ & $0.694$ & $0.670$ & $0.779$ & $0.703$ & $0.776$ & $0.703$ & $0.778$ & $0.704$ \\
qsar tid 11 & $-0.104$ & $-0.136$ & $-0.130$ & $-0.172$ & $-0.059$ & $-0.241$ & $-0.061$ & $\mathbf{-0.241}$ & $-0.046$ & $-0.227$ \\
rossmann store sales & $0.526$ & $\mathbf{0.214}$ & $0.359$ & $0.248$ & $0.648$ & $0.401$ & $0.651$ & $0.408$ & $0.689$ & $0.447$ \\
santander transaction value & $0.929$ & $0.914$ & $0.920$ & $0.904$ & $0.925$ & $\mathbf{0.854}$ & $0.925$ & $0.855$ & $0.926$ & $0.855$ \\
sat11 hand algo runtime$^\dagger$ & $-2.930$ & $-2.997$ & $-3.117$ & $\mathbf{-3.193}$ & $-2.600$ & $-2.910$ & $-2.521$ & $-2.839$ & $-2.279$ & $-2.540$ \\
sberbank housing market forecasting & $0.329$ & $0.171$ & $0.227$ & $\mathbf{0.153}$ & $0.544$ & $0.379$ & $0.531$ & $0.316$ & $0.591$ & $0.428$ \\
sf permit time & $1.061$ & $\mathbf{1.004}$ & $1.099$ & $1.007$ & $1.086$ & $1.027$ & $1.098$ & $1.026$ & $1.213$ & $1.154$ \\
student portuguese performance$^\dagger$ & $0.806$ & $0.766$ & $0.700$ & $0.673$ & $0.068$ & $-0.409$ & $0.072$ & $-0.408$ & $0.069$ & $\mathbf{-0.409}$ \\
superconductivity & $-1.063$ & $\mathbf{-1.085}$ & $-1.031$ & $-1.050$ & $-0.848$ & $-1.027$ & $-0.847$ & $-1.027$ & $-0.845$ & $-1.023$ \\
telemonitoring parkinsons biomedical voice measurements & $-0.319$ & $-0.776$ & $-0.306$ & $\mathbf{-0.781}$ & $-0.188$ & $-0.576$ & $-0.011$ & $-0.569$ & $1.421$ & $1.413$ \\
video game fps prediction & $-3.005$ & $-3.082$ & $-3.150$ & $\mathbf{-3.208}$ & $-2.419$ & $-3.089$ & $-2.375$ & $-3.018$ & $-1.641$ & $-2.280$ \\
video transcoding time prediction & $-0.691$ & $-0.724$ & $-0.764$ & $\mathbf{-0.791}$ & $-0.451$ & $-0.606$ & $-0.502$ & $-0.661$ & $-0.199$ & $-0.347$ \\
wine quality$^\dagger$ & $-2.436$ & $-2.924$ & $-2.631$ & $-3.120$ & $-3.207$ & $-3.825$ & $-3.180$ & $\mathbf{-3.829}$ & $-3.202$ & $-3.814$ \\
wine world cost & $0.474$ & $0.458$ & $0.454$ & $0.437$ & $0.481$ & $0.338$ & $0.481$ & $\mathbf{0.337}$ & $0.486$ & $0.343$ \\
\midrule
mean & $-0.095$ & $-0.273$ & $-0.257$ & $-0.328$ & $-0.200$ & $-0.409$ & $-0.192$ & $-0.412$ & $-0.101$ & $-0.297$ \\
median & $-0.029$ & $-0.154$ & $-0.103$ & $-0.195$ & $-0.064$ & $-0.311$ & $-0.035$ & $-0.311$ & $0.082$ & $-0.169$ \\
 
\bottomrule
\end{tabular}}
\end{table}

\section{Compute cost}\label{app:cost}

Table~\ref{tab:cost} gives the wall time of every model on BeyondArena, everything included: fitting on the context,
prediction and metrics, with the GPU synchronized. Every GPU run used one NVIDIA Quadro RTX 8000 (48\,GB) except for the latent versions which used a H100. The GP and the deep ensemble ran on 16 cores of an Intel Xeon (Broadwell) node.

\paragraph{The dependence costs little with small contexts.} At $n=100$, every model takes a few seconds per context or
less, mostly fixed costs, except the 16-view EpICL (16) and
KumoL-Epi-Lat (16) (9 and 18\,s). KumoL-Epi (16) adds a third to the time of Kumo \mbox{Tabular-L} (16).

\paragraph{It grows with the context.} With the whole training folds, KumoL-Epi (16) takes 7.6 hours, 1.9 times the
4.1 hours of Kumo \mbox{Tabular-L} (16) alone, both calling Kumo \mbox{Tabular-L} once per fold (1.5 to 1.7 times per
dataset, median by context size). The dependence thus adds 3.5 hours, nearly half of the time of KumoL-Epi (16): each of
the 16 members conditions a Student-$t$ process exactly on the context, at a cost cubic in its size, in float64. The
RTX 8000 computes in float64 at 1/32 of its float32 rate, so a GPU with fast float64 arithmetic should narrow the gap.
We have not measured it. With one estimator, KumoL-Epi takes 1.2 hours, against 0.9 for Kumo \mbox{Tabular-L} (1)
alone, about a third more.

\begin{table}[!htbp]
\centering\footnotesize\setlength{\tabcolsep}{5pt}
\caption{Compute cost on BeyondArena: total wall time over the 38 tasks of the official splits, and median time per
random context of $n=100$ and $n=1$K rows. \costnote}
\label{tab:cost}
\begin{tabular}{@{}llccc@{}}
\toprule
model & hardware & official splits (h) & $n=100$ (s per context) & $n=1$K (s per context) \\
\midrule
KumoL-Epi (16) & RTX 8000 & 7.6 & 5.7 & 13.4 \\
Kumo L (16) & RTX 8000 & 4.1 & 4.4 & 8.9 \\
KumoL-Epi (1) & RTX 8000 & 1.2 & 3.5 & 3.9 \\
Kumo L (1) & RTX 8000 & 0.9 & 3.4 & 3.5 \\
KumoS-Epi (8) & RTX 8000 & 2.5 & 4.3 & 5.0 \\
Kumo S (8) & RTX 8000 & 1.1 & 3.8 & 4.0 \\
Kumo S (1) & RTX 8000 & 1.0 & 3.5 & 3.6 \\
TabICLv2 (32) & RTX 8000 & 2.1 & 3.8 & 5.0 \\
TabICLv2 (1) & RTX 8000 & 0.9 & 3.4 & 3.4 \\
TabICLv2-Epi (8) & RTX 8000 & 2.3 & 3.8 & 4.4 \\
TabPFN-3 (8) & RTX 8000 & 0.5 & 1.7 & 2.1 \\
TabPFN-3 (1) & RTX 8000 & 0.2 & 1.5 & 1.6 \\
TabPFN-3-Epi (8) & RTX 8000 & 1.7 & 1.7 & 2.4 \\
EpICL (1) & RTX 8000 & 1.3 & 0.6 & 0.8 \\
EpICL (16) & RTX 8000 & 17.8 & 9.2 & 12.7 \\
EpICL-S (8) & RTX 8000 & 4.3 & 4.4 & 4.9 \\
EpICL-Lat (1) & H100 & 2.0 & 2.9 & 3.0 \\
KumoL-Epi-Lat (1) & H100 & 2.0 & 2.9 & 3.0 \\
KumoL-Epi-Lat (16) & H100 & 21.3 & 18.1 & 20.4 \\
Kumo L (16) + GP copula & RTX 8000 & 4.4 & 5.9 & 17.3 \\
Kumo L (1) + GP copula & RTX 8000 & 1.9 & 4.2 & 10.1 \\
\midrule
GP & CPU, 16 cores & 1.6 & 0.8 & 13.4 \\
Deep ens. & CPU, 16 cores & 0.2 & 1.2 & 1.5 \\
 
\bottomrule
\end{tabular}
\end{table}

\subsection{Compute time of the applications}\label{app:time}

Tables~\ref{tab:time-al} to~\ref{tab:time-other} give the wall time of every model in the applications of
\S\ref{sec:apps}, read from the logs of the runs behind the results. The out-of-distribution queries are left out, as
their scores ran together and cannot be timed apart. Each time is a median over datasets, and over seeds
or label draws, and covers everything a model does in the experiment: conditioning on the context or fitting to it,
prediction, draws and metrics. The hardware differs between experiments, and sometimes within one, so each dataset gives
it. Times of a few seconds mostly measure costs that every model shares, such as loading the data and scoring.

\paragraph{The joint law of KumoL-Epi costs seconds, its costly alternative minutes to hours.} KumoL-Epi (1) takes from
a few seconds to two minutes per context or run, of the same order as the TFMs that only give marginal laws. The joint
law it replaces, a TFM that conditions on its own draws, takes about ten minutes on 8 CPU threads to pick the batches at
the small budget of active learning, where IVR takes a few seconds on a GPU. On the same 8 CPU threads, an earlier run
of IVR, with a previous version of our head, took under a minute (49 against 589 seconds of acquisition per run).
In the decisions, Kumo \mbox{Tabular-L} sampling its own draws takes 12 to 220 times as long as KumoL-Epi (1) per
context, on the same GPU, and on 20 pairs of inputs instead of 100. For aggregates, it takes 170 times as long as EpICL (1) at $n=30$
and 100, and 460 times at $n=1$K. For the credible intervals, TabMGP takes 53 times as long as KumoL-Epi (16) with 100
context rows, and 130 times with 1K.

\begin{table}[!htbp]
\centering\footnotesize
\caption{Batch active learning: time of the acquisition alone in one run of each rule, in seconds, median over datasets
and seeds. It is the run time minus that of random acquisition on the same dataset and seed, whose run is only the
scoring of its labels by Kumo \mbox{Tabular-L} after each batch. A run covers the whole budget: 10 batches at the small
budget and 16 at the large one. At the large budget, every rule ran on one GPU (an RTX 6000 or an RTX 8000). At the
small budget, the rules ran on 8 CPU threads, except IVR under EpICL (1) and EpICL-Lat (1), which ran on one such GPU: their floor is
the stochastic MaxVar of Kumo \mbox{Tabular-L} run there, whose one pass per batch also scores, so their time is slightly
underestimated. At the small budget, differences below 5 seconds are within the noise of the CPU types. The multilayer perceptron of LCMD is counted, as
its selection needs it. Dashes: rules not run at that budget. $^\dagger$Light version, first 3 batches only.}
\label{tab:time-al}
\begin{tabular}{@{}lcc@{}}
\toprule
rule & 20 to 120 labels & 256 to 4,352 labels \\
\midrule
EpICL (1), IVR & $<5$ & 98 \\
EpICL-Lat (1), IVR & $<5$ & -- \\
EpICL (1), LCMD & -- & 110 \\
EpICL (1), top-$b$ IVR & -- & 88 \\
EpICL (1), BatchBALD & -- & 89 \\
EpICL (1), top-$b$ BALD & -- & 88 \\
\midrule
Kumo L (1), AR joint & 589 & 607$^\dagger$ \\
TabPFN-3 (1), AR joint & 191 & -- \\
TabICLv2 (1), AR joint & 85 & -- \\
GP, IVR & 6.6 & 417 \\
MLP, LCMD & 9.6 & 82 \\
Kumo L (16), MaxVar & 312 & -- \\
Kumo L (1), MaxVar & 8.3 & 36 \\
TabPFN-3 (8), MaxVar & 48 & 123 \\
TabICLv2 (1), MaxVar & $<5$ & 14 \\
TabICLv2 (32), MaxVar & 89 & -- \\
k-center & $<5$ & 0.9 \\
RF committee & $<5$ & 5.3 \\
deep-ens. committee & $<5$ & 13 \\
 
\bottomrule
\end{tabular}
\end{table}

\begin{table}[!htbp]
\centering\footnotesize
\caption{Decisions on a total of outcomes: wall time per context, one dataset, seed and context size $n$, in seconds,
median over datasets and seeds, for 100 pairs of test inputs and 2,000 joint draws of the outcomes. Kumo L (1), the
marginals of KumoL-Epi (1), comes from the same pass and is not timed apart. CPU: 8 threads. $^\dagger$On 20 pairs
of inputs per context.}
\label{tab:time-dec}
\begin{tabular}{@{}lcccc@{}}
\toprule
model & $n=30$ & $n=100$ & $n=1$K & hardware \\
\midrule
KumoL-Epi (1) & 7.8 & 7.7 & 7.8 & RTX 8000 \\
EpICL (1) & 3.2 & 3.2 & 3.4 & RTX 8000 \\
EpICL-Lat (1) & 10 & 10 & 12 & RTX 8000 or 6000 \\
\midrule
Kumo L (1) + GP copula & 7.6 & 9.3 & 48 & CPU \\
Kumo L (16) + GP copula & 4.1 & 4.1 & 11 & RTX 8000 \\
Kumo L (16), AR draws$^\dagger$ & 93 & 186 & 1{,}710 & RTX 8000 \\
TabICLv2 (1), AR draws$^\dagger$ & 23 & 46 & 433 & RTX 8000 \\
Kumo L (16) & 2.0 & 2.0 & 3.5 & RTX 8000 \\
Kumo S (8) & 1.2 & 1.2 & 1.4 & RTX 8000 \\
TabPFN-3 (8) & 2.2 & 2.2 & 2.6 & RTX 8000 \\
TabICLv2 (32) & 1.2 & 1.2 & 2.1 & RTX 8000 \\
TabICLv2 (1) & 2.1 & 2.2 & 3.5 & CPU \\
GP & 1.6 & 1.8 & 23 & CPU \\
deep ensemble & 1.8 & 1.9 & 2.6 & CPU \\
 
\bottomrule
\end{tabular}
\end{table}

\begin{table}[!htbp]
\centering\footnotesize
\caption{Uncertainty quantification for aggregates of outcomes: wall time per dataset, in seconds, median over datasets, on one RTX 8000 GPU (EpICL-Lat (1) at $n=30$ and 100: one RTX 6000). A dataset is
5 contexts of $n=30$ and 5 of $n=100$ rows (left), or 5 contexts of $n=1$K rows (right), with all the groups of each
context. The marginals of EpICL (1) made independent reuse its draws and take no time of their own. Below about
20 seconds, the times mostly measure costs that all models share. $^\dagger$On 21 of the 24 datasets, before the run
reached its time limit, and left out of the results.}
\label{tab:time-agg}
\begin{tabular}{@{}lcc@{}}
\toprule
model & $n=30$ and 100 & $n=1$K \\
\midrule
EpICL (1) & 7.0 & 11 \\
EpICL-Lat (1) & 9.0 & 29 \\
\midrule
Kumo L (16) + GP copula & 23 & 59 \\
TabICLv2, AR draws & 272 & 1{,}308 \\
Kumo L (1), AR draws & 1{,}198 & 5{,}107$^\dagger$ \\
Kumo L (16) & 46 & 82 \\
TabPFN-3 (8) & 16 & 17 \\
TabICLv2 (32) & 36 & 68 \\
GP & 10 & 36 \\
deep ensemble & 10 & 12 \\
 
\bottomrule
\end{tabular}
\end{table}

\begin{table}[!htbp]
\centering\footnotesize
\caption{Bayes risk and credible intervals: wall time per context, one dataset and label draw, in seconds, median over
datasets. In the Bayes risk, the models of one row ran in one process and are timed together. The time of KumoL-Epi (16)
also covers its Bayes risk, computed in the same pass. TabMGP ran at $n=20$, 100 and 1K only. CPU: 4 threads per dataset,
8 datasets at a time on one node. At $n=10$K, KumoL-Epi-Lat (1) and EpICL-Lat (1) keep 8 of their 32 draws to fit in memory, which shortens their time.}
\label{tab:time-other}
\begin{tabular}{@{}lcccc@{}}
\toprule
 & $n=100$ & $n=1$K & $n=10$K & hardware \\
\midrule
\multicolumn{5}{@{}l}{\emph{Bayes risk, per context (models in one row ran together)}} \\
\quad KumoL-Epi (16) & 51 & 57 & 193 & RTX 8000 \\
\quad EpICL (16) & 6.2 & 10 & 105 & RTX 8000 \\
\quad KumoL-Epi-Lat (1) & 24 & 24 & 10 & H100 \\
\quad KumoL-Epi (1), with EpICL (1) & 19 & 21 & 39 & RTX 8000 \\
\quad GP copula & 2.8 & 8.6 & 40 & RTX 8000 \\
\quad KumoL-Epi (1), EpICL (1), TabICLv2 (1), Kumo S (1) & 6.9 & 7.8 & 26 & RTX 8000 \\
\quad nearest neighbor, GP noise, trees & 1.4 & 132 & 136 & CPU \\
\quad deep ensemble, CatBoost VE, NGBoost & 5.9 & 20 & 176 & CPU \\
\multicolumn{5}{@{}l}{\emph{Credible intervals, per context}} \\
\quad EpICL (16) & 4.4 & 10 & 103 & RTX 8000 \\
\quad KumoL-Epi (16) & 34 & 56 & 189 & RTX 8000 \\
\quad EpICL-Lat (1) & 1.5 & 2.0 & 2.6 & H100 \\
\quad GP & 0.5 & 24 & 153 & CPU \\
\quad deep ensemble & 0.6 & 1.3 & 5.1 & CPU \\
\quad NGBoost & 5.1 & 20 & 179 & CPU \\
\quad CatBoost VE & 1.2 & 1.2 & 2.6 & CPU \\
\quad copula MP, Kumo L (1) & 3.1 & 4.8 & 4.9 & RTX 8000 \\
\quad TabMGP, Kumo L (1) & 1{,}838 & 7{,}297 & -- & RTX 8000 \\
 
\bottomrule
\end{tabular}
\end{table}

\clearpage

\section{Datasets of each experiment}\label{app:tables}

BeyondArena has 44 regression tasks, of which we use 38 (\S\ref{sec:bench}), and its semi-synthetic version 36
(\S\ref{sec:apps}). Table~\ref{tab:tables} gives the datasets of each experiment and why it leaves out the others.
Apart from the first three rows, a dataset is left out mostly for one of two reasons: it has too few rows for the protocol,
which needs a context, test rows and, for active learning, a pool; or it has more than 100 features, where some of the
models would see a PCA of the inputs (batch active learning keeps these datasets).

\begin{table}[!htbp]
\centering\small
\caption{The datasets of each experiment, and why the others are left out; $n$ is the context size.}
\label{tab:tables}
\begin{tabular}{@{}>{\raggedright\arraybackslash}p{3.5cm}>{\raggedright\arraybackslash}p{1.8cm}%
>{\raggedright\arraybackslash}p{2.6cm}>{\raggedright\arraybackslash}p{7.3cm}@{}}
\toprule
Experiment & Labels & Datasets & Left out, and why \\
\midrule
Benchmark, official splits (\S\ref{sec:bench}) & real & 38 of 44 & The 6 tasks whose data files exceed 100\,MB. The
11 datasets with more than 20K rows are cut to a random subset of 20K rows, the same for every model. \\
\addlinespace
Benchmark, random contexts (\S\ref{sec:bench}) & real & 38 at $n=100$, 25 at $n=1$K & At $n=1$K, the 13 datasets with
fewer than 1.3K rows, too few for the context and its queries. \\
\addlinespace
Semi-synthetic BeyondArena (\S\ref{sec:apps}) & semi-synthetic & 36 & sat11, whose labels are solver runtimes capped at
the 5,000-second time limit of the competition (60\% of them at the cap), and forest fires, with 48\% of zeros: no
continuous law describes their labels. \\
\addlinespace
Batch active learning, 20 to 120 labels (\S\ref{sec:app-al}) & real & 31 &
The 7 datasets with fewer than 620 rows, too few for 20 initial labels, a pool of 300 rows and 300 test rows. On the 7
datasets with more than 100 features, the TFMs and the deep ensemble see the raw inputs and the other models a PCA to 100 components. \\
\addlinespace
Batch active learning, 256 to 4,352 labels (\S\ref{sec:app-al}) & real & 16 & Of the 31 datasets above, the 15 with
fewer than 10K rows, where the 4,352 labels would take most or all of the pool left by a test set of 20\% of the
rows. Three of the 16 have more than 100 features, handled as above. \\
\addlinespace
Decisions on a total of outcomes (Appendix~\ref{app:dec}) & semi-synthetic & 36, 25 at $n=1$K & At $n=1$K, the 11
datasets with fewer than 1.2K rows, too few for the context and 200 test inputs. \\
\addlinespace
Uncertainty quantification for aggregates of outcomes (\S\ref{sec:app-agg}) & real & 38 for groups of 10 and 30 rows, 36 for groups of 100, 24 at
$n=1$K & Groups of 100 rows: the 2 datasets with fewer than 300 rows, whose test block, a third of the rows, holds fewer
than 100. At $n=1$K: the 14 datasets with fewer than 1.5K rows, too few for the context and a test block of a third of
the rows. \\
\addlinespace
Bayes risk (\S\ref{sec:app-bayes}) & semi-synthetic & 36, 23 at $n=1$K, 15 at $n=10$K & Larger contexts only where
they fit with the test rows, $\min(1\text{K},\text{rows}/3)$: at $n=1$K, the 13 datasets with fewer than 1.5K rows; at
$n=10$K, the 21 with fewer than 11K rows. \\
\addlinespace
Out-of-distribution queries (\S\ref{sec:app-ood}) & real & 35 shifts: 28 of BeyondArena, 7 natural; 23 at $n=1$K & The
4 time or group tasks with more than 100 features, so that every score sees the raw inputs, without a PCA. Six iid
datasets with no shift: cirrhosis (161 rows, too few), santander,
qsar\_tid\_11 and allstate (more than 100 features, as above), wine quality and superconductivity, whose data already
give two of the natural shifts. At $n=1$K, the 12 shifts with too few in-distribution rows for the context and 50 held-out
rows. \\
\addlinespace
Credible intervals for functionals (\S\ref{sec:app-func}) & semi-synthetic & 30, 12 at $n=10$K & The 6 datasets with
more than 100 features, which EpICL sees through a PCA, so that it cannot target $\mathbb E[Y\mid x]$ itself; at
$n=10$K, the 18 datasets with fewer than 11K rows. \\
\bottomrule
\end{tabular}
\end{table}

\clearpage
\section{Experiments}
\subsection{Baselines of each experiment}\label{app:baselines}

This appendix gives the baselines of every experiment and how each is implemented. The models that several
experiments share are described once (\S\ref{app:base-shared}). Each experiment then lists its baselines and what
changes for it (\S\ref{app:base-bench} to~\ref{app:base-func}). Within an experiment, every model sees the same
contexts, test rows and labels.

\subsubsection{Models shared by several experiments}\label{app:base-shared}

\paragraph{Inputs and labels.} Unless an experiment states otherwise, each dataset is prepared once for all the models.
Categorical columns become integer codes, missing values take the median of their column, constant columns are
dropped, and every column is standardized with the mean and standard deviation of the whole dataset. Where a model sees a
PCA, it is a PCA to 100 components fitted on the inputs of all the rows, each component rescaled to unit variance.
Labels are standardized with the mean and standard deviation of the context, and predictions are mapped back.

\paragraph{Tabular foundation models.} The number of estimators is in parentheses, as in the main text.
\begin{itemize}
  \item Kumo \mbox{Tabular-L} and Kumo \mbox{Tabular-S} \citep{qu2026kumo}: the released weights, run with the code of their authors
        in 32-bit precision, every column passed as numerical.
  \item TabICLv2 \citep{qu2026tabiclv2}: the released regression checkpoint, through its scikit-learn wrapper. 
  \item TabPFN-3 \citep{grinsztajn2026tabpfn3}: version 9.2.0 of the package of its authors, with its v3 regression weights, in 32-bit precision and
        without its limits on the size of the data. Its default is 8 estimators on every dataset. 
\end{itemize}
A model that outputs quantiles gets the density of a quantile function linear between its 999 levels, with
exponential tails fitted to its 20 outermost quantiles, as in the code of TabICLv2. Where an experiment needs draws of
a marginal law, they are independent across queries: the quantile function, linear between the levels, at independent
uniform levels clipped to $[0.001,0.999]$.

\paragraph{Gaussian process.} Our implementation, in 64-bit precision: a zero mean on the standardized labels, a
Mat\'ern-5/2 kernel with one length scale per input and a signal variance, and Gaussian noise of constant variance
\citep{rasmussen2006gaussian}. The hyperparameters maximize the marginal likelihood of the context, by a quasi-Newton
method, L-BFGS \citep{liu1989limited}, from three starting points, of which the best is kept. Above 2K context rows, they are fitted on 2K random rows, and the
posterior then conditions on the whole context. The joint predictive law of a block of queries is Gaussian, with the
posterior covariance of the function plus the noise variance on the diagonal. The epistemic variance is the posterior
variance of the function, and the aleatoric variance the noise variance.

\paragraph{Deep ensemble.} Five multilayer perceptrons with two hidden layers of 128 ReLU units, each of which outputs
a mean and a variance \citep{lakshminarayanan2017simple}, without the adversarial term of the original. Each is trained
by Gaussian NLL with AdamW (learning rate $10^{-3}$, weight decay $10^{-4}$, batches of at most 256 rows) on its own
random 80\% of the context, and keeps the weights of its best epoch on the other 20\%, with early stopping. The mean is
the average of the means of the members, the epistemic variance the variance of these means, and the aleatoric
variance the average of their variances. A joint draw picks one member at random, then draws independent Gaussian
labels from it: the queries depend on each other only through the choice of the member.

\paragraph{NGBoost and CatBoost virtual ensembles.} (Bayes risk and credible intervals only).
\begin{itemize}
  \item NGBoost \citep{duan2020ngboost}: an ensemble of 5 NGBoost models with a Gaussian law, trees of depth 3 and a
        learning rate of 0.01, the defaults of its version 0.6.0. Each has up to 2K boosting stages and stops early,
        after 50 stages without gain on its own random 20\% of the context. The variances are read as for the deep
        ensemble.
  \item CatBoost virtual ensembles \citep{malinin2021uncertainty}: one CatBoost model (\citealp{prokhorenkova2018catboost}, version 1.2.8) with the
        RMSEWithUncertainty loss and posterior sampling, trained on 80\% of the context with early stopping after 50
        rounds on the other 20\%, its other settings at their defaults. Its 10 virtual members share the first half of
        its trees. The epistemic variance is the variance of their means, and the aleatoric variance the average of
        their variances.
\end{itemize}

\paragraph{GP copula.} The marginals of Kumo \mbox{Tabular-L}, with 16 or 1 estimators, tied by the Gaussian copula whose
correlation matrix is that of the joint predictive covariance of the GP above, fitted on the context, noise included.
It tests whether the dependence of EpICL beats a classical one fitted on the context, at the same marginals.

\subsubsection{Benchmark}\label{app:base-bench}

The baselines of \S\ref{sec:bench} are the four TFMs, the GP, the deep ensemble and the GP copula. The random contexts
and their test rows are drawn from a fixed random subset of at most 6K rows of each dataset. The TFMs see all the
prepared columns, of which Kumo Tabular and TabPFN-3 keep at most 500 per estimator, and the joint NLL of a block is the
sum of their marginal NLLs. Only the GP sees a PCA, on the 7 datasets with more than 100 features, and the deep ensemble sees their raw columns. The joint
NLL of the GP is that of its Gaussian predictive law of the block, and that of the deep ensemble the NLL of its mixture
over members. The GP of the GP copula is fitted on its own, on all the prepared columns, without the PCA. On the
official splits, TabPFN-3 and TabICLv2 predict a whole test fold in one call, which is then cut into blocks.
EpICL-S is EpICL trained on the trunk of Kumo \mbox{Tabular-S}, and KumoS-Epi (8) ties the marginals of Kumo
\mbox{Tabular-S} (8) by its copula. TabICLv2 (8), the marginals of TabICLv2-Epi (8), is TabICLv2 with 8 estimators.
KumoL-Epi (1), copula on 8 views, keeps the marginals of Kumo \mbox{Tabular-L} (1) and averages the copulas of EpICL on
8 views.

\subsubsection{Batch active learning}\label{app:base-al}

Every rule of \S\ref{sec:app-al} has its labels scored by Kumo \mbox{Tabular-L} with one estimator, refitted in context after
each batch, on the prepared inputs. The rules that are not TFMs ($k$-center, the GP, the forest,
and LCMD at the small budget) see a PCA on the datasets with more than 100 features. The deep ensemble sees all the prepared columns, as the TFMs do. Unless stated otherwise, a rule picks
from the whole pool.
\begin{itemize}
  \item Random: $b$ rows drawn uniformly from the pool.
  \item MaxVar (uncertainty sampling): the $b$ pool rows of largest predictive variance, computed once per batch. It is
        the variance of the 999 quantiles for Kumo \mbox{Tabular-L} and TabICLv2, and that of the predictive law for TabPFN-3.
        Kumo \mbox{Tabular-L} (16) and TabICLv2 (32) run at the small budget only.
  \item Stochastic MaxVar \citep{kirsch2023stochastic}: the $b$ pool rows drawn without
        replacement, with probabilities proportional to the variance of Kumo \mbox{Tabular-L} (1). This is their power
        acquisition, which draws each row with a probability proportional to its score raised to a power $\beta$, from
        random acquisition at $\beta=0$ to the $b$ largest scores as $\beta\to\infty$. We use $\beta=1$. The $b$ rows
        are drawn at once: each pool row gets the log of its score plus an independent standard Gumbel noise, and the
        $b$ largest are kept. This is the same as drawing the rows one after another, each with a probability
        proportional to its score among the rows left.
  \item Committees: the $b$ pool rows on which the members disagree most, measured by the variance of their
        predictions. The forest is that of scikit-learn \citep{pedregosa2011scikit} at its defaults (100 trees, unlimited depth, bootstrap), and
        its members are its trees. The deep ensemble is that of \S\ref{app:base-shared}, and its members' means are
        compared.
  \item $k$-center \citep{sener2018active}: greedy farthest-first traversal in the input space. Each pick is the pool
        row farthest, in Euclidean distance, from the labeled rows and the rows already picked.
  \item LCMD \citep{holzmuller2023framework}: the code of its authors (bmdal\_reg 3.0.2), with their multilayer
        perceptron (two hidden layers of 512 SiLU units, in their parametrization, 256 epochs, batches of 256, learning
        rate 0.15), refitted from scratch after every batch, and their LCMD selection on the gradient kernel of the
        network, sketched by 512 random projections, with the labeled rows as the training set. At the small budget,
        the network stops early on a tenth of the labeled rows, and its inputs are standardized over the labeled and
        pool rows and squashed by $x\mapsto5\tanh(x/5)$. At the large budget, it stops early on 1,024 further labeled
        rows, set aside from the pool and not counted in the budget, as in their benchmark. Its inputs then follow their
        preprocessing: median imputation, one-hot codes of the categorical columns up to 300 columns, standardization
        and the same squashing, with the labels standardized over the whole dataset.
  \item IVR under a GP: the GP of \S\ref{app:base-shared}, refitted on the labeled rows after every batch, and the
        greedy IVR of Appendix~\ref{app:al} on its posterior covariance of the function and its noise.
  \item IVR under an AR joint, with Kumo \mbox{Tabular-L}, TabPFN-3 or TabICLv2, each with one estimator. The covariance is
        the one the TFM implies when one more labeled row enters its context. For a candidate $c$ of predictive mean
        $\mu_c$ and standard deviation $\sigma_c$, the TFM runs twice, with $(x_c,\mu_c+\sigma_c)$ and then
        $(x_c,\mu_c-\sigma_c)$ appended to the context, and $k(q,c)=\sigma_c\,[m_q(+)-m_q(-)]/2$, with $m_q(\pm)$ its
        predictive means at the other candidates and the test inputs. This central difference is exact for a Gaussian
        joint law. The block of the candidates is symmetrized and clipped to be positive semi-definite, the noise of
        $c$ is its predictive variance minus $k(c,c)$, and the greedy IVR picks the batch without running the TFM
        again. As each candidate costs two passes, the rule picks among 30 candidates at the small budget, the 15 of
        largest variance and 15 at random, with the first 100 test inputs as queries. The light version of the large
        budget (Kumo \mbox{Tabular-L} only, first 3 batches) picks among 512 candidates, 256 of each kind, with 256 test inputs
        as queries.
\end{itemize}
The six rules below use the covariance of EpICL (1), of function $K_f$ and noise $s^2$. At the large budget, they
and IVR, under EpICL (1) or under the GP, pick among 4,096 candidates drawn at random from the pool at each batch,
with a random generator of their own.
\begin{itemize}
  \item LCMD on our covariance: their LCMD selection with the kernel $DK_fD$, where $D^2=\operatorname{Var}y/(k_f+s^2)$
        rescales $K_f$ to the units of the labels, and the context enters as a single zero vector.
  \item Top-$b$ IVR: the $b$ candidates whose own label would most reduce the variance at their own input,
        $\big(k_f/(k_f+s^2)\big)^2\operatorname{Var}y$. Unlike IVR, it ignores the test inputs.
  \item BatchBALD \citep{kirsch2019batchbald}: the batch that greedily maximizes the information
        $\frac12\log\det(I+\Lambda_B^{-1}K_{f,BB})$ between its labels and the function.
  \item Top-$b$ BALD: the $b$ candidates of largest $\log(1+k_f/s^2)$.
  \item Stochastic top-$b$ IVR and PowerBALD \citep{kirsch2023stochastic}: the $b$ candidates drawn as for stochastic
        MaxVar, with probabilities proportional to the score of top-$b$ IVR, or, for PowerBALD, to the information
        $\frac12\log(1+k_f/s^2)$ between the label and the function. The Student-$t$ copula adds to this information a
        constant of at most 0.002 nats here.
\end{itemize}

\subsubsection{Decisions on a total of outcomes}\label{app:base-dec}

In the decisions of Appendix~\ref{app:dec}, every model sees the prepared
inputs, with a PCA on the 6 datasets with more than 100 features (the deep ensemble sees all their columns), makes 2K draws of the $\tau$ outcomes and orders the
$\alpha$-quantile of the totals of its draws.
\begin{itemize}
  \item Kumo \mbox{Tabular-L} (1) and (16), Kumo \mbox{Tabular-S} (8), TabPFN-3 (8) and TabICLv2 (32): independent draws of the
        outcomes from their marginals. Kumo \mbox{Tabular-L} (1) has exactly the marginals of KumoL-Epi (1).
  \item GP: the function at the two inputs is drawn from its posterior, and each outcome adds independent noise, as
        replicates would.
  \item Deep ensemble: one member per draw, each in turn, and independent Gaussian outcomes from it.
  \item GP copula, on the marginals of Kumo \mbox{Tabular-L} (1) or (16): the Gaussian copula of the predictive law of the
        outcomes under the GP, in which the outcomes at one input share its draw of the function there and differ by
        its noise.
  \item AR draws, on the first 20 pairs of inputs of each context: TabICLv2, by one pass of its checkpoint, and
        Kumo \mbox{Tabular-L}, each path through one of its 16 views in turn. Each of 64 paths per pair samples the first 10
        outcomes one at a time, in the order of the coins, and appends each draw to the context as a labeled row at
        its input. The other 90 outcomes are then drawn independently given these 10, 32 times per path, for 2,048
        draws per pair.
  \item Comonotone coupling, for the number of inputs only: the marginals of KumoL-Epi (1), with all the outcomes of a
        draw at one shared uniform level.
\end{itemize}

\subsubsection{Uncertainty quantification for aggregates of outcomes}\label{app:base-agg}

In \S\ref{sec:app-agg}, every model sees the prepared inputs of a fixed random subset of at most 6K rows of each dataset,
with a PCA on the 7 datasets with more than 100 features (the deep ensemble sees all their columns), and makes 1K joint draws of the test block, 500 for the AR
draws. The interval of a group sum is that of the group sums of these draws.
\begin{itemize}
  \item Kumo \mbox{Tabular-L} (16), TabPFN-3 (8) and TabICLv2 (32): independent draws of the queries.
  \item EpICL (1): its joint draws, from its own law. EpICL (1), independent: the same draws, each query shuffled independently across the
        draws.
  \item GP: draws of its Gaussian predictive law of the block, noise included.
  \item Deep ensemble: one member at random per draw, and independent Gaussian queries from it.
  \item GP copula, on the marginals of Kumo \mbox{Tabular-L} (16), as in \S\ref{app:base-shared}.
  \item AR draws of Kumo \mbox{Tabular-L} and TabICLv2, each by one pass of its network, without views. The test block is
        put in a random order and cut into 10 parts. Each path draws each part given the context and its own draws of
        the earlier parts, appended as labeled rows, and the queries of one part are independent given these. With
        1K context rows, those of Kumo \mbox{Tabular-L} take 1.4 hours per dataset on a GPU in the median, and up to 4.3, and
        are left out.
\end{itemize}

\subsubsection{Intervals for treatment effects on groups}\label{app:base-cate}

The baselines of \S\ref{sec:app-cate} are those of \citet{schulman2026unitlevel}, scored from the per-dataset coverages
and widths that they released. We reran their code on the same datasets and subsets, and it gives the same values,
up to the Monte-Carlo noise of the latent NP and the fitted temperature of CausalPFN, which is refitted (the same
mean coverage on every benchmark).
\begin{itemize}
  \item CausalPFN \citep{balazadeh2025causalpfn}: its released weights, run in context on all the units, its law of each
        unit read from its two output histograms, one per arm. Its interval for $\theta_S$ combines the units as if they
        were independent: one draw per unit from each histogram, differenced and averaged over $S$, and the central 95\%
        of the draws. At its default temperature of 1, or at the temperature that its own calibration fits on each
        dataset, as in \citet{schulman2026unitlevel}.
  \item CNP and latent-NP heads \citep{schulman2026unitlevel}: small networks on the last hidden states of the frozen
        CausalPFN at every unit under both arms. The CNP head pools them over the units and over $S$, and outputs a
        Gaussian law for $\theta_S$. The latent-NP head draws one latent for all the units, and given it a histogram law
        for the effect of each unit. Both are trained to predict $\theta_S$ on random subsets, for 250K steps on about 5M
        datasets from a causal prior, of synthetic and real covariates, 6 to 9 GPU-hours each by the report of their
        authors. We use their 3 released seeds of each, and average their coverages and widths on each dataset.
\end{itemize}

\subsubsection{Bayes risk}\label{app:base-bayes}

\S\ref{sec:app-bayes} runs on the 36 semi-synthetic datasets (23 with contexts of 1K rows, 15 with 10K), with 5 label
draws, nested contexts of 20 to 10K rows and 1K test rows, and compares $A(n)/R^*$ and $B(n)/R^*$ with the estimates
below. Every model sees the prepared inputs, with a PCA on the 6 datasets with more than 100 features, except the deep ensemble, which sees their raw columns.
\begin{itemize}
  \item Test MSE of Kumo \mbox{Tabular-L}, TabICLv2 and Kumo \mbox{Tabular-S}, each with one estimator (for TabICLv2, one pass of
        its checkpoint): the error of the mean of their predictive law on the test labels. For Kumo \mbox{Tabular-L}, this
        mean is that of KumoL-Epi (1).
  \item Learning curve: $\mathrm{MSE}(n)=a+b\,n^{-c}$, with $a,b\ge0$, fitted to the test MSE of Kumo \mbox{Tabular-L},
        averaged over the label draws, on the context sizes up to $n$. The fit is by non-negative least squares on
        relative residuals, with $c$ on a grid of 40 values from 0.05 to 2, and the estimate is $a$. It needs four
        context sizes, so it starts at $n=200$.
  \item Gradient-boosted trees: the mean squared out-of-fold residual of the histogram gradient boosting of
        scikit-learn (200 iterations, its other settings at their defaults), by 5-fold cross-validation on the
        context, from $n=50$.
  \item Nearest neighbor \citep{devroye2018nearest}: $\frac1{2n}\sum_i(y_i-y_{N(i)})^2$ over the context, with $N(i)$ the other context row
        nearest to row $i$ in Euclidean distance.
  \item Noise of a GP: the noise variance of a GP fitted with scikit-learn to at most 1K random context rows, with a
        constant times a Mat\'ern-5/2 kernel with one length scale per input plus white noise, by one run of L-BFGS-B,
        its variant with bounds on the hyperparameters \citep{byrd1995limited}.
  \item The deep ensemble, NGBoost and CatBoost virtual ensembles of \S\ref{app:base-shared}: their mean aleatoric
        variance on the test rows.
  \item GP copula: the split of KumoL-Epi (\S\ref{sec:split}) on the same marginals, those of Kumo \mbox{Tabular-L} (1),
        with $\rho_t$ the noise share of the predictive variance of the GP of \S\ref{app:base-shared}, fitted to the
        context, in place of that of EpICL, and the Gaussian copula of the GP, $\nu'=\infty$. $A(n)$ and $B(n)$ then
        follow as for KumoL-Epi (1).
\end{itemize}

\subsubsection{Out-of-distribution queries}\label{app:base-ood}

In \S\ref{sec:app-ood}, the out-of-distribution rows of each of the 35 shifts are real rows that share a characteristic
absent from the context: 7 natural shifts (from galaxies to quasars in SDSS, a held-out class of superconductors, an age
shift in NHANES, \dots), 5 time splits and 4 group splits of BeyondArena (new patients, hardware, videos or base
stations), 11 extrapolations along a feature, 7 held-out sub-populations whose identifying columns are dropped, and one
shift that $x$ cannot reveal (smokers in insurance costs). Each context has $n=100$ or 1K in-distribution rows (1K on 23
of the shifts), and one query block holds up to 150 held-out in-distribution rows and as many out-of-distribution ones, or all of
them when the shift has fewer, over 8
repetitions. The scores are $\se$, the total $\sigma_t$ of the same model, the totals of TabICLv2 and Kumo
\mbox{Tabular-S}, the epistemic parts of a GP and of a deep ensemble, and four detectors: the distance to the 5 nearest
context rows, the Mahalanobis distance, an isolation forest and the local outlier factor. The inputs are coded, imputed
and standardized with the in-distribution rows, and clipped at 8 standard deviations. No score sees a PCA.
\begin{itemize}
  \item $\sigma_t$ and $\sa$ of KumoL-Epi (1), by the quadrature of $\se$.
  \item Totals of TabICLv2, by one pass of its checkpoint, and of Kumo \mbox{Tabular-S} (1): the standard deviation of their
        999 quantiles.
  \item The epistemic standard deviation of the GP, its posterior standard deviation of the function, and that of the
        deep ensemble, the standard deviation of the means of its members (\S\ref{app:base-shared}).
  \item Four detectors fitted on the context inputs: the mean Euclidean distance to the 5 nearest context rows, the
        Mahalanobis distance to the mean of the context under its Ledoit--Wolf covariance \citep{ledoit2004well}, the isolation forest \citep{liu2008isolation} of
        scikit-learn at its defaults (100 trees of at most 256 rows), and the local outlier factor \citep{breunig2000lof} with 20 neighbors,
        in novelty mode.
  \item In Appendix~\ref{app:ood} only, the epistemic standard deviation of an approximate martingale posterior
        \citep{nagler2025uncertainty}, on Kumo \mbox{Tabular-L} (1), whose marginals are those of KumoL-Epi (1), and on
        TabICLv2 (1). The TFM runs once. For each query, 200 chains then each apply 50 Gaussian-copula updates to its
        predictive distribution, with the settings of the code of the authors, which has 50 chains. The score is the
        standard deviation over the chains of the mean of the final distribution.
\end{itemize}

\subsubsection{Credible intervals for functionals}\label{app:base-func}

In \S\ref{sec:app-func}, on the 30 datasets with at most 100 features, each baseline gives the interval
$\mu\pm1.282\,\se$ of Appendix~\ref{app:func}. For the GP of \S\ref{app:base-shared}, $\se$ is the posterior standard
deviation of the function, noise excluded. For the deep ensemble, NGBoost and CatBoost virtual ensembles, $\se^2$ is the
variance of the means of their members, virtual for CatBoost. The martingale posteriors run on the frozen Kumo
\mbox{Tabular-L} (1), and give the 10\% and 90\% quantiles of their values of $\mathbb E[Y\mid x_t]$
(Appendix~\ref{app:func}).

\subsection{Batch active learning}\label{app:al}

This appendix details the batch active learning of \S\ref{sec:app-al}: the IVR rule and the results at the small
budget, then the experiment at the larger budget (\S\ref{app:al-v2}).

\paragraph{Protocol.} We follow the pool-based protocol of \citet{holzmuller2023framework}, with real labels. At the
small budget, a rule starts from 20 labeled rows and buys 10 batches of 10 rows from a pool of 300 rows, with 300 test
rows, on 31 datasets of BeyondArena (Table~\ref{tab:tables}). Every rule's labels are scored by the same predictor, Kumo
\mbox{Tabular-L} with one estimator, refitted in context after each batch, so that only the acquisition differs.

\paragraph{The IVR rule.} At each step, with $D$ the labeled rows and $T$ the test inputs, IVR picks the batch $B$ of
$b$ pool rows whose labels most reduce the epistemic variance of the function at the test inputs:
\begin{align}
  \mathrm{IVR}(B)&=\textstyle\sum_{t\in T}\big[\operatorname{Var}(f(x_t)\mid D)-\operatorname{Var}(f(x_t)\mid D,\y_B)\big]
  \nonumber\\
  &=\operatorname{tr}\big(C_{TB}\,(C_{BB}+\Lambda_B)^{-1}C_{BT}\big),\label{eq:ivr}
\end{align}
with $C$ the covariance of $f$ given $D$ and $\Lambda_B$ the diagonal matrix of the noise variances of the batch. The
batch is built greedily, one row at a time: each step adds the candidate whose label most reduces the variance at the
test inputs given the rows already picked, then conditions the covariances on that label by a rank-one update. The
covariance of the candidates and the test inputs comes from one pass of EpICL (1), or EpICL-Lat (1) at the small
budget. $C$ and $\Lambda_B$ are in the units of $y$: at each input, the warp is linearized, $C\mapsto JCJ$, with $J$ the ratio
of the standard deviations of the function in $y$ and in the warped space. The baselines that use the same
rule take it from a GP fitted to the labeled rows, or from a TFM that conditions on its own draws (the AR joints).

\begin{figure*}[!htbp]
\centering
\includegraphics[width=\textwidth]{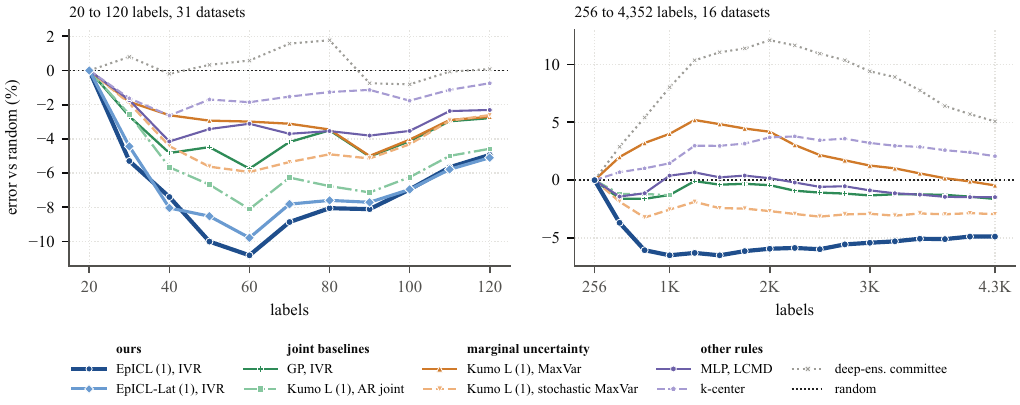}
\caption{Batch active learning, the rules of Figure~\ref{fig:al-curves}: error on the test rows relative to random
acquisition, the ratio of the RMSEs minus 1, from the log RMSE averaged over seeds and then over datasets. Below 0, the
rule has less error than random acquisition.}
\label{fig:al-rel}
\end{figure*}

\paragraph{The gain holds across datasets and budgets.} With 20 to 120 labels, IVR under EpICL (1) beats
random acquisition on 29 of the 31 datasets, and removes about a tenth of its error ($11.3_{\pm4.6}\%$, averaged along the
budget over 5 seeds per dataset, Table~\ref{tab:al-small}). With 256 to 4,352 labels, much of the error is already gone and the gain is smaller ($5.6_{\pm2.6}\%$), but it holds on all
16 datasets, and IVR beats every other rule on 14 to 16 of them (Table~\ref{tab:al-v2}, Figure~\ref{fig:al-rel}).

\paragraph{The covariance does most of the work.} Changing the covariance matters more than changing the criterion.
Given the covariance of EpICL (1), LCMD improves by $3.9_{\pm3.1}\%$ and comes within $3.4_{\pm2.1}\%$ of IVR,
while IVR under the covariance of a GP falls $5.9_{\pm2.7}\%$ behind. With the tangent kernel of its network, LCMD is
$7.4_{\pm3.0}\%$ behind. The autoregressive joint of Kumo \mbox{Tabular-L} comes as close as LCMD under our covariance
($3.4_{\pm2.5}\%$ more error than IVR), but for about nine times the compute (605 against 67 seconds per run, on the same 8 CPU threads, with a previous
version of our head).

\paragraph{Drawing the batch at random does not help at this budget.} With batches of 10 from a pool of 300, the
stochastic rules of \citet{kirsch2023stochastic} do no better than the rules they randomize. The draws change the error
of MaxVar by $-1.1_{\pm3.0}\%$, of top-$b$ IVR by $-2.4_{\pm3.5}\%$ and of top-$b$ BALD by $+0.4_{\pm2.6}\%$. IVR beats
the stochastic MaxVar on 28 of the 31 datasets ($6.6_{\pm2.8}\%$ less error), the stochastic top-$b$ IVR on 24
($4.7_{\pm2.1}\%$) and PowerBALD on 28 ($9.1_{\pm4.2}\%$). At the larger budget, the draws help every score
(\S\ref{app:al-v2}).

\begin{table}[!htbp]
\centering\footnotesize\setlength{\tabcolsep}{5pt}
\caption{Batch active learning at the small budget, 20 to 120 labels, 31 datasets, real labels, every rule scored by
Kumo \mbox{Tabular-L} (1): the mean test MSE over the 10 batches of the first rule over that of the second, minus 1, in
\%. Each cell gives the mean over datasets as $m_{\pm h}$, with $h$ the half-width of its 95\% Student interval, and, in
parentheses, the datasets where the first rule has the lower error. A value of $-10$ means 10\% less error.}
\label{tab:al-small}
\begin{tabular}{@{}lcc@{}}
\toprule
rule & rule vs random & IVR vs rule \\
\midrule
\multicolumn{3}{@{}l}{\textit{The rules of Figure~\ref{fig:al-curves}}} \\
EpICL (1), IVR & $-11.3_{\pm 4.6}$ (29/31) &  \\
EpICL-Lat (1), IVR & $-10.6_{\pm 4.6}$ (27/31) & $-0.8_{\pm 0.8}$ (19/31) \\
Kumo L (1), AR joint & $-8.6_{\pm 3.5}$ (27/31) & $-3.4_{\pm 2.5}$ (19/31) \\
GP, IVR & $-6.0_{\pm 4.0}$ (24/31) & $-5.9_{\pm 2.7}$ (24/31) \\
Kumo L (1), stochastic MaxVar & $-5.4_{\pm 3.7}$ (22/31) & $-6.6_{\pm 2.8}$ (28/31) \\
MLP, LCMD & $-4.5_{\pm 4.0}$ (21/31) & $-7.4_{\pm 3.0}$ (29/31) \\
Kumo L (1), MaxVar & $-4.3_{\pm 2.9}$ (23/31) & $-7.3_{\pm 4.3}$ (25/31) \\
k-center & $-1.6_{\pm 4.9}$ (20/31) & $-9.4_{\pm 4.5}$ (27/31) \\
deep-ens. committee & $2.1_{\pm 3.3}$ (13/31) & $-12.3_{\pm 5.4}$ (28/31) \\
\midrule
\multicolumn{3}{@{}l}{\textit{Other rules}} \\
EpICL (1), LCMD & $-7.9_{\pm 4.9}$ (24/31) & $-3.4_{\pm 2.1}$ (24/31) \\
EpICL (1), BatchBALD & $-7.2_{\pm 4.5}$ (23/31) & $-4.4_{\pm 2.3}$ (24/31) \\
EpICL (1), stochastic top-$b$ IVR & $-7.1_{\pm 4.2}$ (25/31) & $-4.7_{\pm 2.1}$ (24/31) \\
TabICLv2 (1), AR joint & $-6.1_{\pm 3.6}$ (25/31) & $-5.9_{\pm 2.5}$ (28/31) \\
TabPFN-3 (1), AR joint & $-5.4_{\pm 2.7}$ (22/31) & $-6.6_{\pm 3.7}$ (26/31) \\
EpICL (1), top-$b$ IVR & $-4.9_{\pm 2.8}$ (22/31) & $-6.8_{\pm 4.1}$ (26/31) \\
Kumo L (16), MaxVar & $-4.4_{\pm 3.1}$ (20/31) & $-7.6_{\pm 3.6}$ (27/31) \\
TabICLv2 (1), MaxVar & $-3.8_{\pm 2.8}$ (23/31) & $-7.9_{\pm 4.2}$ (25/31) \\
TabICLv2 (32), MaxVar & $-3.4_{\pm 2.5}$ (22/31) & $-8.3_{\pm 4.2}$ (25/31) \\
TabPFN-3 (8), MaxVar & $-3.3_{\pm 2.7}$ (19/31) & $-8.6_{\pm 3.9}$ (26/31) \\
EpICL (1), PowerBALD & $-2.6_{\pm 2.1}$ (21/31) & $-9.1_{\pm 4.2}$ (28/31) \\
EpICL (1), top-$b$ BALD & $-2.5_{\pm 3.3}$ (24/31) & $-8.4_{\pm 5.1}$ (25/31) \\
RF committee & $-0.3_{\pm 4.1}$ (15/31) & $-10.9_{\pm 4.4}$ (29/31) \\
 
\bottomrule
\end{tabular}
\end{table}

\subsubsection{At a larger budget}\label{app:al-v2}

\paragraph{Protocol.} We rerun the experiment of \S\ref{sec:app-al} at the operating point of
\citet{holzmuller2023framework}: 256 initial labels, then 16 batches of 256, up to 4,352 labels, with a test set of
20\% of the rows and the remaining rows as the pool. We use the 16 datasets of \S\ref{sec:app-al} with at least 10K rows,
enough for the 4,352 labels and a test set, with real labels and 5 seeds; our pools, of 7.0K to 14.7K rows, are smaller
than theirs (31K to 199K), as the datasets are capped at 20K rows. All the rules' labels are scored with the same
predictor, Kumo \mbox{Tabular-L} with one estimator, refitted in context after each batch. The rules are those of
\S\ref{sec:app-al}, except the AR joints and MaxVar with 16 or 32 estimators, left out for their cost.
LCMD spreads each batch over the pool under the sketched gradient kernel of their multilayer perceptron, refitted at
each step. IVR, under EpICL (1) or under the GP, picks among 4,096 candidates drawn at random from the pool at each
batch, with all the test inputs as queries; the other rules pick from the whole pool. Four more rules use the
covariance of EpICL (1) on the same candidates: LCMD; the $b$ candidates of largest variance reduction, each taken
alone (top-$b$ IVR); BatchBALD; and the $b$ candidates of largest BALD (top-$b$ BALD). Three stochastic rules
\citep{kirsch2023stochastic} draw each batch at random, with probabilities proportional to a score, rather than take
its $b$ best rows: MaxVar of Kumo \mbox{Tabular-L} (1) on the whole pool, and top-$b$ IVR and top-$b$ BALD (PowerBALD)
on the candidates of EpICL (1). A light AR joint of
Kumo \mbox{Tabular-L} runs the first 3 batches only, to 1,024 labels, with 512 candidates per batch (its 256 of largest
variance and 256 at random) and 256 test inputs as queries. As in their benchmark, we average the log of the error over
the 16 batches, then over seeds, and compare the rules in pairs over datasets, with 95\% Student intervals
(Table~\ref{tab:al-v2}). In \S\ref{sec:app-al}, a difference $d$ in mean log RMSE is given as the reduction $1-e^{d}$
of the error, in \%.

\begin{table}[!htbp]
\centering\footnotesize\setlength{\tabcolsep}{5pt}
\caption{Batch active learning at the budget of \citet{holzmuller2023framework}, 16 datasets, real labels, every rule
scored by Kumo \mbox{Tabular-L}: paired differences of the mean log RMSE over the 16 batches. Each cell gives the mean over
datasets as $m_{\pm h}$, with $h$ the half-width of its 95\% Student interval, and, in parentheses, the datasets where the
first rule has the lower error; a difference of $-0.05$ is about 5\% less error. $^\dagger$First 3 batches only, with
512 candidates per batch: both of its differences are on these batches.}
\label{tab:al-v2}
\begin{tabular}{@{}lcc@{}}
\toprule
rule & rule $-$ random & IVR $-$ rule \\
\midrule
\multicolumn{3}{@{}l}{\textit{The rules of Figure~\ref{fig:al-curves}}} \\
EpICL (1), IVR & $-0.057_{\pm 0.028}$ (16/16) &  \\
Kumo L (1), stochastic MaxVar & $-0.028_{\pm 0.018}$ (15/16) & $-0.030_{\pm 0.015}$ (16/16) \\
GP, IVR & $-0.011_{\pm 0.020}$ (12/16) & $-0.047_{\pm 0.029}$ (16/16) \\
MLP, LCMD & $-0.006_{\pm 0.010}$ (11/16) & $-0.051_{\pm 0.026}$ (15/16) \\
Kumo L (1), MaxVar & $0.023_{\pm 0.040}$ (5/16) & $-0.080_{\pm 0.044}$ (16/16) \\
k-center & $0.026_{\pm 0.030}$ (5/16) & $-0.084_{\pm 0.054}$ (15/16) \\
deep-ens. committee & $0.082_{\pm 0.072}$ (2/16) & $-0.139_{\pm 0.084}$ (16/16) \\
\midrule
\multicolumn{3}{@{}l}{\textit{Other rules}} \\
EpICL (1), stochastic top-$b$ IVR & $-0.032_{\pm 0.021}$ (15/16) & $-0.025_{\pm 0.016}$ (14/16) \\
EpICL (1), LCMD & $-0.031_{\pm 0.022}$ (14/16) & $-0.027_{\pm 0.015}$ (14/16) \\
EpICL (1), top-$b$ IVR & $-0.020_{\pm 0.023}$ (13/16) & $-0.037_{\pm 0.021}$ (15/16) \\
EpICL (1), BatchBALD & $-0.017_{\pm 0.016}$ (12/16) & $-0.040_{\pm 0.022}$ (16/16) \\
EpICL (1), PowerBALD & $-0.015_{\pm 0.009}$ (15/16) & $-0.043_{\pm 0.022}$ (15/16) \\
Kumo L (1), AR joint, light$^\dagger$ & $-0.012_{\pm 0.020}$ (13/16) & $-0.043_{\pm 0.026}$ (16/16) \\
EpICL (1), top-$b$ BALD & $-0.002_{\pm 0.024}$ (9/16) & $-0.055_{\pm 0.031}$ (16/16) \\
TabICLv2 (1), MaxVar & $0.039_{\pm 0.053}$ (5/16) & $-0.097_{\pm 0.059}$ (16/16) \\
TabPFN-3 (8), MaxVar & $0.046_{\pm 0.060}$ (4/16) & $-0.103_{\pm 0.065}$ (16/16) \\
RF committee & $0.054_{\pm 0.062}$ (3/16) & $-0.111_{\pm 0.072}$ (16/16) \\
 
\bottomrule
\end{tabular}
\end{table}

\paragraph{IVR stays the best acquisition rule.} (Table~\ref{tab:al-v2}). It has the lowest mean error at every batch,
lowers the RMSE of random acquisition on all 16 datasets, by 5.6\% ($-0.057_{\pm0.028}$ in mean log RMSE), and beats each
of the 17 other rules on 14 to 16 datasets, among them the acquisitions of LCMD by 5.0\% and MaxVar with the same model
by 7.7\%. Five other rules beat random acquisition: LCMD, BatchBALD and PowerBALD on the covariance of
EpICL (1), and the stochastic versions of top-$b$ IVR and of MaxVar. On the
other metrics of \citet{holzmuller2023framework}, IVR beats every rule on the MAE and on the 95\% quantile of the
absolute error. On the 99\% quantile, LCMD on our covariance, top-$b$ IVR and its stochastic version tie it, and on the maximum error it beats
only random acquisition ($-0.058_{\pm0.039}$) and PowerBALD ($-0.051_{\pm0.031}$).

\paragraph{It saves about a quarter of the labels.} The gain peaks between 1K and 1.5K labels ($-0.067_{\pm0.030}$) and is
$-0.050_{\pm0.028}$ at the last batch. To reach the error of IVR at 512 labels, random acquisition needs 1.24 times as
many (median over datasets, interquartile range 1.15--1.53), and 1.43 times at 1K labels (1.23--1.70, on the 15 datasets
where it gets there). The error of IVR at 2K labels is out of its reach within 4,352 labels on 4 of the 16 datasets.

\paragraph{Information criteria help little.} Under the same covariance, BatchBALD lowers the error of random
acquisition by only 1.7\% ($-0.017_{\pm0.016}$, on 12 of the 16 datasets), and top-$b$ BALD not at all (on 9): they seek information on the function at the bought rows, not at the test
inputs.

\paragraph{Stochastic batches help marginal scores, but do not replace the joint law.} \citet{kirsch2023stochastic}
draw each batch with probabilities proportional to a score, so that its rows are less alike than the $b$ of highest
score. This helps every score here. Drawn rather than taken in order, the batches of MaxVar with Kumo \mbox{Tabular-L} (1)
have a lower error on 15 of the 16 datasets ($-0.051_{\pm0.034}$), enough to beat random acquisition
($-0.028_{\pm0.018}$), and those of top-$b$ IVR on 12 ($-0.012_{\pm0.009}$). IVR still beats the stochastic MaxVar on
all 16 datasets ($-0.030_{\pm0.015}$) and the stochastic top-$b$ IVR on 14 ($-0.025_{\pm0.016}$), and its own
selection takes about half a second per batch, a twentieth of the pass of EpICL (1). PowerBALD ties BatchBALD
($0.003_{\pm0.012}$ in their difference), in line with \citet{kirsch2023stochastic}. It has a lower error than random
acquisition on 15 of the 16 datasets, but by only $-0.015_{\pm0.009}$.

\paragraph{The light AR joint does not beat random acquisition.} Over its 3 batches, it ties random acquisition
($-0.012_{\pm0.020}$), and IVR beats it on all 16 datasets ($-0.043_{\pm0.026}$), at about a fortieth of its GPU
time per batch. It chose among fewer candidates than IVR, 512 against 4,096, as each candidate costs two passes of
Kumo \mbox{Tabular-L}: this is no verdict on the full AR joint, which came close to IVR at the small budget.

\subsection{Decisions on a total of outcomes}\label{app:dec}

This appendix gives in full the experiment that \S\ref{sec:app-agg} previews: its setup and main
results, then the sampling, the regret and the effect of the number of inputs.

\paragraph{Setup.} A blood bank must hold enough units for the next 100 patients scheduled for two kinds of surgery.
Running out while a patient bleeds is far worse than letting a unit expire, so it stocks a high quantile of their
total need. Patients with the same profile share one unknown mean need: if the model is unsure of it, their needs are
likely to be high together, and a model that treats the patients as independent stocks too little. Each model orders a
high quantile of its predictive law of the total of 100 outcomes, and we score its regret against an oracle that knows
the true law.

\paragraph{Sampling.} We follow the dyadic design of \citet{osband2022evaluating}. For each dataset and seed, the rows
are shuffled once, then:
\begin{enumerate}[nosep,leftmargin=*,label=(\roman*)]
  \item the first 200 rows form 100 pairs of test inputs $(x_a,x_b)$, and the context $D_C$ is the next $n$ rows, so
        that every context size is scored on the same pairs (the two smallest datasets, which keep 100 rows for the
        contexts, have 30 and 76 pairs);
  \item for each pair, $\tau=100$ fair coins $c_1,\dots,c_\tau\in\{a,b\}$ send each outcome to one of the two inputs,
        about half to each; the coins are drawn once and then fixed, the same for every model, every $n$ and the
        oracle, and a smaller $\tau$ keeps the first $\tau$ outcomes;
  \item the outcomes are new labels, drawn independently from the true law at their input, $Y_j\sim P(Y\mid
        x_{c_j})$, as replicates of a row would be. Their total is $S=\sum_{j=1}^{\tau}Y_j$.
\end{enumerate}

\paragraph{Decision and regret.} A model sees $D_C$, the two inputs and the coins, never the outcomes. From draws of
the outcomes under its predictive law, joint when it has one and independent across outcomes otherwise, it orders
$\hat Q$, the $\alpha$-quantile of its law of $S$, which minimizes its expected pinball cost
$\ell_\alpha(Q,S)=\alpha\,(S-Q)_++(1-\alpha)\,(Q-S)_+$. An oracle that knows the true law orders $Q^*$, the
$\alpha$-quantile of the true law of $S$. The regret per label, in standard deviations of $y$, is
\begin{equation*}
  \mathrm{regret}=\frac{\mathbb E[\ell_\alpha(\hat Q,S)]-\mathbb E[\ell_\alpha(Q^*,S)]}{\tau\operatorname{sd}(y)},
\end{equation*}
where both expectations are over the outcomes under the true law, the coins being fixed, estimated on the same 2,000
draws for every model. It is averaged over the pairs, 5 seeds and the 36 datasets of semi-synthetic BeyondArena; at
$n=1$K, over the 25 datasets with at least 1.2K rows, enough for the context and the 200 test inputs. The labels drawn
at the same input share the unknown value of the function there: with additive noise,
\begin{equation*}
  \operatorname{Var}(S\mid D_C)=\textstyle\sum_j\operatorname{Var}(Y_j\mid D_C)
  +\sum_{j\neq k}\operatorname{Cov}\big(f(x_{c_j}),f(x_{c_k})\mid D_C\big),
\end{equation*}
whose first term grows like $\tau$ and the second like $\tau^2$. A model that treats the labels as independent drops
the second term: it underestimates the spread of $S$, and orders too little when a shortage is costly ($\alpha$ near
1), or too much when a surplus is ($\alpha$ near 0).

\begin{figure}[h]
\centering
\includegraphics[width=\textwidth]{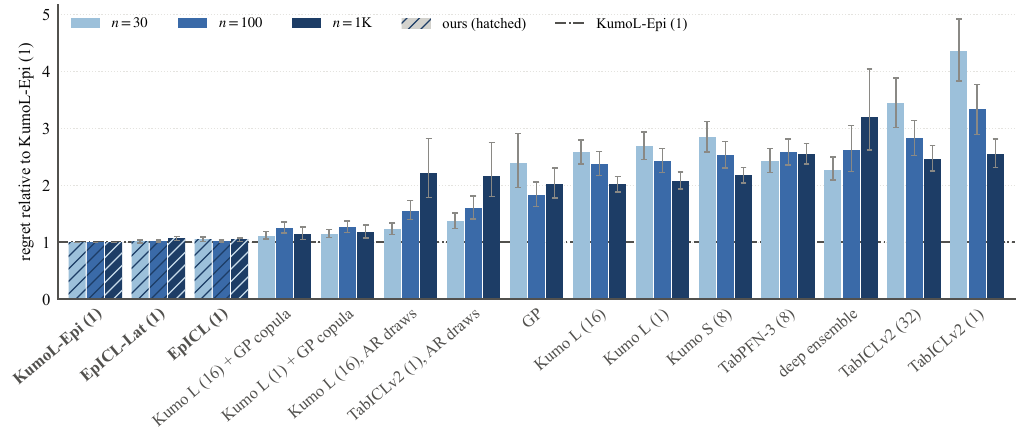}
\caption{Decisions on the total of $\tau=100$ outcomes at two inputs, $\alpha=0.95$, semi-synthetic BeyondArena (36
datasets, 25 at $n=1$K): mean regret of each model relative to that of KumoL-Epi (1), with 95\% bootstrap intervals over
datasets, for three context sizes $n$. Kumo L (1) and Kumo L (16): Kumo \mbox{Tabular-L} with one and 16 estimators, taken
as independent, Kumo L (1) being the marginals of KumoL-Epi (1). + GP copula: the same marginals coupled by a GP fitted to
the context. AR draws: the TFM samples the outcomes autoregressively from its own draws, on 20 pairs of inputs per
context for cost, compared with KumoL-Epi (1) on the same pairs. EpICL (1) and EpICL-Lat (1): our heads
with their own marginals. In parentheses, the number of estimators. Ours are hatched.}
\label{fig:decision}
\end{figure}

\begin{figure}[t]
\centering
\includegraphics[width=\textwidth]{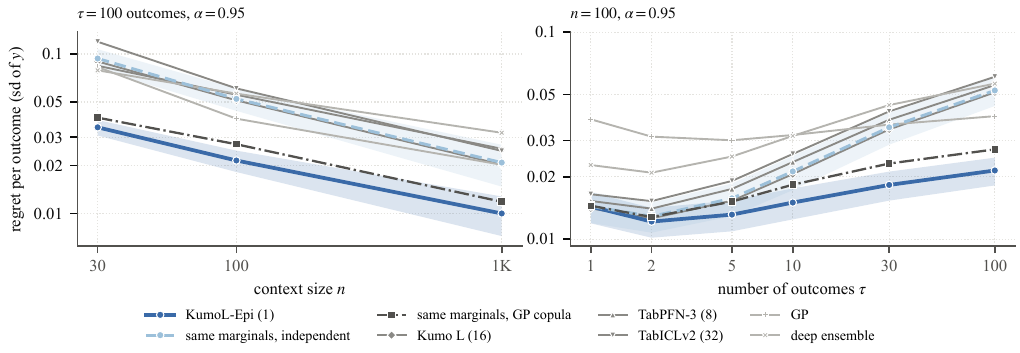}
\caption{Decisions on a total of outcomes at two inputs, $\alpha=0.95$: regret per outcome against the context size
(left, $\tau=100$) and against the number of outcomes (right, $n=100$), mean over datasets, with a 95\% Student band for
KumoL-Epi (1) and for its marginals made independent.}
\label{fig:decision-curves}
\end{figure}

\paragraph{KumoL-Epi takes the best decisions.} (Figure~\ref{fig:decision}). It has the lowest regret at every context
size. Every TFM has about twice its regret or more, and loses to it on every dataset but one.
EpICL (1) and EpICL-Lat (1), with their own laws, come next, 1 to 7\% behind it, and ahead of every
baseline at every context size.
The GP and the deep ensemble, joint laws on weaker marginals, do no better. The marginals of KumoL-Epi alone, Kumo L
(1), do as badly as the other TFMs: the whole gain comes from the dependence between the outcomes. As it should, this
gain grows with the number of outcomes, and vanishes for a single outcome or for the median order, where the spread of
the total does not matter (Figure~\ref{fig:decision-curves}).

\paragraph{The dependence learned in context beats the other couplings.} On the same marginals, a GP copula fitted to
the context recovers most of the gain, but loses to KumoL-Epi on most datasets at every context size. Sampling a
TFM autoregressively from its own draws costs many forward passes and does worse, all the more as the context grows.

\begin{figure}[t]
\centering
\includegraphics[width=\textwidth]{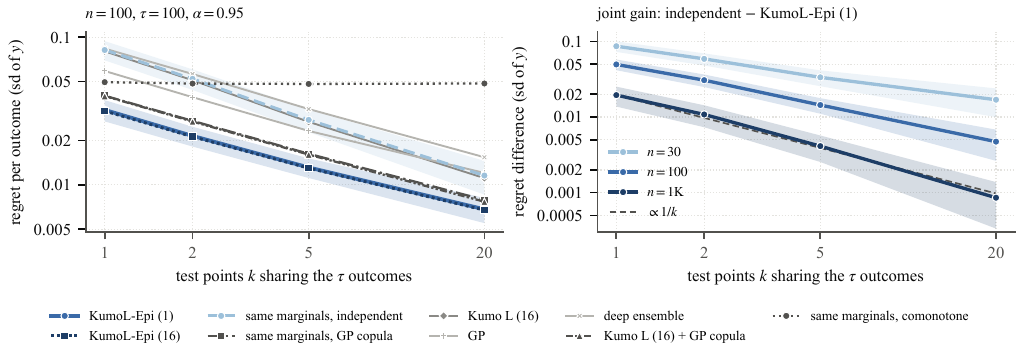}
\caption{Newsvendor on the total of $\tau=100$ outcomes that fall on $k$ inputs, $\alpha=0.95$, semi-synthetic
BeyondArena (36 datasets, 25 at $n=1$K): regret per outcome against $k$ at $n=100$ (left), and the gain of the joint
law, the regret of the same marginals made independent minus that of KumoL-Epi (1), against $k$ at each context size
(right), with a $1/k$ guide; mean over datasets, with a 95\% Student band.}
\label{fig:decision-k}
\end{figure}

\paragraph{The gain is largest when the outcomes share one input.} (Figure~\ref{fig:decision-k}). With a single input,
as for patients with the same profile, any two outcomes are replicates, and the decision tests the split itself
(Proposition~\ref{prop:rep}). As the outcomes spread over more inputs, they move less together and the gain fades.

\paragraph{The numbers behind Figure~\ref{fig:decision}.} With $\tau=100$ and $\alpha=0.95$, the regret of KumoL-Epi
(1) is $0.035_{\pm0.004}$ at $n=30$, against $0.090_{\pm0.013}$ for Kumo \mbox{Tabular-L} (16), 2.6 times more, and still
twice as much at $n=1$K. Every TFM has the higher regret on every dataset at every context size, except Kumo \mbox{Tabular-L}, with one or 16 estimators, on one dataset at $n=30$, where it is ahead by at most 5\%. On the same
marginals, the GP copula recovers 82 to 91\% of the gain of the dependence, but KumoL-Epi (1) has the lower regret on
31 of the 36 datasets at $n=30$ and 100, and on 20 of the 25 at $n=1$K. TabICLv2 sampling its own draws loses to
KumoL-Epi (1) on 34 of the 36 datasets at $n\le100$ and on all 25 at $n=1$K. The gain of the dependence grows with
$\tau$ (Figure~\ref{fig:decision-curves}, right), is about the same at $\alpha=0.05$, and vanishes at $\tau=1$ and at
$\alpha=0.5$.

\paragraph{Number of inputs.} Above, the $\tau$ outcomes fall on two inputs. Here they fall on $k$
inputs, for $k\in\{1,2,5,20\}$: in step (ii), a fair $k$-sided die replaces the coin, drawn once and fixed in the same
way. The contexts and the 200 test inputs
of each unit are those of $k=2$, cut into groups of $k$: 200 single inputs, 100 pairs, 40 groups of five or 10 of
twenty, over which the regret is averaged. Every $k$ thus has the same units (dataset, seed and context size), and $k=2$
is the design above. The models are those of Figure~\ref{fig:decision}, without EpICL (1) and EpICL-Lat (1), without Kumo \mbox{Tabular-S},
TabPFN-3 and TabICLv2, which at $k=2$ do about as well as Kumo \mbox{Tabular-L} (16), and without the autoregressive draws, for
their cost. We add KumoL-Epi (16) and the marginals of KumoL-Epi (1) coupled comonotonically.

\paragraph{The gain falls with the number of inputs.} (Figure~\ref{fig:decision-k}, right). It is largest at $k=1$ at
every context size, and falls as a power of $k$ with the exponent $-0.55_{\pm0.11}$ at $n=30$, $-0.79_{\pm0.12}$ at
$n=100$ and $-1.05_{\pm0.12}$ at $n=1$K (slope of the log of the mean gain against $\log k$, with a 95\% bootstrap
interval over datasets). At $k=20$, it is still positive at $n=30$ and 100 ($0.017_{\pm0.007}$ and $0.005_{\pm0.002}$),
and tiny at $n=1$K ($0.0009_{\pm0.0005}$). The ratio of the regrets falls more slowly than the gain: from 2.7 at $k=1$
to 2.2 at $k=20$ with $n=30$, and from 2.2 to 1.4 with $n=1$K.

\paragraph{The GP copula lags most at $k=1$.} On the marginals of KumoL-Epi (1), it leaves $0.007_{\pm0.003}$,
$0.008_{\pm0.003}$ and $0.003_{\pm0.002}$ more regret at $k=1$, for $n=30$, 100 and 1K, where only the dependence
between outcomes at the same input counts. Its lag shrinks with $k$ and vanishes at $k=20$ with $n=30$
($-0.0004_{\pm0.0008}$). On the marginals of Kumo \mbox{Tabular-L} (16), it lags about as much at $k=1$ ($0.006_{\pm0.003}$,
$0.008_{\pm0.003}$ and $0.003_{\pm0.002}$), and also ties KumoL-Epi (1) at $n=30$ and $k=20$ ($0.0007_{\pm0.0008}$ less
regret).

\paragraph{Other couplings.} The comonotone coupling, which ties all the outcomes perfectly, has the same regret at
every $k$. It beats the independent coupling only with one input and $n\le100$, or two inputs and $n=30$, and loses to
it at $k=20$ for every $n$ and from $k=2$ at $n=1$K. KumoL-Epi (16) stays within $0.0014$ of KumoL-Epi (1) at every
$k$, and the GP and the deep ensemble stay behind it.

\subsection{Uncertainty quantification for aggregates of outcomes}\label{app:agg}

\paragraph{Protocol.} Given a context $D_C$, a group $G$ is either $m$ similar test rows (a random test row and its
$m-1$ nearest test rows in $x$) or $m$ random test rows, and the target is their sum $S_G=\sum_{i\in G}Y_i$,
on real labels. Each model gives a central 90\% interval for $S_G$, from the group sums of its joint draws
(\S\ref{app:base-agg}). The main text uses groups of $m=100$ rows, drawn on 36 datasets, with contexts of 1K rows on 24 of
them. Table~\ref{tab:agg} gives the coverage of \S\ref{sec:app-agg} for groups of $m=10$, 30 and 100 rows.

\begin{table}[!htbp]
\centering\footnotesize\setlength{\tabcolsep}{3pt}
\caption{Uncertainty quantification for aggregates of outcomes on BeyondArena, real labels: coverage of the 90\% interval of the sum of $m$ test rows
at each context size $n$, 0.90 when the spread is right. The columns $m=100$ are those of Figure~\ref{fig:totals}.
EpICL (1), independent: the marginals of EpICL (1), drawn independently. Each cell gives the mean over datasets
with the half-width of its 95\% Student interval, over 38 datasets for $m\le30$, 36 for $m=100$, and 24 at $n=1$K.
Dashes: the AR draws of Kumo \mbox{Tabular-L}, which do not run in reasonable time with 1K context rows (1.4
GPU-hours per dataset in the median, up to 4.3).}
\label{tab:agg}
\begin{tabular}{@{}l*{9}{c}@{}}
\toprule
& \multicolumn{3}{c}{$n=30$} & \multicolumn{3}{c}{$n=100$} & \multicolumn{3}{c}{$n=1$K} \\
\cmidrule(lr){2-4}\cmidrule(lr){5-7}\cmidrule(l){8-10}
model & $m=10$ & 30 & 100 & $m=10$ & 30 & 100 & $m=10$ & 30 & 100 \\
\midrule
\multicolumn{10}{@{}l}{\textit{Similar rows: a row and its $m-1$ nearest neighbors}} \\
EpICL (1) & $0.87_{\pm0.02}$ & $0.86_{\pm0.03}$ & $0.88_{\pm0.04}$ & $0.88_{\pm0.02}$ & $0.87_{\pm0.04}$ & $0.90_{\pm0.05}$ & $0.89_{\pm0.02}$ & $0.87_{\pm0.02}$ & $0.89_{\pm0.03}$ \\
EpICL (1), independent & $0.70_{\pm0.03}$ & $0.59_{\pm0.04}$ & $0.45_{\pm0.04}$ & $0.79_{\pm0.02}$ & $0.75_{\pm0.04}$ & $0.70_{\pm0.05}$ & $0.85_{\pm0.02}$ & $0.82_{\pm0.02}$ & $0.79_{\pm0.04}$ \\
EpICL-Lat (1) & $0.87_{\pm0.02}$ & $0.87_{\pm0.02}$ & $0.88_{\pm0.03}$ & $0.88_{\pm0.02}$ & $0.87_{\pm0.04}$ & $0.89_{\pm0.05}$ & $0.86_{\pm0.02}$ & $0.86_{\pm0.02}$ & $0.85_{\pm0.03}$ \\
Kumo L (16) + GP copula & $0.85_{\pm0.02}$ & $0.84_{\pm0.02}$ & $0.80_{\pm0.03}$ & $0.89_{\pm0.02}$ & $0.88_{\pm0.02}$ & $0.88_{\pm0.03}$ & $0.90_{\pm0.02}$ & $0.88_{\pm0.02}$ & $0.88_{\pm0.03}$ \\
Kumo L (1), AR draws & $0.86_{\pm0.02}$ & $0.84_{\pm0.02}$ & $0.81_{\pm0.03}$ & $0.89_{\pm0.01}$ & $0.88_{\pm0.02}$ & $0.88_{\pm0.03}$ & -- & -- & -- \\
TabICLv2, AR draws & $0.80_{\pm0.03}$ & $0.75_{\pm0.04}$ & $0.67_{\pm0.05}$ & $0.86_{\pm0.02}$ & $0.83_{\pm0.03}$ & $0.78_{\pm0.05}$ & $0.90_{\pm0.01}$ & $0.88_{\pm0.02}$ & $0.87_{\pm0.02}$ \\
GP & $0.58_{\pm0.06}$ & $0.56_{\pm0.06}$ & $0.56_{\pm0.06}$ & $0.74_{\pm0.04}$ & $0.74_{\pm0.05}$ & $0.73_{\pm0.06}$ & $0.86_{\pm0.03}$ & $0.84_{\pm0.02}$ & $0.82_{\pm0.04}$ \\
deep ensemble & $0.73_{\pm0.03}$ & $0.64_{\pm0.03}$ & $0.58_{\pm0.04}$ & $0.79_{\pm0.02}$ & $0.76_{\pm0.03}$ & $0.73_{\pm0.05}$ & $0.86_{\pm0.02}$ & $0.85_{\pm0.02}$ & $0.84_{\pm0.03}$ \\
Kumo L (16) & $0.70_{\pm0.03}$ & $0.59_{\pm0.03}$ & $0.46_{\pm0.04}$ & $0.81_{\pm0.02}$ & $0.76_{\pm0.03}$ & $0.70_{\pm0.05}$ & $0.87_{\pm0.02}$ & $0.83_{\pm0.02}$ & $0.80_{\pm0.04}$ \\
TabPFN-3 (8) & $0.70_{\pm0.02}$ & $0.58_{\pm0.03}$ & $0.44_{\pm0.04}$ & $0.77_{\pm0.02}$ & $0.73_{\pm0.03}$ & $0.68_{\pm0.05}$ & $0.83_{\pm0.02}$ & $0.80_{\pm0.02}$ & $0.77_{\pm0.03}$ \\
TabICLv2 (32) & $0.63_{\pm0.03}$ & $0.50_{\pm0.04}$ & $0.38_{\pm0.04}$ & $0.77_{\pm0.02}$ & $0.71_{\pm0.03}$ & $0.65_{\pm0.04}$ & $0.87_{\pm0.02}$ & $0.83_{\pm0.02}$ & $0.78_{\pm0.03}$ \\
\midrule
\multicolumn{10}{@{}l}{\textit{Random rows}} \\
EpICL (1) & $0.90_{\pm0.03}$ & $0.92_{\pm0.03}$ & $0.92_{\pm0.05}$ & $0.91_{\pm0.02}$ & $0.90_{\pm0.03}$ & $0.91_{\pm0.04}$ & $0.91_{\pm0.01}$ & $0.90_{\pm0.01}$ & $0.89_{\pm0.02}$ \\
EpICL (1), independent & $0.85_{\pm0.03}$ & $0.77_{\pm0.04}$ & $0.58_{\pm0.06}$ & $0.89_{\pm0.02}$ & $0.85_{\pm0.03}$ & $0.75_{\pm0.06}$ & $0.90_{\pm0.01}$ & $0.89_{\pm0.01}$ & $0.86_{\pm0.02}$ \\
EpICL-Lat (1) & $0.90_{\pm0.02}$ & $0.91_{\pm0.02}$ & $0.92_{\pm0.04}$ & $0.90_{\pm0.02}$ & $0.90_{\pm0.03}$ & $0.91_{\pm0.04}$ & $0.88_{\pm0.02}$ & $0.87_{\pm0.02}$ & $0.86_{\pm0.03}$ \\
Kumo L (16) + GP copula & $0.87_{\pm0.02}$ & $0.86_{\pm0.02}$ & $0.83_{\pm0.04}$ & $0.90_{\pm0.02}$ & $0.89_{\pm0.02}$ & $0.88_{\pm0.03}$ & $0.91_{\pm0.01}$ & $0.90_{\pm0.02}$ & $0.89_{\pm0.02}$ \\
Kumo L (1), AR draws & $0.89_{\pm0.01}$ & $0.87_{\pm0.02}$ & $0.83_{\pm0.04}$ & $0.91_{\pm0.02}$ & $0.90_{\pm0.02}$ & $0.89_{\pm0.03}$ & -- & -- & -- \\
TabICLv2, AR draws & $0.80_{\pm0.04}$ & $0.71_{\pm0.05}$ & $0.65_{\pm0.07}$ & $0.87_{\pm0.02}$ & $0.84_{\pm0.03}$ & $0.77_{\pm0.05}$ & $0.92_{\pm0.02}$ & $0.89_{\pm0.02}$ & $0.87_{\pm0.02}$ \\
GP & $0.64_{\pm0.05}$ & $0.64_{\pm0.05}$ & $0.64_{\pm0.06}$ & $0.79_{\pm0.03}$ & $0.78_{\pm0.03}$ & $0.75_{\pm0.06}$ & $0.88_{\pm0.02}$ & $0.87_{\pm0.02}$ & $0.87_{\pm0.03}$ \\
deep ensemble & $0.81_{\pm0.02}$ & $0.76_{\pm0.03}$ & $0.65_{\pm0.05}$ & $0.87_{\pm0.02}$ & $0.85_{\pm0.02}$ & $0.77_{\pm0.04}$ & $0.90_{\pm0.01}$ & $0.90_{\pm0.02}$ & $0.91_{\pm0.02}$ \\
Kumo L (16) & $0.83_{\pm0.02}$ & $0.75_{\pm0.03}$ & $0.54_{\pm0.05}$ & $0.89_{\pm0.02}$ & $0.86_{\pm0.02}$ & $0.76_{\pm0.04}$ & $0.91_{\pm0.02}$ & $0.89_{\pm0.02}$ & $0.87_{\pm0.02}$ \\
TabPFN-3 (8) & $0.84_{\pm0.02}$ & $0.77_{\pm0.03}$ & $0.59_{\pm0.05}$ & $0.88_{\pm0.02}$ & $0.85_{\pm0.02}$ & $0.75_{\pm0.04}$ & $0.90_{\pm0.02}$ & $0.88_{\pm0.02}$ & $0.86_{\pm0.02}$ \\
TabICLv2 (32) & $0.77_{\pm0.03}$ & $0.67_{\pm0.04}$ & $0.49_{\pm0.05}$ & $0.86_{\pm0.02}$ & $0.83_{\pm0.02}$ & $0.70_{\pm0.05}$ & $0.92_{\pm0.02}$ & $0.89_{\pm0.02}$ & $0.86_{\pm0.02}$ \\
 
\bottomrule
\end{tabular}
\end{table}

\paragraph{Every marginal law covers less as the group grows.} (Table~\ref{tab:agg}). Within a group, the covariances
carry a larger share of the spread of the sum as $m$ grows, and a marginal law drops them (\S\ref{sec:app-agg}). The
coverage of Kumo \mbox{Tabular-L} (16), TabPFN-3 (8), TabICLv2 (32) and the marginals of EpICL (1) made independent thus
falls from $m=10$ to $m=100$, at every context size and for both kinds of group. The fall is largest with 30 context
rows: Kumo \mbox{Tabular-L} (16) covers the sum of 10 similar rows $0.70_{\pm0.03}$ of the time, and that of 100 only
$0.46_{\pm0.04}$. EpICL (1) stays between 0.86 and 0.92 at every group size, kind of group and context size, and EpICL-Lat (1)
between 0.85 and 0.92.

\subsection{Intervals for treatment effects on groups}\label{app:cate}

\paragraph{Benchmarks.} The six benchmarks of \citet{schulman2026unitlevel}, 40 datasets each, as generated by their
code. Hill-A and Hill-B follow Settings A and B of \citet{hill2011bayesian}, on 1K units with 25 simulated covariates: a
linear outcome with a constant effect, and an exponential one with an effect that varies with $x$. Kang--Schafer \citep{kang2007demystifying} has 1K
units, a misspecified propensity and no effect. Friedman has 1K units, 10 covariates, an outcome of the Friedman form \citep{friedman1991multivariate} and
a confounded propensity. IHDP has the 747 units and 25 covariates of \citet{hill2011bayesian}, with the first 40 of the
100 simulated outcomes in common use. ACIC 2016 has the 4.8K units and 58 covariates of \citet{dorie2019automated}, with
the settings 1 to 40 of its official generator, one replication each. The outcomes are noisy, and the effect
$\tau(x_i)=\mathbb E[Y\mid x_i,\text{treated}]-\mathbb E[Y\mid x_i,\text{control}]$ of every unit is known from the
simulation.

\paragraph{Protocol.} As in \citet{schulman2026unitlevel}, the estimate is in sample: every unit is in the context
with its arm and its outcome, and it is also a query. The 16 subset sizes go from 1 to $n$ on a log scale. At each
size below $n$, a dataset has 48 random subsets, and at $k=n$ the subset is the whole dataset. These are their
datasets and their subsets: we compared ours with those of their code. On a dataset, the coverage at a size is the
fraction of its subsets whose $\theta_S$ falls in the interval. The width of the interval is in units of the standard
deviation of the observed outcomes, and so is the error on $\tau(x)$, the root mean squared error of the point estimate
over the $n$ units (nRMSE).

\paragraph{EpICL.} EpICL with the 16 views of the default recipe of Kumo \mbox{Tabular-L}. Its joint draws of $\mathbb E[Y\mid x]$ are the function draws of
Appendix~\ref{app:split}.
\begin{itemize}
  \item T-learner: one context of the treated units and one of the controls, each with all the $n$ units as queries,
        and independent draws for the two arms. The draws of $\tau(x_i)$ are their differences.
  \item S-learner: one context of all the units, with the arm as an extra input. The $2n$ queries are every unit under
        both arms, in one joint law.
\end{itemize}
The point estimate of $\tau(x_i)$ is the mean of its draws.

\begin{table}[!htbp]
\centering\footnotesize\setlength{\tabcolsep}{3pt}
\caption{Intervals for treatment effects on groups, at $k=n$: coverage and width of the 95\% interval of the ATE, and
error on the effect of single units. Coverage: mean over the 40 datasets of each benchmark, and over the 240 in the
last column, with the half-width of its 95\% Student interval. Width and nRMSE: mean over the datasets, and over the
benchmarks in the last column. Relative width: geometric mean over the datasets of the ratio to the width of the CNP
head, and over the 240 in the last column. The heads: mean of their 3 seeds on each dataset. The nRMSE of CausalPFN
does not depend on its temperature.}
\label{tab:cate}
\begin{tabular}{@{}l*{7}{c}@{}}
\toprule
model & Hill-A & Hill-B & Friedman & Kang--Schafer & IHDP & ACIC 2016 & all \\
\midrule
\multicolumn{8}{@{}l}{\textit{Coverage of the 95\% interval of the ATE}} \\
EpICL (16), T-learner & $0.98_{\pm0.05}$ & $0.93_{\pm0.09}$ & $0.93_{\pm0.09}$ & $0.98_{\pm0.05}$ & $0.98_{\pm0.05}$ & $0.90_{\pm0.10}$ & $0.95_{\pm0.03}$ \\
EpICL (16), S-learner & $0.93_{\pm0.09}$ & $0.88_{\pm0.11}$ & $0.85_{\pm0.12}$ & $0.95_{\pm0.07}$ & $0.95_{\pm0.07}$ & $0.90_{\pm0.10}$ & $0.91_{\pm0.04}$ \\
CNP head & $0.94_{\pm0.05}$ & $0.83_{\pm0.10}$ & $0.97_{\pm0.03}$ & $1.00_{\pm0.00}$ & $0.94_{\pm0.04}$ & $0.71_{\pm0.12}$ & $0.90_{\pm0.03}$ \\
latent-NP head & $0.93_{\pm0.07}$ & $0.85_{\pm0.08}$ & $0.90_{\pm0.08}$ & $0.98_{\pm0.03}$ & $0.89_{\pm0.07}$ & $0.78_{\pm0.10}$ & $0.89_{\pm0.03}$ \\
CausalPFN, fitted temperature & $0.80_{\pm0.13}$ & $0.55_{\pm0.16}$ & $0.70_{\pm0.15}$ & $0.33_{\pm0.15}$ & $0.60_{\pm0.16}$ & $0.25_{\pm0.14}$ & $0.54_{\pm0.06}$ \\
CausalPFN & $0.98_{\pm0.05}$ & $0.90_{\pm0.10}$ & $1.00_{\pm0.00}$ & $1.00_{\pm0.00}$ & $0.90_{\pm0.10}$ & $0.53_{\pm0.16}$ & $0.88_{\pm0.04}$ \\
\midrule
\multicolumn{8}{@{}l}{\textit{Width of the interval of the ATE, in units of the standard deviation of $y$}} \\
EpICL (16), T-learner & 0.086 & 0.064 & 0.057 & 0.020 & 0.123 & 0.037 & 0.064 \\
EpICL (16), S-learner & 0.079 & 0.066 & 0.046 & 0.004 & 0.110 & 0.044 & 0.058 \\
CNP head & 0.092 & 0.184 & 0.076 & 0.069 & 0.192 & 0.093 & 0.118 \\
latent-NP head & 0.103 & 0.198 & 0.067 & 0.050 & 0.221 & 0.111 & 0.125 \\
CausalPFN, fitted temperature & 0.055 & 0.047 & 0.041 & 0.013 & 0.055 & 0.019 & 0.038 \\
CausalPFN & 0.088 & 0.089 & 0.092 & 0.086 & 0.093 & 0.042 & 0.082 \\
\midrule
\multicolumn{8}{@{}l}{\textit{Width of the interval of the ATE, relative to the CNP head (geometric mean)}} \\
EpICL (16), T-learner & 0.93 & 0.32 & 0.74 & 0.29 & 0.52 & 0.38 & 0.48 \\
EpICL (16), S-learner & 0.86 & 0.34 & 0.60 & 0.06 & 0.46 & 0.38 & 0.35 \\
CNP head & 1.00 & 1.00 & 1.00 & 1.00 & 1.00 & 1.00 & 1.00 \\
latent-NP head & 1.11 & 1.06 & 0.88 & 0.73 & 1.12 & 1.16 & 1.00 \\
CausalPFN, fitted temperature & 0.60 & 0.25 & 0.54 & 0.19 & 0.24 & 0.21 & 0.30 \\
CausalPFN & 0.96 & 0.48 & 1.21 & 1.25 & 0.48 & 0.49 & 0.74 \\
\midrule
\multicolumn{8}{@{}l}{\textit{Normalized RMSE of $\hat\tau(x_i)$}} \\
EpICL (16), T-learner & 0.112 & 0.170 & 0.085 & 0.042 & 0.111 & 0.147 & 0.111 \\
EpICL (16), S-learner & 0.043 & 0.209 & 0.046 & 0.006 & 0.093 & 0.131 & 0.088 \\
CNP head & 0.059 & 0.520 & 0.070 & 0.050 & 0.202 & 0.304 & 0.201 \\
latent-NP head & 0.058 & 0.518 & 0.071 & 0.055 & 0.213 & 0.297 & 0.202 \\
CausalPFN, fitted temperature & 0.072 & 0.280 & 0.095 & 0.086 & 0.109 & 0.273 & 0.153 \\
CausalPFN & 0.072 & 0.280 & 0.095 & 0.086 & 0.109 & 0.273 & 0.153 \\
 
\bottomrule
\end{tabular}
\end{table}

\begin{figure*}[!htbp]
\centering
\includegraphics[width=\textwidth]{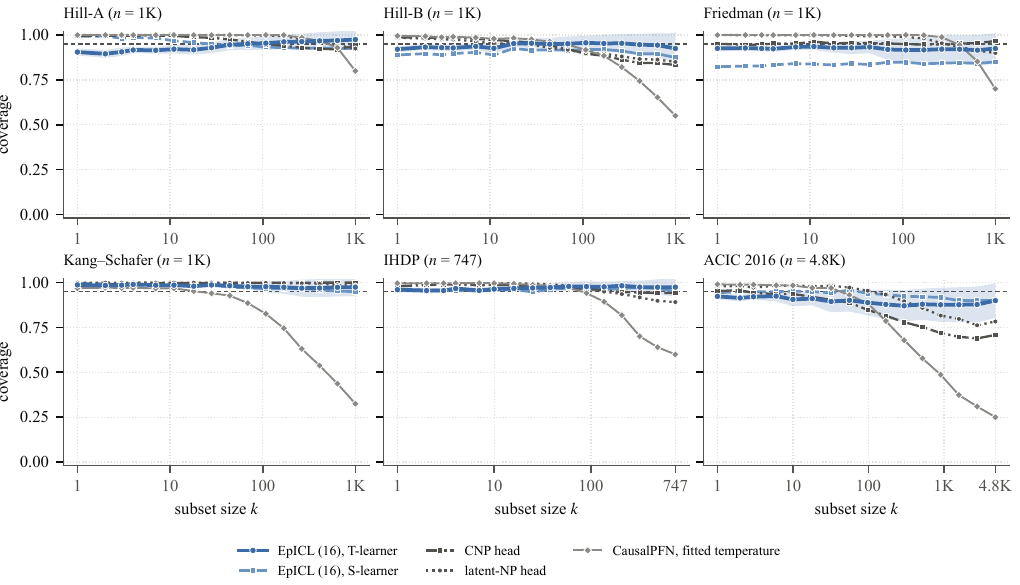}
\caption{Intervals for treatment effects on groups, on the six benchmarks of \citet{schulman2026unitlevel}: coverage of
the 95\% interval of the mean effect over a random subset of $k$ of the $n$ units, against $k$ ($k=n$: the ATE). Mean
over 40 datasets and 48 subsets per size, with a 95\% Student band over datasets for the T-learner of EpICL. Dashed: the nominal
0.95. The CNP and latent-NP heads are trained on the frozen CausalPFN for this target (mean of their 3 seeds).
EpICL is not trained on causal tasks.}
\label{fig:cate-k}
\end{figure*}

\paragraph{The S-learner of EpICL is the most accurate, and stays calibrated.}
(Table~\ref{tab:cate}, Figure~\ref{fig:cate-k}). The S-learner of EpICL has the lowest error on five of the six
benchmarks, and the T-learner of EpICL on the sixth, Hill-B. The interval of the S-learner covers the ATE 0.85 to 0.95 of the time on every benchmark, Kang--Schafer included, where
the effect is zero. The T-learner of EpICL fits each
arm on its own context and covers more, 0.90 to 0.98.

\paragraph{The T-learner of EpICL covers less on ACIC 2016.} Its coverage there stays between 0.87 and 0.93 at every subset size,
and its errors on the ATE are 1.26 times its standard deviation in root mean square. The heads lose more at $k=n$ (0.71
and 0.78), and CausalPFN with a fitted temperature covers 0.25 of the time.

\paragraph{CausalPFN covers more at its default temperature.} It then covers the ATE $0.88_{\pm0.04}$ of the time,
with intervals 0.74 times as wide as those of the CNP head (geometric mean). Its own calibration makes the interval of
the ATE 0.41 times as wide (narrower on 239 of the 240 datasets), and its coverage of large groups falls. At both
temperatures, its intervals cover single units nearly always.

\paragraph{Cost.} EpICL takes 17 seconds per dataset and learner on one GPU with at most 1K units, and 3.6 minutes
with the 4.8K units of ACIC 2016, mostly in its 2K joint draws over 16 views, about 6.6 GPU-hours for the whole
experiment. Each head of
\citet{schulman2026unitlevel} took 6 to 9 GPU-hours to train, by the report of their authors, for one causal TFM.

\subsection{Out-of-distribution queries}\label{app:ood}\label{sec:app-ood}

\paragraph{Setup.} A query unlike the context should raise the epistemic part of its uncertainty. A score $s(x)$, such
as $\se(x)$, flags a shift when it ranks the out-of-distribution test rows above the in-distribution ones. We measure
its AUROC, $P\big(s(x^{\mathrm{out}})>s(x^{\mathrm{in}})\big)$, which is 0.5 for a blind score, on 35 shifts of real datasets
where the out-of-distribution rows share a characteristic absent from the context: natural shifts, time and group
splits, extrapolations along a feature and held-out sub-populations, with contexts of 100 or 1K rows. We compare $\se$
with the total $\sigma_t$ of the same model, with other models and with four distance-based detectors
(Appendix~\ref{app:base-ood}).

\begin{figure}[t]
\centering
\includegraphics[width=0.5\textwidth]{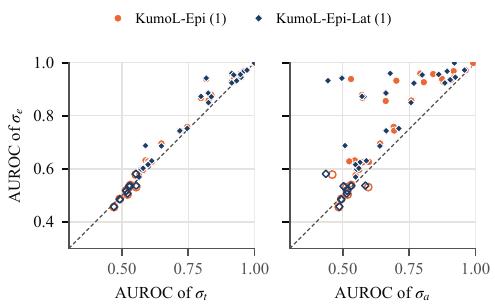}
\caption{Out-of-distribution queries, $n=100$: AUROC of $\se$ against that of $\sigma_t$ (left) and of $\sa$ (right), both
of the same model, one point per shift. Circles: KumoL-Epi (1). Diamonds: KumoL-Epi-Lat (1), whose $\sigma_t$ is that of
KumoL-Epi (1). Filled: the 27 shifts that a total or a detector sees (AUROC of at least 0.6). Hollow: the others.}
\label{fig:ood}
\end{figure}

\begin{figure}[!htbp]
\centering
\includegraphics[width=0.9\textwidth]{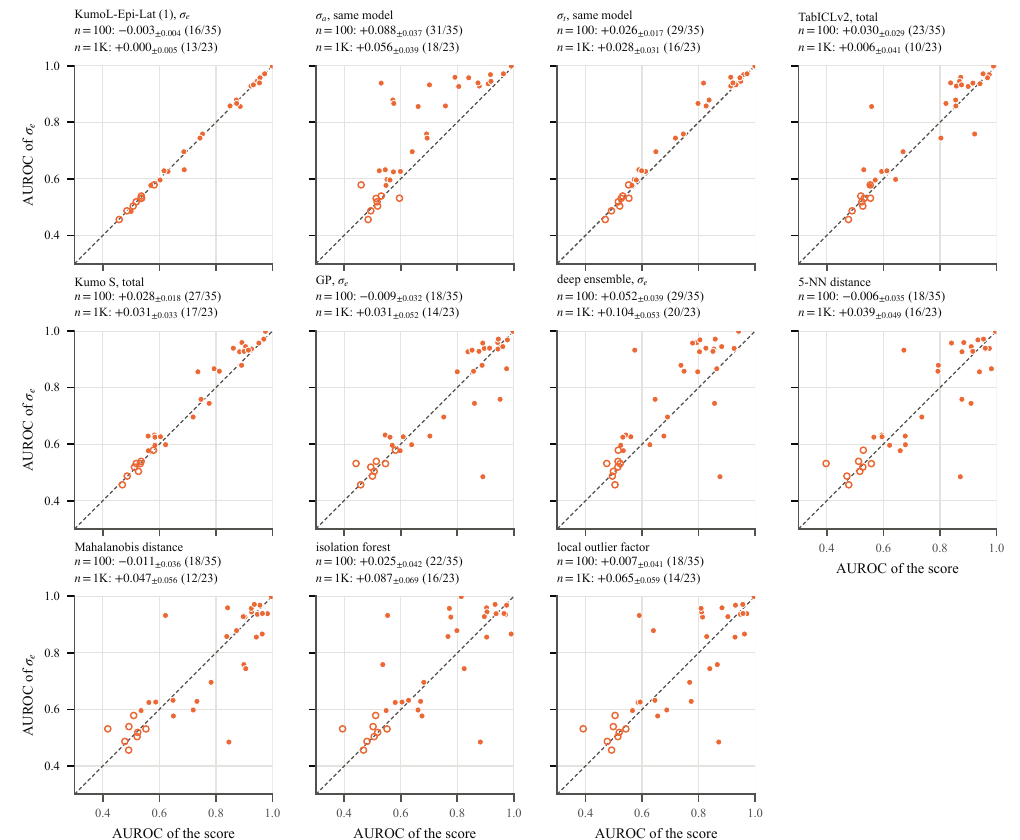}
\caption{Out-of-distribution queries: AUROC of $\se$, the epistemic part of KumoL-Epi (1), against that of each other
score, the epistemic part of KumoL-Epi-Lat (1) first, one point per shift at $n=100$. Filled: the 27 shifts that a total or a detector sees (AUROC of at least 0.6).
Hollow: the others. Above each panel, $\se$ minus the score in mean AUROC, with the half-width of its 95\% Student
interval over the shifts, and the shifts where $\se$ is higher, at $n=100$ (35 shifts) and $n=1$K (23 shifts). The
mean AUROC of $\se$ is 0.74 at $n=100$ and 0.81 at $n=1$K.}
\label{fig:ood-all}
\end{figure}

\paragraph{$\se$ flags new queries as well as the best detectors.} Its mean AUROC is 0.74 with 100 context rows and
0.81 with 1K. It ties with the GP and the distances to the context, with no significant difference at either size, and
beats the disagreement of a deep ensemble (Figure~\ref{fig:ood-all}).

\paragraph{The split sharpens the total.} At $n=100$, $\se$ beats the total $\sigma_t$ of its own model on 29 of the
35 shifts, by $0.026_{\pm0.017}$ in AUROC (Figure~\ref{fig:ood}, left), and the totals of TabICLv2 and Kumo \mbox{Tabular-S}
by as much: the gain comes from the split, not from a better model. With 1K rows, the gaps are no longer
significant. That $\sigma_t$ does nearly as well is no surprise. It equals $\sqrt{\sa^2 + \se^2}$, and where the noise is the
same everywhere, the two rank the rows alike. The split matters where the noise varies: a large $\sigma_t$ then flags a
noisy region as well as an unexplored one, and only $\se$ tells them apart.

\paragraph{The epistemic part flags new queries far better than the aleatoric one.} At $n=100$, $\se$ beats $\sa$ on
31 of the 35 shifts, by $0.088_{\pm0.037}$ in AUROC (Figure~\ref{fig:ood}, right). Part of the epistemic uncertainty
still leaks into the aleatoric part: $\sa$ also rises out of distribution, on 30 of the 35 shifts, but less than $\se$
on 30. In proportion, the split holds: the epistemic share of the variance grows out of distribution on every shift that a total or a detector sees,
at both sizes.

\paragraph{The split does what it is meant to, where earlier splits failed.} This result reverses the failure that
\citet{mucsanyi2024benchmarking} report in their benchmark of uncertainty disentanglement on ImageNet. There, the
decomposition formulas applied to ensembles, Bayesian and evidential networks give no pair of estimators that behaves as
intended, and the aleatoric part detects out-of-distribution inputs better than the epistemic one. Here the epistemic
part of KumoL-Epi flags the new queries, far better than its aleatoric part and better than its total. The difference
lies in where the split comes from. A decomposition formula splits the output of a model after the fact. EpICL
splits a model that separates the function from the noise by construction, and Eq.~\eqref{eq:split} computes both parts
exactly from it.

\begin{figure}[t]
\centering
\includegraphics[width=\textwidth]{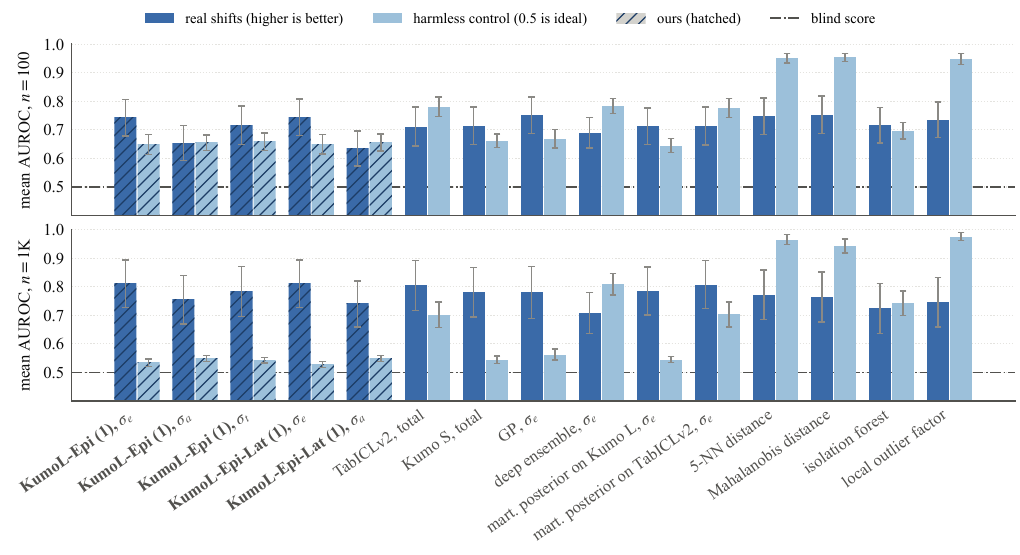}
\caption{Real shifts and harmless control: mean AUROC of every score over the shifts, with 100 (top) and 1K (bottom)
context rows, and its 95\% Student interval. Dark: the real shifts of \S\ref{sec:app-ood}, where higher is better.
Light: the control, the same test rows with an irrelevant input column moved by 5 standard deviations, where a blind
score (dash-dotted line) is ideal. Hatched: KumoL-Epi (1) and KumoL-Epi-Lat (1), whose $\sigma_t$ is the same and
appears once. The control runs on 34 of the 35 shifts at $n=100$, and on 22 of the 23 at $n=1$K.}
\label{fig:ood-control}
\end{figure}

\paragraph{The latent variant splits a little more cleanly.} KumoL-Epi-Lat (1) (\S\ref{sec:plug}) flags the shifts as
well as KumoL-Epi (1): paired over the shifts, their $\se$ differ by $0.003_{\pm0.004}$ in AUROC at $n=100$. Its $\sa$
reacts less to the shifts, so its $\se$ beats it by $0.110_{\pm0.046}$ (Figure~\ref{fig:ood}, diamonds). With 1K rows,
the two models split alike (Figure~\ref{fig:ood-control}).

Figure~\ref{fig:ood-all} compares, shift by shift, the AUROC of $\se$ of KumoL-Epi (1) with that of every other score of
this experiment, starting with the $\se$ of KumoL-Epi-Lat (1).

\begin{figure}[t]
\centering
\includegraphics[width=0.44\textwidth]{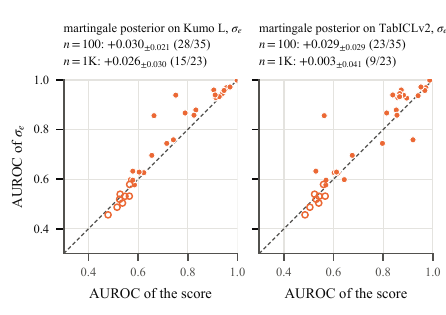}
\caption{Out-of-distribution queries: AUROC of $\se$ of KumoL-Epi (1) against that of the epistemic part of an
approximate martingale posterior, on Kumo \mbox{Tabular-L} (1) and on TabICLv2 (1). Points and numbers as in Figure~\ref{fig:ood-all}.}
\label{fig:ood-post}
\end{figure}

\paragraph{A posterior rebuilt on a frozen TFM ranks the queries as its total does.} Figure~\ref{fig:ood-post} adds
the epistemic part of an approximate martingale posterior \citep{nagler2025uncertainty}, built from the predictive law
of a frozen TFM (Appendix~\ref{app:base-ood}). On Kumo \mbox{Tabular-L} (1), it starts from the marginals of
KumoL-Epi (1), and its mean AUROC stays within 0.004 of that of their total $\sigma_t$ at both context sizes. The same
holds on TabICLv2 (1). The chains rescale the predictive law of each query, and hardly reorder the queries. At $n=100$,
$\se$ beats the posterior on Kumo \mbox{Tabular-L} (1) on 28 of the 35 shifts, by $0.030_{\pm0.021}$ in AUROC, as it beats
$\sigma_t$. At $n=1$K, the two tie.

\paragraph{$\se$ stays quiet on a harmless shift.} A distance to the context flags any input that looks new, whether
or not it matters for the label. Each shift therefore gets a control. We add one input column of standard normal noise
to the context and to the held-out in-distribution rows. The out-of-distribution rows are these same rows again, with
that column moved by 5 standard deviations. The inputs differ, but the labels do not depend on the moved column, so a
blind score, with an AUROC of 0.5, is ideal here. Figure~\ref{fig:ood-control} gives the mean AUROC of every score on
the real shifts and on this control. The 5-NN distance, the Mahalanobis distance and the local outlier factor flag the
moved column almost every time, with a mean AUROC of 0.94 to 0.98. With 1K context rows, $\se$ is close to blind, at
$0.534_{\pm0.013}$, like the totals of Kumo Tabular and the epistemic part of the GP, and it still flags the real
shifts as well as any score. With 100 rows, it reacts more, at $0.649_{\pm0.034}$: few rows cannot rule out that the
new column matters. The deep ensemble and the scores built on TabICLv2 react to the moved column at both sizes, with a
mean AUROC of about 0.7 to 0.8.

\paragraph{A stricter test of the epistemic part.} \citet{mucsanyi2024benchmarking} conclude that each kind of
uncertainty must be tested on its own task, and use out-of-distribution detection as the task of the epistemic part.
The control makes that test more demanding. On real shifts alone, a distance that flags any input that looks new does as
well as an epistemic part, and the Mahalanobis distance is the best detector of their benchmark. Only the control tells
the two apart, as a distance cannot know which inputs matter for the label. $\se$ passes both tests: it flags the real
shifts as well as the distances, and with 1K context rows it stays nearly blind to the harmless shift, where the
distances flag it almost every time.

\subsection{Credible intervals for functionals}\label{app:func}

\S\ref{sec:app-func} runs on 30 semi-synthetic datasets (12 with contexts of 10K rows), with 5 label draws and nested
contexts of 20 to 10K rows. The coverage of an 80\% credible interval is the share of test rows with $\mathbb E[Y\mid
x_t]$ inside, averaged over datasets. EpICL (16), KumoL-Epi (16) and EpICL-Lat (1) are the models of the main text. The baselines run
on the same label draws, contexts and test rows, and give an 80\% interval for $\mathbb E[Y\mid x_t]$ at every test row:
\begin{itemize}
  \item GP: an exact GP with a Mat\'ern-5/2 ARD kernel and Gaussian noise, its hyperparameters fitted by type-II
        maximum likelihood on the context (on 2,000 of its rows above that size). The interval is that of the
        posterior of the latent function, noise excluded.
  \item Deep ensemble, NGBoost and CatBoost virtual ensembles, as in Appendix~\ref{app:base-shared}: $\mu\pm1.282\,\se$, with
        $\mu$ their mean and $\se^2$ the variance of the means of their members.
  \item The copula martingale posterior of \citet{nagler2025uncertainty} (copula MP), with the code of its authors, on Kumo
        \mbox{Tabular-L} (1). The TFM is called once per test row. Then 200 chains of 50 copula updates
        of its predictive distribution at that row ($\rho=0.99$, step sizes set by the context size and the number of
        inputs) each give a value of $\mathbb E[Y\mid x_t]$, the mean of the updated distribution. It costs a few seconds per
        context.
  \item TabMGP \citep{ng2026tabmgp} on Kumo \mbox{Tabular-L} (1): 100 rollouts, each imputing 500 rows whose labels are
        drawn from the TFM conditioned on the context and on the rows imputed so far. A rollout gives the value of
        $\mathbb E[Y\mid x_t]$ of its last predictive distribution. It costs about one GPU-hour per context, so it runs on
        one label draw and contexts of 20, 100 and 1K rows.
\end{itemize}
Table~\ref{tab:func-cov} gives the coverage, and Table~\ref{tab:func-width} the width of the intervals, and Table~\ref{tab:func-oracle} their width at equal coverage.

\begin{table*}[!htbp]
\centering\footnotesize\setlength{\tabcolsep}{4pt}
\caption{Credible intervals for $\mathbb E[Y\mid x]$ on semi-synthetic BeyondArena: coverage of the 80\% interval at each
context size $n$, mean over datasets with the half-width of its 95\% Student interval. Nominal: 0.80. Copula MP and TabMGP: the
martingale posteriors of \citet{nagler2025uncertainty} and \citet{ng2026tabmgp} on Kumo \mbox{Tabular-L} (1), TabMGP at
$n=20$, 100 and 1K only.}
\label{tab:func-cov}
\resizebox{\textwidth}{!}{%
\begin{tabular}{@{}rcccccccccc@{}}
\toprule
$n$ & datasets & KumoL-Epi (16) & EpICL (16) & EpICL-Lat (1) & GP & deep ensemble & NGBoost & CatBoost VE & copula MP & TabMGP \\
\midrule
20 & 30 & $0.80_{\pm0.03}$ & $0.84_{\pm0.02}$ & $0.80_{\pm0.03}$ & $0.53_{\pm0.05}$ & $0.32_{\pm0.03}$ & $0.33_{\pm0.03}$ & $0.03_{\pm0.00}$ & $0.87_{\pm0.03}$ & $0.33_{\pm0.04}$ \\
50 & 30 & $0.81_{\pm0.02}$ & $0.83_{\pm0.03}$ & $0.81_{\pm0.03}$ & $0.65_{\pm0.04}$ & $0.34_{\pm0.03}$ & $0.35_{\pm0.03}$ & $0.04_{\pm0.01}$ & $0.93_{\pm0.02}$ & -- \\
100 & 30 & $0.78_{\pm0.03}$ & $0.79_{\pm0.03}$ & $0.79_{\pm0.03}$ & $0.67_{\pm0.03}$ & $0.35_{\pm0.03}$ & $0.33_{\pm0.03}$ & $0.05_{\pm0.01}$ & $0.95_{\pm0.02}$ & $0.46_{\pm0.04}$ \\
200 & 28 & $0.75_{\pm0.04}$ & $0.75_{\pm0.04}$ & $0.75_{\pm0.04}$ & $0.65_{\pm0.04}$ & $0.35_{\pm0.03}$ & $0.30_{\pm0.02}$ & $0.07_{\pm0.01}$ & $0.95_{\pm0.02}$ & -- \\
500 & 23 & $0.72_{\pm0.04}$ & $0.72_{\pm0.04}$ & $0.69_{\pm0.05}$ & $0.60_{\pm0.05}$ & $0.36_{\pm0.04}$ & $0.28_{\pm0.02}$ & $0.08_{\pm0.01}$ & $0.96_{\pm0.02}$ & -- \\
1K & 17 & $0.72_{\pm0.03}$ & $0.72_{\pm0.03}$ & $0.65_{\pm0.06}$ & $0.57_{\pm0.07}$ & $0.38_{\pm0.06}$ & $0.24_{\pm0.03}$ & $0.09_{\pm0.01}$ & $0.96_{\pm0.03}$ & $0.34_{\pm0.02}$ \\
2K & 14 & $0.71_{\pm0.04}$ & $0.72_{\pm0.04}$ & $0.61_{\pm0.08}$ & $0.58_{\pm0.08}$ & $0.39_{\pm0.07}$ & $0.22_{\pm0.03}$ & $0.08_{\pm0.02}$ & $0.96_{\pm0.04}$ & -- \\
5K & 14 & $0.71_{\pm0.05}$ & $0.70_{\pm0.05}$ & $0.53_{\pm0.06}$ & $0.52_{\pm0.09}$ & $0.41_{\pm0.08}$ & $0.20_{\pm0.02}$ & $0.08_{\pm0.02}$ & $0.96_{\pm0.07}$ & -- \\
10K & 12 & $0.70_{\pm0.06}$ & $0.68_{\pm0.06}$ & $0.49_{\pm0.07}$ & $0.48_{\pm0.09}$ & $0.43_{\pm0.11}$ & $0.20_{\pm0.02}$ & $0.08_{\pm0.02}$ & $0.95_{\pm0.10}$ & -- \\
 
\bottomrule
\end{tabular}}
\end{table*}

\begin{table*}[!htbp]
\centering\footnotesize\setlength{\tabcolsep}{4pt}
\caption{Width of the intervals of Table~\ref{tab:func-cov}, over that of KumoL-Epi (16) on the same rows: mean over
datasets with the half-width of its 95\% Student interval.}
\label{tab:func-width}
\resizebox{\textwidth}{!}{%
\begin{tabular}{@{}lccccccccc@{}}
\toprule
& KumoL-Epi (16) & EpICL (16) & EpICL-Lat (1) & GP & deep ensemble & NGBoost & CatBoost VE & copula MP & TabMGP \\
\midrule
width / KumoL-Epi (16), $n=100$ & -- & $1.04_{\pm0.02}$ & $1.06_{\pm0.03}$ & $1.30_{\pm0.17}$ & $0.61_{\pm0.14}$ & $0.56_{\pm0.10}$ & $0.12_{\pm0.04}$ & $1.98_{\pm0.22}$ & $0.50_{\pm0.05}$ \\
width / KumoL-Epi (16), $n=1$K & -- & $1.04_{\pm0.02}$ & $0.94_{\pm0.07}$ & $1.27_{\pm0.39}$ & $1.18_{\pm0.48}$ & $0.60_{\pm0.20}$ & $0.29_{\pm0.17}$ & $3.08_{\pm0.78}$ & $0.43_{\pm0.04}$ \\
width / KumoL-Epi (16), $n=10$K & -- & $1.06_{\pm0.06}$ & $0.77_{\pm0.05}$ & $1.28_{\pm0.34}$ & $1.69_{\pm0.84}$ & $0.65_{\pm0.20}$ & $0.41_{\pm0.28}$ & $4.68_{\pm1.76}$ & -- \\
 
\bottomrule
\end{tabular}}
\end{table*}

\begin{table*}[!htbp]
\centering\footnotesize\setlength{\tabcolsep}{4pt}
\caption{Width of the 80\% intervals after an oracle recalibration, which rescales the interval of each model on
each dataset so that it covers $\mathbb E[Y\mid x]$ 0.80 of the time on that dataset, over that of KumoL-Epi (16) rescaled
the same way: mean over datasets with the half-width of its 95\% Student interval, and, in parentheses, the datasets
where it is wider than that of KumoL-Epi (16). The oracle uses the truth of each dataset, so it compares the models at
equal coverage, and is not a method. TabMGP: $n=20$, 100 and 1K only.}
\label{tab:func-oracle}
\resizebox{\textwidth}{!}{%
\begin{tabular}{@{}rccccccccc@{}}
\toprule
$n$ & datasets & EpICL (16) & EpICL-Lat (1) & GP & deep ensemble & NGBoost & CatBoost VE & copula MP & TabMGP \\
\midrule
20 & 30 & $1.02_{\pm0.01}$ (21/30) & $1.01_{\pm0.02}$ (18/30) & $2.19_{\pm0.46}$ (30/30) & $1.59_{\pm0.35}$ (30/30) & $1.55_{\pm0.17}$ (28/30) & $2.05_{\pm0.37}$ (30/30) & $1.07_{\pm0.02}$ (27/30) & $1.45_{\pm0.20}$ (21/30) \\
50 & 30 & $1.00_{\pm0.02}$ (17/30) & $1.01_{\pm0.02}$ (19/30) & $1.85_{\pm0.25}$ (30/30) & $1.81_{\pm0.39}$ (30/30) & $1.74_{\pm0.20}$ (30/30) & $2.27_{\pm0.45}$ (30/30) & $1.08_{\pm0.03}$ (25/30) & -- \\
100 & 30 & $1.01_{\pm0.02}$ (20/30) & $1.02_{\pm0.01}$ (22/30) & $1.72_{\pm0.20}$ (30/30) & $1.99_{\pm0.49}$ (30/30) & $1.88_{\pm0.30}$ (30/30) & $2.44_{\pm0.65}$ (30/30) & $1.09_{\pm0.04}$ (26/30) & $1.51_{\pm0.29}$ (16/30) \\
200 & 28 & $1.02_{\pm0.02}$ (22/28) & $1.06_{\pm0.02}$ (27/28) & $1.65_{\pm0.21}$ (28/28) & $2.21_{\pm0.59}$ (28/28) & $1.95_{\pm0.37}$ (28/28) & $2.61_{\pm0.82}$ (28/28) & $1.11_{\pm0.06}$ (24/28) & -- \\
500 & 23 & $1.02_{\pm0.01}$ (20/23) & $1.09_{\pm0.03}$ (23/23) & $1.65_{\pm0.19}$ (23/23) & $2.65_{\pm0.78}$ (23/23) & $2.09_{\pm0.35}$ (23/23) & $2.85_{\pm0.77}$ (23/23) & $1.16_{\pm0.07}$ (23/23) & -- \\
1K & 17 & $1.03_{\pm0.03}$ (15/17) & $1.09_{\pm0.03}$ (17/17) & $1.82_{\pm0.25}$ (17/17) & $2.87_{\pm0.95}$ (17/17) & $2.26_{\pm0.45}$ (17/17) & $3.14_{\pm0.97}$ (17/17) & $1.17_{\pm0.04}$ (17/17) & $2.25_{\pm0.15}$ (17/17) \\
2K & 14 & $1.05_{\pm0.07}$ (12/14) & $1.14_{\pm0.07}$ (14/14) & $1.99_{\pm0.34}$ (14/14) & $3.42_{\pm1.22}$ (14/14) & $2.56_{\pm0.74}$ (14/14) & $3.69_{\pm1.60}$ (14/14) & $1.27_{\pm0.09}$ (14/14) & -- \\
5K & 14 & $1.12_{\pm0.19}$ (14/14) & $1.31_{\pm0.25}$ (14/14) & $2.28_{\pm0.40}$ (14/14) & $3.29_{\pm0.99}$ (14/14) & $2.80_{\pm0.87}$ (14/14) & $4.32_{\pm2.22}$ (14/14) & $1.36_{\pm0.10}$ (14/14) & -- \\
10K & 12 & $1.17_{\pm0.25}$ (12/12) & $1.32_{\pm0.23}$ (12/12) & $2.64_{\pm0.52}$ (12/12) & $3.18_{\pm0.71}$ (12/12) & $3.05_{\pm0.90}$ (12/12) & $4.83_{\pm2.27}$ (12/12) & $1.51_{\pm0.16}$ (12/12) & -- \\
 
\bottomrule
\end{tabular}}
\end{table*}

\section{Extending EpICL to classification}\label{app:clf}

EpICL models real-valued labels (\S\ref{sec:limits}). Its dependence still carries over to class labels, through the
copula of \S\ref{sec:plug} and the marginals of a classifier. We test it on the binary tasks of BeyondArena, then on
its multiclass tasks.

\paragraph{Construction.} A binary label has a Bernoulli marginal, given by the probability $p_t=P(y_t=1\mid x_t,D_C)$
of a classifier. The sampling of \S\ref{sec:plug} carries over unchanged. Draw the ranks $(u_1,\dots,u_T)$ from a
copula, and take the quantile of each Bernoulli marginal at its rank: $y_t=1$ if $u_t>1-p_t$, and $y_t=0$ otherwise.
Each $y_t$ then follows the marginal of the classifier exactly, whatever the copula, and the copula sets how the labels
vary together. With discrete marginals, a joint law no longer has a unique copula \citep{sklar1959fonctions}, but
every copula still gives a valid joint law with these marginals. We take the $t$ copula of KumoL-Epi in regression
(Eq.~\eqref{eq:tcop}), with $\nu'=\nu+n$ degrees of freedom and the correlation matrix $R$ of EpICL. Its ranks are
$u_t=T_{\nu'}(s_t)$, with $\mathbf s=\mathbf g/\sqrt W$, $\mathbf g\sim\N(0,R)$, and $W\sim\chi^2_{\nu'}/\nu'$ one scale
shared by the whole block (Appendix~\ref{app:cop}). The probability of the labels is then the mean, over $W$, of the
probability of a box,
\begin{equation*}
  p(\y_T)=\mathbb E_W\Big[P\big(\mathbf g\in\sqrt W B_1\times\dots\times\sqrt W B_T\big)\Big],\qquad
  B_t=\begin{cases}\big(T_{\nu'}^{-1}(1-p_t),\,\infty\big)&\text{if }y_t=1,\\
  \big(-\infty,\,T_{\nu'}^{-1}(1-p_t)\big]&\text{if }y_t=0,\end{cases}
\end{equation*}
and, as in regression, the joint NLL per query is the marginal NLL of the classifier minus $\frac1T\log c$, with
$c=p(\y_T)/\prod_t p_t^{y_t}(1-p_t)^{1-y_t}$. Even with $R=I$, the shared scale $W$ ties the labels, a tie that fades
as $\nu'$ grows.

\paragraph{The correlations come from EpICL run as a regression.} EpICL reads the context as a regression task, whose
labels are the 0/1 labels standardized with the mean and standard deviation of the context. $R$ is the correlation
matrix of the covariance $\Sigma_T$ of the test queries once EpICL is conditioned on these labels, with the jitter of
inference (\S\ref{app:pretrain}). It is computed as for KumoL-Epi in regression, from the same checkpoint, and
nothing is retrained. We keep the name KumoL-Epi (1) for the classifier of Kumo \mbox{Tabular-L} with one estimator,
tied by this copula.

\paragraph{Computing the probability of the box.} It has no closed form in $T$ dimensions. We compute it by the
sequential conditioning of \citet{genz1992numerical}, also known as the GHK simulator, on 2,048 scrambled Sobol points,
with the queries ordered from the most to the least constraining box. One more coordinate of each point draws the
shared scale $W$, and scales the boxes of that point by $\sqrt W$, as \citet{genz2002comparison} do for the
multivariate $t$ law. Two independent scramblings give its error. In
median over contexts, it is $3\cdot10^{-3}$ nats per query with 30 context rows and $2\cdot10^{-5}$ with 1K, well
below the gains of Table~\ref{tab:clf}, and at most $8\cdot10^{-2}$ on a single context.

\paragraph{Protocol.} The marginals are those of the classification model of Kumo \mbox{Tabular-L} with one estimator: Kumo \mbox{Tabular-L} (1). The tasks are the 68 binary classification tasks of
BeyondArena whose data file is at most 100~MB (6 larger tasks are left out). The contexts are the random ones of
\S\ref{sec:bench}: 5 per dataset and context size, each scored on one block of at most 300 queries, a third of the rows
on datasets with fewer than 900. The context sizes are $n=30$, 100, 300 and 1K, each on the datasets that have at least
$n$ rows besides the block (68, 68, 55 and 46 datasets). Each dataset is cut to a random subset of at most 6K rows, and the
6 datasets with more than 500 features to a random subset of 500 columns, the policy of Kumo Tabular for wide datasets,
the same for both models. A context with a single class is left out: 30 of the 340 contexts with 30 rows, and 4 of
those with 100 rows.

\begin{table}[!htbp]
\centering\footnotesize\setlength{\tabcolsep}{4pt}
\caption{Binary classification on BeyondArena, random contexts: joint NLL per query of Kumo \mbox{Tabular-L} (1), the
classification model with one estimator, and of KumoL-Epi (1), the same marginals tied by the $t$ copula of
EpICL, at each context size $n$. Gain: the first minus the second, positive when the copula helps. Wins: the datasets
where the gain is positive. Mean $\rho$: the mean correlation of $R$ between two test queries. Accuracy and AUC: of
the classifier, the same for both models. Each cell gives the mean over datasets, of the mean over the contexts of each
dataset, with the half-width of its 95\% Student interval.}
\label{tab:clf}
\begin{tabular}{@{}rcccccccc@{}}
\toprule
& & & & \multicolumn{2}{c}{joint NLL} & & & \\
\cmidrule(lr){5-6}
$n$ & datasets & accuracy & AUC & Kumo \mbox{Tabular-L} (1) & KumoL-Epi (1) & gain & wins & mean $\rho$ \\
\midrule
30 & 68 & $0.80_{\pm0.03}$ & $0.70_{\pm0.03}$ & $0.461_{\pm0.045}$ & $0.425_{\pm0.044}$ & $+0.0361_{\pm0.0109}$ & 56/68 & $0.132$ \\
100 & 68 & $0.84_{\pm0.03}$ & $0.77_{\pm0.03}$ & $0.370_{\pm0.042}$ & $0.360_{\pm0.042}$ & $+0.0101_{\pm0.0028}$ & 58/68 & $0.052$ \\
300 & 55 & $0.87_{\pm0.02}$ & $0.79_{\pm0.04}$ & $0.313_{\pm0.043}$ & $0.310_{\pm0.043}$ & $+0.0028_{\pm0.0010}$ & 44/55 & $0.020$ \\
1K & 46 & $0.89_{\pm0.03}$ & $0.82_{\pm0.04}$ & $0.260_{\pm0.048}$ & $0.260_{\pm0.048}$ & $-0.0001_{\pm0.0005}$ & 22/46 & $0.009$ \\
 
\bottomrule
\end{tabular}
\end{table}

\paragraph{The dependence of EpICL helps binary labels with few rows.} (Table~\ref{tab:clf}). With 30 context rows,
KumoL-Epi (1) lowers the joint NLL of Kumo \mbox{Tabular-L} (1) by $0.036_{\pm0.011}$ nats per query, 7.8\% of its NLL,
and wins on 56 of the 68 datasets. The marginals are the same, so the whole gain comes from the dependence. The gain
shrinks as the context grows, to $0.010_{\pm0.003}$ with 100 rows and $0.0028_{\pm0.0010}$ with 300, as the
correlations of EpICL fade with its epistemic part (the mean correlation between two test queries falls from 0.13 to
0.009). With 1K rows, it vanishes, at $-0.0001_{\pm0.0005}$, with wins on 22 of the 46 datasets. As in regression, the joint law matters most with few rows
(\S\ref{sec:limits}).

\paragraph{Multiclass labels: one utility per class.} A label with $K>2$ classes has no order, so one utility per query
no longer fits. We take a multinomial probit. Each query $t$ has one utility $\mu_{tc}+s_{tc}$ per class $c$, and
$y_t$ is the class whose utility is the largest. Given $W$, the $K$ utilities of a query are independent. Across queries, the
utilities of each class follow the $t$ copula above, $\mathbf s_{\cdot c}=\mathbf g_{\cdot c}/\sqrt W$ with
$\mathbf g_{\cdot c}\sim\N(0,R)$, and one scale $W$ shared by the whole block. The locations $\mu_{tc}$ are set by
Newton's method, on a one-dimensional integral (two-dimensional with $W$), so that $P(y_t=c)=p_{tc}$, the probability
of the classifier. The marginals are again exact, whatever $R$. Permuting the classes leaves the law unchanged, and with
$K=2$ it is the binary construction above. The labels are observed when, for each query, the utility of its class beats
the $K-1$ others. Their probability is that of an orthant in $T(K-1)$ dimensions,
\begin{equation*}
  p(\y_T)=P\Big(s_{ty_t}-s_{tc}\ \ge\ \mu_{tc}-\mu_{ty_t}\ \text{ for every } t
  \text{ and every } c\ne y_t\Big),
\end{equation*}
computed by the same GHK simulator on 4,096 points, once the constraints that fail with probability below $10^{-7}$
are dropped. For $R$, EpICL is run as above on each one-vs-rest label $\mathbf 1\{y=c\}$, and we take the mean of these
$K$ correlation matrices for every class.

\paragraph{Multiclass protocol.} The tasks are the 24 multiclass classification tasks of BeyondArena whose data file is
at most 100~MB, with 3 to 20 classes. The marginals are those of Kumo \mbox{Tabular-L} (1), which goes beyond 10
classes through its own output code. The contexts, cuts and context sizes are those of the binary tasks (24, 24, 15 and
9 datasets), and no context has a single class. A test query whose class is absent from the context gets no probability
from the classifier. It is left out for both models, 2.2\% of the queries with 30 context rows and 0.3\% with 100. The
joint law is taken on blocks of at most 100 queries, each with its own scale $W$, whose log probabilities are summed.
The orthant then has at most 1,900 dimensions. The error of GHK is, in median over contexts, $1\cdot10^{-3}$ nats per
query with 30 context rows and $5\cdot10^{-6}$ with 1K, and at most $4\cdot10^{-2}$ on a single context.

\begin{table}[!htbp]
\centering\footnotesize\setlength{\tabcolsep}{4pt}
\caption{Multiclass classification on BeyondArena, random contexts: joint NLL per query of Kumo \mbox{Tabular-L} (1)
and of KumoL-Epi (1), the same marginals tied by the multinomial probit with the $t$ copula of EpICL, one correlation
matrix shared by the classes. Columns as in Table~\ref{tab:clf}, without the AUC.}
\label{tab:clf-mc}
\begin{tabular}{@{}rccccccc@{}}
\toprule
& & & \multicolumn{2}{c}{joint NLL} & & & \\
\cmidrule(lr){4-5}
$n$ & datasets & accuracy & Kumo \mbox{Tabular-L} (1) & KumoL-Epi (1) & gain & wins & mean $\rho$ \\
\midrule
30 & 24 & $0.71_{\pm0.08}$ & $0.813_{\pm0.231}$ & $0.735_{\pm0.226}$ & $+0.0781_{\pm0.0235}$ & 24/24 & $0.135$ \\
100 & 24 & $0.78_{\pm0.08}$ & $0.602_{\pm0.209}$ & $0.586_{\pm0.208}$ & $+0.0165_{\pm0.0060}$ & 22/24 & $0.065$ \\
300 & 15 & $0.82_{\pm0.10}$ & $0.502_{\pm0.277}$ & $0.499_{\pm0.278}$ & $+0.0022_{\pm0.0041}$ & 11/15 & $0.043$ \\
1K & 9 & $0.89_{\pm0.07}$ & $0.300_{\pm0.170}$ & $0.302_{\pm0.170}$ & $-0.0012_{\pm0.0018}$ & 2/9 & $0.030$ \\
 
\bottomrule
\end{tabular}
\end{table}

\paragraph{The gain carries over to multiclass labels.} (Table~\ref{tab:clf-mc}). With 30 context rows, KumoL-Epi (1)
lowers the joint NLL of Kumo \mbox{Tabular-L} (1) by $0.078_{\pm0.024}$ nats per query, 9.6\% of its NLL, and wins
on all 24 datasets. The gain falls to $0.016_{\pm0.006}$ with 100 rows, 2.7\% of the NLL as for binary labels, and
vanishes from 300 rows on.

\paragraph{Not trained for classification.} EpICL never saw a classification task in pretraining. Its correlations are
read off a regression on 0/1 labels, a law it was not trained for, so they are not optimal for class labels. With
several classes, it also gives no dependence across classes. The utilities of a query are conditionally independent given $W$, and one matrix
serves every class. A head pretrained on classification tasks, with the joint likelihood of class labels as its loss,
may do better. The gains above come without any training for classification.

\end{document}